\documentclass{article} 
\usepackage{iclr2027_conference,times}

\usepackage{amsmath,amsfonts,bm}

\def\eqref#1{equation~\ref{#1}}

\def\1{\bm{1}}

\DeclareMathAlphabet{\mathsfit}{\encodingdefault}{\sfdefault}{m}{sl}
\SetMathAlphabet{\mathsfit}{bold}{\encodingdefault}{\sfdefault}{bx}{n}

\usepackage[utf8]{inputenc} 
\usepackage[T1]{fontenc}    
\usepackage{url}            
\usepackage{booktabs}       
\usepackage{amsfonts}       
\usepackage{nicefrac}       
\usepackage{microtype}      
\usepackage{colortbl}
\usepackage{algorithm}
\usepackage{algorithmic}
\usepackage{graphicx}
\usepackage{svg} 
\usepackage{enumitem}
\usepackage{pifont}   
\usepackage{subcaption}
\usepackage[framemethod=TikZ]{mdframed}
\usepackage[normalem]{ulem}
\usepackage[most]{tcolorbox}   
\usepackage{tikz}
\usepackage{float}
\usetikzlibrary{backgrounds}
\usetikzlibrary{arrows,shapes}
\usetikzlibrary{tikzmark}
\usetikzlibrary{positioning,calc,arrows.meta}
\usetikzlibrary{calc}
\usepackage{fontawesome}
\usepackage{makecell}
\usepackage[dvipsnames,table]{xcolor}
\usepackage{pgf}
\usepackage{adjustbox}
\usepackage{nccmath}
\usepackage{wrapfig}
\usepackage{comment}
\usepackage{tabularx}
\usepackage{longtable}      
\usepackage{threeparttable}
\usepackage{array}

\usepackage{aliascnt}
\usepackage{amsmath}
\usepackage{amssymb}
\usepackage{bbm}
\usepackage{amsthm}
\usepackage{thm-restate}  
\usepackage{mathtools}
\usepackage{thmtools}
\usepackage{diagbox}
\usepackage{multirow} 
\usepackage{bm}
\usepackage{float}
\usepackage[backref=page]{hyperref}
\usepackage[capitalize,nameinlink]{cleveref}[0.19]

\usepackage{titletoc}
\titlecontents{lsection}
  [0em]                       
  {\addvspace{4pt}\large}     
  {\thecontentslabel\hspace{1em}} 
  {}
  {\titlerule*[1pc]{$\cdot$}\thecontentspage} 
\titlecontents{lsubsection}
  [2em]                       
  {\addvspace{2pt}\large}     
  {\thecontentslabel\hspace{1em}} 
  {}
  {\titlerule*[1pc]{$\cdot$}\thecontentspage} 
\titlecontents{lsubsubsection}
  [4em]                       
  {\addvspace{0pt}\large}     
  {\thecontentslabel\hspace{1em}} 
  {}
  {\titlerule*[1pc]{$\cdot$}\thecontentspage} 

\newcommand{\heatcell}[2]{%
  \pgfmathtruncatemacro{\ColorIndex}{min(4,max(0,round(4*((#1-\TableMin)/(\TableMax-\TableMin)))))}%
  \ifcase\ColorIndex
    \cellcolor{blue!2}%
  \or
    \cellcolor{blue!10}%
  \or
    \cellcolor{blue!22}%
  \or
    \cellcolor{blue!36}%
  \or
    \cellcolor{blue!50}%
  \fi
  #2%
}

\mdfdefinestyle{MyFrame1}{%
    linecolor=white,      
    outerlinewidth=1pt,
    roundcorner=2pt,
    innertopmargin=\baselineskip,
    innerbottommargin=\baselineskip,
    innerrightmargin=10pt,
    innerleftmargin=10pt,
    backgroundcolor=blue!3!white  
}

\mdfdefinestyle{MyFrame2}{%
    linecolor=white,
    outerlinewidth=1pt,
    roundcorner=2pt,
    innertopmargin=\baselineskip,
    innerbottommargin=\baselineskip,
    innerrightmargin=10pt,
    innerleftmargin=10pt,
    backgroundcolor=black!3!white}

\newtcolorbox[auto counter]{Takeaway}[1][]{%
  enhanced,
  breakable,
  colback=black!5,
  colframe=black!85,
  boxrule=1.25pt,
  arc=3pt,
  left=2mm,
  right=2mm,
  top=2mm,
  bottom=1.3mm,
  before skip=10pt,
  after skip=10pt,
  title={Takeaway~\thetcbcounter},
  colbacktitle=black!85,
  coltitle=white,
  fonttitle=\bfseries\small,
  attach boxed title to top left={
    yshift=-1.2mm,
    xshift=2mm
  },
  boxed title style={
    enhanced,
    arc=3pt,
    top=0.5mm,
    bottom=0.5mm,
    left=1mm,
    right=1mm,
    boxrule=0pt,
    interior engine=empty
  },
  #1
}

\newtheorem{theorem}{Theorem}
\crefname{theorem}{Theorem}{Theorems}
\newtheorem{lemma}{Lemma}
\crefname{lemma}{Lemma}{Lemmas}
\newtheorem{proposition}{Proposition}
\crefname{proposition}{Proposition}{Propositions}
\newtheorem{corollary}{Corollary}
\crefname{corollary}{Corollary}{Corollaries}
\newtheorem{definition}{Definition}

\newtheorem{assumption}{Assumption}

\newtheorem{property}{Property}
\newtheorem{remark}{Remark}
\crefname{definition}{Definition}{Definitions}
\crefname{assumption}{Assumption}{Assumptions}
\crefname{theorem}{Theorem}{Theorems}
\crefname{remark}{Remark}{Remarks}
\crefname{lemma}{Lemma}{Lemmas}
\crefname{corollary}{Corollary}{Corollaries}
\crefname{proposition}{Proposition}{Propositions}
\crefname{section}{Section}{Sections}
\crefname{subsection}{Subsection}{Subsections}
\apptocmd{\appendix}{\crefalias{section}{appendix}}{}{}
\crefname{appendix}{Appendix}{Appendices}
\crefname{example}{Example}{Examples}
\crefname{table}{Table}{Tables}
\crefname{problem}{Problem}{Problems}
\crefname{algorithm}{Algorithm}{Algorithms}
\crefname{figure}{Figure}{Figures}
\crefname{property}{Property}{Properties}
\crefformat{equation}{#2Equation~(#1)#3}
\crefformat{inequality}{#2Inequality~{}(#1){}#3}
\crefrangeformat{inequality}{#3Inequality~(#1)#4--#5(#2)#6}

\definecolor{darkgrey}{rgb}{0.53,0.53,0.53}
\definecolor{mygrey}{rgb}{0.85,0.85,0.85}
\definecolor{darkblue}{rgb}{0,0.08,0.45}

\definecolor{darkred}{rgb}{0.4,0,0.3}
\definecolor{lightblue}{HTML}{F9FEFE}
\definecolor{fancyblue}{HTML}{4771E3}
\hypersetup{ %
pdftitle={},
pdfauthor={},
pdfsubject={},
pdfkeywords={},
pdfborder=0 0 0,
pdfpagemode=UseNone,
colorlinks=true,
linkcolor=darkred,
citecolor=darkblue,
filecolor=darkblue,
urlcolor=darkblue}

\newif\iffoo

\colorlet{LightBlue}{blue!39!white} 
\colorlet{DarkBlue}{blue!70!black} 
\colorlet{VeryLightBlue}{blue!30!white} 
\colorlet{LightRed}{red!35!white} 

\definecolor{bronze}{rgb}{1,1,0.6}
\definecolor{silver}{rgb}{0.969,0.796,0.600}
\definecolor{gold}{rgb}{0.941,0.592,0.600}

\setcitestyle{authoryear,round,citesep={;},aysep={,},yysep={;}}

\renewcommand{\cite}[1]{\citep{#1}}

\usepackage{hyperref}
\usepackage{url}

\title{Decentralized Free-Support Barycenter}

\author{%
\makebox[\textwidth][c]{%
\textbf{Xinbao Qiao}\textsuperscript{1}\quad \  \
\textbf{Bokai Hou}\textsuperscript{2}\quad \ \
\textbf{Peihua Mai}\textsuperscript{3,}\thanks{\protect\hypertarget{dwb-corresponding-authors}{}Corresponding authors: \texttt{peihua.mai@nusricq.cn, wenjingyan@cuhk.edu.hk}.}\quad \ \
\textbf{Wenqian Li}\textsuperscript{1}
 \quad \ \
\textbf{Wenjing Yan}\textsuperscript{1,\hyperlink{dwb-corresponding-authors}{*}}
}\\
\makebox[\textwidth][c]{%
\textbf{Ying-Jun Angela Zhang}\textsuperscript{1}}\\[2pt]
{\normalfont\small \textsuperscript{1}The Chinese University of Hong Kong\quad
\textsuperscript{2}Fudan University}\quad
{\normalfont\small \textsuperscript{3}NUS (Chongqing) Research Institute}%
}

\hypersetup{pdftitle={Decentralized Free-Support Barycenter},
  pdfauthor={Xinbao Qiao, Bokai Hou, Peihua Mai, Wenqian Li, Wenjing Yan, Ying-Jun Angela Zhang}}

\iclrfinalcopy
\begin{document}

\maketitle

\begin{abstract}
We study the decentralized computation of free-support Wasserstein barycenters (WBs) problem over arbitrary connected undirected graphs. Existing decentralized WB methods typically prescribe a shared support and optimize only its associated weights. Although this formulation leads to a tractable convex consensus problem, it prevents the WB support from adapting to the geometry of the input measures. We instead propose a decentralized free-support WB solver that learns continuously movable locations.
We establish theoretical guarantees under two distinct aggregation schemes: under fully connected aggregation, we prove monotone MM descent and a best-iterate Clarke-stationarity guarantee; under gossip-based aggregation, we characterize two regimes: using a fixed gossip depth yields topology-dependent bounds on disagreement and the network-average update, whereas increasing gossip sufficiently over rounds ensures that disagreement vanishes and every accumulation point of the exact-transport iterates is Clarke stationary. To our knowledge, this is the first fully decentralized framework for $p$-WB computation for arbitrary $p$ with continuously movable support locations.
Experiments on synthetic measures, image distributions, and 3D point clouds show that learning movable supports improves both barycenter quality and resource efficiency. Compared with representative fixed-support decentralized solvers, our method achieves lower WB objectives and better geometric fidelity while reducing computation and communication by up to three orders of magnitude, with reductions exceeding three orders of magnitude.
Code is available at \href{https://github.com/XinbaoQiao/Decentralized-Free-Support-Wasserstein-Barycenter}{\faGithub~GitHub}.
\end{abstract}

\definecolor{TeaserBlue}{HTML}{1F45D8}
\newsavebox{\TeaserFigureBox}
\newlength{\TeaserFigureW}
\newlength{\TeaserFigureH}
\newcommand{\TeaserRefHeaderFont}{\fontsize{7.6pt}{8.6pt}\selectfont\bfseries}
\newcommand{\TeaserRefFont}{\fontsize{7.2pt}{8pt}\selectfont}
\newcommand{\TeaserRef}[2]{\hyperlink{cite.#1}{\textcolor{TeaserBlue}{#2}}}

\newcommand{\TeaserLinkedFigure}[2][\linewidth]{%
  \sbox{\TeaserFigureBox}{\includegraphics[width=#1]{#2}}%
  \setlength{\TeaserFigureW}{\wd\TeaserFigureBox}%
  \setlength{\TeaserFigureH}{\ht\TeaserFigureBox}%
  \begin{tikzpicture}
    \node[anchor=south west,inner sep=0pt,outer sep=0pt] (TeaserImage) at (0,0)
      {\usebox{\TeaserFigureBox}};%
    \node[anchor=center,inner sep=0pt,text=TeaserBlue,font=\TeaserRefHeaderFont]
      at ($(TeaserImage.south west)+(0.2323\TeaserFigureW,0.260\TeaserFigureH)$)
      {Representative algorithms};%
    \node[anchor=center,inner sep=0pt,font=\TeaserRefFont]
      at ($(TeaserImage.south west)+(0.2323\TeaserFigureW,0.210\TeaserFigureH)$)
      {\TeaserRef{NEURIPS2018_161882dd}{Dvurechensky et al., NeurIPS'18}};%
    \node[anchor=center,inner sep=0pt,font=\TeaserRefFont]
      at ($(TeaserImage.south west)+(0.2323\TeaserFigureW,0.155\TeaserFigureH)$)
      {\TeaserRef{pmlr-v97-kroshnin19a}{Kroshnin et al., ICML'19}};%
  \end{tikzpicture}%
}

\vspace{-1.25em}
\begin{figure}[H]
    \centering
    \TeaserLinkedFigure[0.7\linewidth]{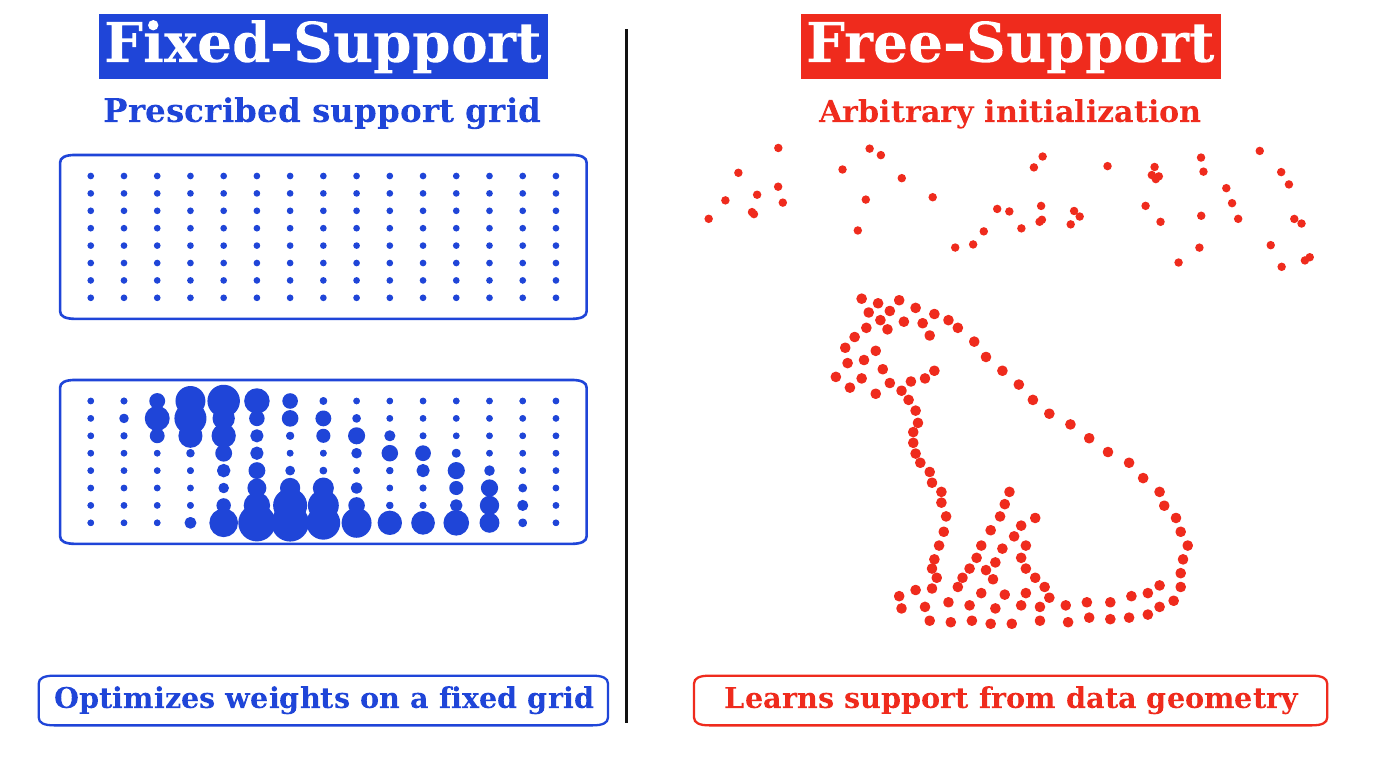}
    \vspace{-1.3em}
    \caption{
    \textbf{Fixed-support vs. free-support WBs computed over a decentralized network.}
    }
    \label{fig:fixed_vs_free_support}
\end{figure}
\vspace{-1.5em}

\section{Introduction}
\label{sec:introduction}
\vspace{-0.25em}
Wasserstein barycenters (WBs) provide a geometry-aware notion of averaging probability distributions. Since the seminal formulation by \citet{doi:10.1137/100805741}, WBs have become a standard tool for aggregating probability measures by minimizing the total optimal transport cost to a collection of input distributions. Unlike Euclidean averaging, which mixes mass pointwise, Wasserstein barycenters preserve the spatial structure of mass and have been widely used in imaging, statistics, machine learning, and distributional data analysis \citep{JMLR:v22:20-588}.

In many applications, the input measures are naturally distributed across a network of agents, sensors, or clients. This has motivated the decentralized Wasserstein barycenter problem, in which each node observes only its local distribution and communicates with its neighbors. Early work by \citet{BISHOP20148662} studied Wasserstein consensus over networks of probability measures, while \citet{8619160} developed a distributed optimization framework for computing Wasserstein barycenters over communication graphs. Subsequent work further improved scalability and complexity guarantees by combining entropy-regularized optimal transport, stochastic gradients, dual reformulations, quantized communication, time-varying networks, and decentralized Sinkhorn updates \citep{NEURIPS2018_161882dd,pmlr-v97-kroshnin19a,11312762,yufereva2024decentralized,baheri2025geometry}.

However, most existing decentralized barycenter solvers with provable guarantees adopt a common structural simplification: the barycenter is represented on a support fixed in advance and shared by all agents. For example, \citet{NEURIPS2018_161882dd} explicitly prescribe the discrete support of the barycenter, while \citet{pmlr-v97-kroshnin19a} study decentralized algorithms in the histogram setting, where the barycenter is represented over a predefined support. Under this formulation, all agents work within the same fixed coordinate system, and agreement between their local barycenter estimates reduces to a standard vector consensus problem. This structure enables convex dual formulations and convergence guarantees based on distributed first-order optimization.

The free-support setting changes which variables are learned. Fixed-support solvers prescribe atom locations and optimize masses, yielding a convex problem over a shared coordinate system. Free-support formulation optimizes the locations of the $m$ atoms, allowing the barycenter support to adapt to the data geometry, which is generally nonconvex. Following \citet{pmlr-v32-cuturi14}, we use \emph{free-support} to mean that the support are not fixed in advance. This choice of free-support WB isolates geometric adaptation and gives a clear atom budget, but it also removes the fixed coordinates that simplify consensus. Accordingly, \citet{NEURIPS2020_3a029f04} describe free-support WB computation as \textit{notoriously difficult to solve}, and \citet{doi:10.1137/21M1390062} show that WB computation is \textit{NP-hard} in general. Furthermore, \citet{pmlr-v32-cuturi14} and  \citet{borgwardt2021computational} highlight the substantial computational cost and hardness of repeatedly solving large-scale OT problems.

Decentralization amplifies this gap. Each agent must construct a geometric support update from its own measure and local optimal transport plan, while finite neighbor communication leaves the local support estimates imperfectly aligned. A solver must therefore handle both the nonconvexity of moving locations and the graph-induced error in aggregating their update directions. Motivated by this combination, we study free-support WB computation over arbitrary connected undirected graphs. To our knowledge, this is the first fully decentralized  framework for $p$-WB computation for arbitrary $p$ with continuously movable support locations. Our core contributions are threefold:

\textbf{Technically,} a decentralized majorization–minimization framework for free-support WBs with continuously movable supports. For the quadratic cost, each agent computes a closed-form barycentric target from its local OT plan, interpolates its support toward this target, and mixes the resulting supports through finite-step neighbor gossip without sharing local measures or transport plans. For any finite Wasserstein exponent, the framework extends to decentralized convex Euclidean Fréchet aggregation, which can be implemented via a decentralized inner solver.
\vspace{-0.03em}

\textbf{Theoretically},
convergence guarantees across different communication regimes. \textbf{(i)} Under fully connected aggregation, we establish monotone MM descent and an $\mathcal{O}(1/R)$ best-iterate Clarke-stationarity residual bound. \textbf{(ii)} With fixed-depth gossip, we derive topology-dependent bounds on inter-agent disagreement and $\mathcal{O}(1/R+\rho^S)$ on the best-iterate network-average update residual. Under additional conditions, fixed-depth gossip also achieves eventual linear convergence. \textbf{(iii)} With summable gossip errors, disagreement vanishes and every accumulation point is Clarke stationary, with an $\mathcal{O}(1/R)$ best-iterate residual bound. We further provide graph-dependent logarithmic and graph-independent squared-logarithmic gossip schedules ensuring summable errors.
\vspace{-0.03em}

\textbf{Empirically}, a broad empirical evaluation of representation quality, resource use, and downstream utility. We evaluate on synthetic distributions, image measures, sharp geometric structures, three-dimensional point clouds, and cooperative distributionally robust optimization. The experiments jointly examine Wasserstein objective quality, preservation of geometric structure, computation and communication costs, sensitivity to graph topology and local transport solvers, and the utility of the learned barycenter in a downstream robust-learning task. 
Compared with representative fixed-support decentralized solvers, free-support method achieves lower WB objectives and better geometric fidelity while reducing computation and communication by up to three orders of magnitude.
\begin{figure}[H]
    \centering
    \includegraphics[width=1\linewidth]{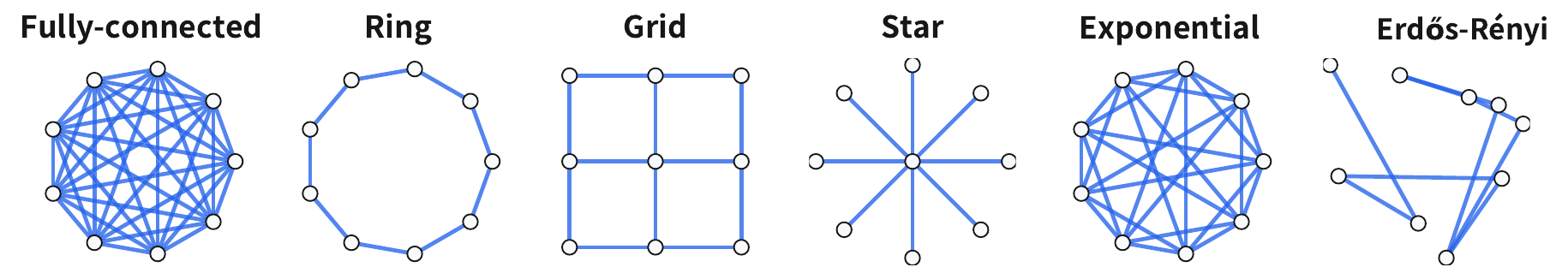}
    \vspace{-1.5em}
    \caption{\textbf{Representative communication topologies.} Nodes denote agents and edges denote one-hop communication links. The examples include fully connected, ring, grid, star, exponential, and Erd\H{o}s--R\'enyi graphs, covering a range of connectivity patterns relevant to gossip mixing.}
    \label{fig:topology_gallery}
\end{figure}
\section{Preliminaries}
\label{sec:preliminaries}

\subsection{Decentralized Gossip Communication Network}
Notation is summarized in \cref{tab:notation}.
Let $n$ denote the number of agents and let $[n]=\{1,\ldots,n\}$. 
The agents communicate over an undirected connected graph $\mathcal G=([n],\mathcal E)$. 
Agent $i$ exchanges messages only with its one-hop neighbors 
$\mathcal N_i=\{j\in[n]:(i,j)\in\mathcal E\}$, as illustrated in \cref{fig:topology_gallery}. 
The figure shows representative topologies with different communication densities and mixing behaviors. 
Our analysis is not tied to any specific topology and only requires the graph to be connected and the mixing matrix to satisfy \cref{def:communication_matrix}. 
Details of graph families are provided in \cref{app:network_topologies}.

\begin{mdframed}[style=MyFrame2]
\begin{definition}[\textbf{Communication Matrix}]
\label{def:communication_matrix}
    The network topology is characterized by a symmetric $(\mathbf{W} = \mathbf{W}^\top)$, doubly stochastic (row sums: $\mathbf W\mathbf 1=\mathbf 1$,
    column sums: $\mathbf 1^\top \mathbf W=\mathbf 1^\top$) mixing matrix $\mathbf{W} \in \mathbb{R}^{n \times n}$. Each entry $w_{ij}$ represents the weight assigned by node $i$ to the information received from node $j$. For $i\neq j$, $w_{ij}>0$ if and only if $(i,j)\in\mathcal E$ and otherwise $w_{ij}=0$. For all $1 \leq i \leq n$, the diagonal entries satisfy $w_{ii} = 1 - \sum_{j \neq i} w_{ij} > 0$ to ensure self-weighting.
\end{definition}
\end{mdframed}

\vspace{-1em}
Given same-dimensional local variables
$\{\mathbf Z_i\}_{i=1}^{n}$, one gossip step updates agent $i$ as
$\mathbf Z_i^{+}
=
\sum_{j=1}^{n}w_{ij}\mathbf Z_j$.
Intuitively, each agent replaces its local estimate by a weighted average of the estimates received from its neighbors and itself. 
Since $w_{ij}=0$ for non-neighboring nodes, this update uses one-hop communication. 
In this paper, $\mathbf Z_i$ represents a local barycenter estimate,
specifically its support matrix. We next characterizes the property of communication matrix $\mathbf W$.

\begin{property}[\textbf{Mixing Contraction}]
\label{property:mixing_contraction}
Let $\mathbf W$ satisfy \cref{def:communication_matrix} and let the induced communication graph be connected. 
Define $\mathbf J=\frac{1}{n}\mathbf 1\mathbf 1^\top$ and
$\rho=\|\mathbf W-\mathbf J\|_2<1$. For any stacked local variable
$\mathbf Z\!=\![\mathrm{vec}(\mathbf Z_1)^\top;\ldots;
\mathrm{vec}(\mathbf Z_n)^\top]$ with equally sized blocks, after $S$ gossip rounds,
\begin{equation}
    \mathbf J\mathbf W^S\mathbf Z=\mathbf J\mathbf Z,
    \qquad
    \|(\mathbf I_n-\mathbf J)\mathbf W^S\mathbf Z\|_F
    \leq
    \rho^S
    \|(\mathbf I_n-\mathbf J)\mathbf Z\|_F .
\end{equation}
Here $\mathbf W^S\mathbf Z$ denotes the local variables after $S$ gossip
rounds, and $\|\cdot\|_F$ denotes the Frobenius norm.
\end{property}
Equivalently, the first identity states that gossip does not change the network average. 
The second inequality states that the disagreement among agents decays geometrically with rate $\rho^S$; a smaller $\rho$ means faster information mixing: 
denser or shortcut-enhanced topologies generally lead to smaller $\rho$ and faster mixing. Fully connected graphs are the ideal case, while sparse local-neighbor graphs such as rings typically have larger $\rho$. 
Exponential graphs improve this trade-off by adding structured long-range links that accelerate averaging without requiring full connectivity~\citep{ying2021exponential}.

\subsection{Decentralized Wasserstein Barycenter Problem}
We next formulate the Wasserstein barycenter problem over the communication network. Each agent $i\in[n]$ holds a fixed discrete probability measure $\mu_i=\sum_{\ell=1}^{N_i}q_{i,\ell}\delta_{\mathbf x_{i,\ell}}$, where $\mathbf x_{i,\ell}\in\mathbb R^d$, $q_{i,\ell}\geq 0$, and $\sum_{\ell=1}^{N_i}q_{i,\ell}=1$. We collect the masses and support locations of $\mu_i$ as $\mathbf q_i=(q_{i,1},\ldots,q_{i,N_i})^\top\in\mathbb R^{N_i}$ and $\mathbf X_i=[\mathbf x_{i,1},\ldots,\mathbf x_{i,N_i}]^\top\in\mathbb R^{N_i\times d}$, respectively.
We represent the barycenter by $m$ weighted atoms, $\mathcal B(\mathbf a,\mathbf B)=\sum_{k=1}^{m}a_k\delta_{\mathbf b_k}$, where $\mathbf a\in\Delta_m:=\{\mathbf a\in\mathbb R_+^m:\mathbf1_m^\top\mathbf a=1\}$ and $\mathbf B=[\mathbf b_1,\ldots,\mathbf b_m]^\top\in\mathbb R^{m\times d}$ contain the masses and locations, respectively. The local measures remain fixed, while the barycenter masses and support locations can be learned.

Most existing decentralized Wasserstein barycenter solvers prescribe a common barycenter support shared by
all agents~\citep{8619160,NEURIPS2018_161882dd,pmlr-v97-kroshnin19a,
dvinskikh2021decentralized,zhang2023asynchronous,baheri2025geometry}.
This common support provides a fixed coordinate system in which local
barycenter representations can be coordinated through standard vector
consensus.
We instead allow the barycenter atom locations to move, so the support
matrix $\mathbf B$ must be learned and coordinated across the decentralized network. This leads to the following problem.
\begin{mdframed}[style=MyFrame2]
\vspace{-0.35em}
\begin{definition}[\textbf{Decentralized Free-Support Wasserstein Barycenter Problem}]
\label{def:decentralized_free_support_wb}
Given measures $\{\mu_i\}_{i=1}^{n}\subset\mathcal P_p(\mathbb R^d)$ held by agents, the general problem is to compute $\mathcal B(\mathbf a^\star,\mathbf B^\star)$, where
\vspace{-0.8em}
\begin{equation}
(\mathbf a^\star,\mathbf B^\star)\in
\mathop{\arg\min}_{\mathbf a\in\Delta_m,\,\mathbf B\in\mathbb R^{m\times d}}
\frac1n\sum_{i=1}^{n}
\mathbb W_p^p \Big(\sum_{k=1}^{m}a_k\delta_{\mathbf b_k},\mu_i\Big),
\vspace{-0.25em}
\end{equation}
using only local computation and neighbor communication. Here $\mathbb W_p$ is defined in \cref{app:def_wasserstein} and both the masses and support locations are optimization variables.
\end{definition}
\vspace{-0.75em}
\end{mdframed}
\vspace{-0.75em}
To ablate the effect of weight optimization and isolate the contribution of learning support locations, the main text fixes $\mathbf a=m^{-1}\mathbf1_m$ and optimizes only the support. Joint weight--support optimization is described in \cref{app:joint_weights_support}.
In this specialization, each agent keeps the common mass vector $\mathbf a=m^{-1}\mathbf1_m$ and maintains a local support matrix $\mathbf B_i=[\mathbf b_{i,1},\ldots,\mathbf b_{i,m}]^\top$. 

\begin{property}[\textbf{Wasserstein Geodesics}, \citet{ambrosio2005gradient,kolouri2017optimal}]
\label{property:geodesics}
Assume that there exists an optimal transport map $\mathsf T$ pushing $\alpha$ to $\beta$. 
For any $\eta \in [0,1]$, the McCann interpolation $Y\! =\! ((1-\eta)\mathbf{I}_d + \eta\mathsf T)_{\#}\alpha$~\citep{mccann1997convexity}
lies on a constant-speed Wasserstein geodesic and satisfies
\begin{equation}
    \mathbb{W}_p(\alpha, \beta) = \mathbb{W}_p(\alpha, Y) + \mathbb{W}_p(Y, \beta).
\end{equation}
\end{property}

\begin{property}[\textbf{Displacement Interpolation}, \citet{mccann1997convexity,courty2018learning,peyre2019computational}]
\label{property:mccann}
In the continuous setting, when an optimal transport map exists, this update coincides with the standard McCann displacement interpolation along the Wasserstein geodesic. In the discrete atomic setting, the optimal map in McCann's interpolation is approximated by the barycentric-projection relocation induced by an optimal coupling. 
For the atomic barycenter $\mathcal B=\sum_{k=1}^{m}a_k\delta_{\mathbf b_k}$ and the local empirical measure $\mu_i$, let 
$\pi_i^\star=(\pi_{i,k\ell}^{\star})_{k,\ell}\in\Pi(\mathbf a,\mathbf q_i)$ be an optimal coupling, where $\Pi(\mathbf a,\mathbf q_i)$ denotes the discrete coupling set with marginals $\mathbf a$ and $\mathbf q_i$. 
The projection matrix is
$
\mathbf T_i
=
\operatorname{diag}(\mathbf a)^{-1}\pi_i^\star\mathbf X_i
$,
and the interpolation from $\mathbf B$ toward $\mu_i$ is approximately realized by
$
\mathbf Y_i=(1-\eta)\mathbf B+\eta\mathbf T_i.
$
\end{property}

\vspace{-0.75em}
\definecolor{InterpColor}{HTML}{4477AA} 
\definecolor{GossipColor}{HTML}{CC6677} 
\section{Methodology}
\label{sec:method}
\textbf{Main Intuition.}
We first present the algorithm for discrete measures and the equal-mass $\mathbb W_2$ representation defined above. The same support-update principle extends to continuous measures with optimal couplings by \cref{property:geodesics}.
We use a majorization--minimization (MM) framework. For $\mathbf a=m^{-1}\mathbf1_m$ and support matrix $\mathbf B=[\mathbf b_1,\ldots,\mathbf b_m]^\top$, define
\vspace{-1em}

\begin{equation}
    \label{eq:method_global_objective}
    F(\mathbf B)
    =
    \frac{1}{n}
    \sum_{i=1}^{n}
    \mathbb W_2^2
    \Big(
    \sum_{k=1}^{m}a_k\delta_{\mathbf b_k},
    \mu_i
    \Big) =  \frac{1}{n} \sum_{i=1}^{n} \min_{\pi_i \in \Pi(\mathbf{a},\mathbf{q}_i)} \sum_{k=1}^{m}\sum_{\ell=1}^{N_i} \pi_{i,k\ell} \Vert{}\mathbf{b}_k - \mathbf{x}_{i,\ell}\Vert{}_2^2.
    \vspace{-0.25em}
\end{equation}
At round $r$, agent $i$ computes an optimal coupling
$\pi_i^{(r)}\in\Pi(\mathbf a,\mathbf q_i)$ between
$\mathcal B(\mathbf B^{(r)})$ and $\mu_i$. For any round-$r$ plans, $\mathcal Q^{(r)}$ majorizes $F$.
Freezing the plans selected at round $r$ gives the quadratic surrogate
\vspace{-0.9em}
\begin{equation}
    \label{eq:method_mm_surrogate}
   \text{\textbf{Majorization:}\quad} \mathcal Q^{(r)}(\mathbf B)
    =
    \frac{1}{n} \sum_{i=1}^{n}
    \sum_{k=1}^{m}\sum_{\ell=1}^{N_i}
    \pi_{i,k\ell}^{(r)}
    \|\mathbf b_k-\mathbf x_{i,\ell}\|_2^2.
    \vspace{-0.25em}
\end{equation}
It is tangent at a common support when all plans are optimal. The closed-form minimizer of $\mathcal Q^{(r)}$ is
\vspace{-0.9em}

\begin{equation}
\label{eq:method_global_target}
    \text{\textbf{Minimization:}\quad} \mathbf T^{(r)}
    =\frac{1}{n}\sum_{i=1}^{n} \mathbf T_i^{(r)}=
    \frac{1}{n}\sum_{i=1}^{n}
    \operatorname{diag}(\mathbf a)^{-1}
    \pi_i^{(r)}\mathbf X_i.
    \vspace{-0.35em}
\end{equation}
Where $\mathbf T_i^{(r)}=\operatorname{diag}(\mathbf a)^{-1}\pi_i^{(r)}\mathbf X_i$
is agent $i$'s barycentric target. We use $\mathbf T^{(r)}$ for the average of the computed local targets under
\emph{every} communication topology.
Since exact OT couplings may vary non-smoothly with atoms, we use a \textbf{exponential moving average}
$\mathbf Y_i^{(r)}=(1-\eta_r)\mathbf B_i^{(r)}+\eta_r\mathbf T_i^{(r)}$.  
The parameter $\eta_r\in(0,1]$ balances responsiveness to local OT directions and consensus stability. We use a constant $\eta_r=\eta$ in our theoretical analysis and experiments, while the formulation also accommodates adaptive schedules, such as \textit{cosine annealing}, for progressively smoother updates.

In a fully connected or exact-consensus setting, this target can be obtained by direct all-agent aggregation. In the decentralized setting, agents approximate this global aggregation through interpolation followed by finite-step gossip, which uses only gossip communication and incurs a mixing error controlled by \cref{property:mixing_contraction}.
We now formally characterize the decentralized barycenter algorithm.
\vspace{-0.5em}
\paragraph{\ding{182} Initialization.}
Each agent independently initializes its own ordered support, for example, by sampling its atoms from a Gaussian distribution: $\mathbf B_i^{(0)} \overset{\mathrm{i.i.d.}}{\sim}\mathcal N(0,\mathbf{I}),$ for every $i\in[n]$. The row order supplies common trajectory labels for gossip, and it does not constrain the locations after initialization, and every atom remains movable throughout optimization.
\vspace{-0.95em}
\paragraph{\ding{183} Interpolation.}
At round $r$, agent $i$ computes an optimal coupling $\pi_i^{(r)}$ between its current barycenter estimate $\mathcal B_i^{(r)}=\sum_{k=1}^{m}a_k\delta_{\mathbf b_{i,k}^{(r)}}$ and its local measure $\mu_i=\sum_{\ell=1}^{N_i}q_{i,\ell}\delta_{\mathbf x_{i,\ell}}$:
\vspace{-0.75em}
\begin{equation}
    \label{eq:method_ot}
    \pi_i^{(r)}
    \in
    \mathop{\arg\min}_{\pi\in\Pi(\mathbf a,\mathbf q_i)}
    \sum_{k=1}^{m}\sum_{\ell=1}^{N_i}
    \pi_{k\ell}\|\mathbf b_{i,k}^{(r)}-\mathbf x_{i,\ell}\|_2^2 .
\end{equation}
Following the barycentric interpolation in \cref{property:mccann}, this coupling induces the local barycentric projection
$\mathbf T_i^{(r)}
    =
    \operatorname{diag}(\mathbf a)^{-1}\pi_i^{(r)}\mathbf X_i.$
The $k$-th row of $\mathbf T_i^{(r)}$ is the local target position of atom $k$ under the OT plan.
Then, agent $i$ takes a interpolation step for exponential moving average (EMA):
\begin{equation}
    \label{eq:method_interpolation}
    {\color{InterpColor}
    \mathbf Y_i^{(r)}
    =
    (1-\eta_r)\mathbf B_i^{(r)}+
    \eta_r\mathbf T_i^{(r)}
    ,
    \qquad \eta_r\in(0,1].}
\end{equation}
This moves each labeled row along the barycentric displacement induced by its current OT plan.
\vspace{-0.5em}
\paragraph{\ding{184} Gossip.}
After interpolation, each agent exchanges its intermediate support matrix
$\mathbf Y_i^{(r)}$ only with its neighbors $\mathcal N_i$.
Only the $m\times d$ support matrix is exchanged, while local samples and transport plans stay at their agents.
At round $r$, this communication uses a finite number $S_r$ of gossip steps with the mixing
matrix $\mathbf W$. Equivalently, after
these $S_r$ message-passing steps, agent $i$ obtains
\begin{equation}
    \label{eq:method_gossip}
    {\color{GossipColor}
    \mathbf B_i^{(r+1)}
    =
    \sum_{j=1}^{n}[\mathbf W^{S_r}]_{ij}\mathbf Y_j^{(r)}
    } .
\end{equation}
\vspace{-1.3em}

Combining the three operations gives the Interpolation-Then-Gossip (ITG) update
\begingroup
\setlength{\fboxsep}{4pt}
\begin{equation}
\tag{ITG}
\label{eq:method_compact}
\colorbox{gray!10}{$\displaystyle
\mathbf B_i^{(r+1)}
=
\sum_{j=1}^{n}[\mathbf W^{S_r}]_{ij}
\left[
(1-\eta_r)\mathbf B_j^{(r)}
+
\eta_r\operatorname{diag}(\mathbf a)^{-1}\pi_j^{(r)}\mathbf X_j
\right]
$}
\end{equation}
\endgroup
\vspace{-1.15em}
\begin{algorithm}[H]
\caption{\textbf{Decentralized Free-Support $\mathbb W_2$ Barycenter Solver}}
\label{alg:interpolation_then_gossip}
\begin{algorithmic}[1]
\REQUIRE local measures $\{\mu_i\}$, atoms $m$, outer rounds $R$, gossip depths $\{S_r\}$, stepsizes $\{\eta_r\}$
\STATE Initialize $\mathbf B_i^{(0)}=\mathbf B^{(0)}$ and $\mathbf a=\frac{1}{m}\mathbf 1_m$ for all agents.
\FOR{$r=0,1,\ldots,R-1$}
    \FOR{each agent $i$ in parallel}
        \STATE Compute an exact $\pi_i^{(r)}\in\Pi(\mathbf a,\mathbf q_i)$ by local OT between $(\mathbf B_i^{(r)},\mathbf a)$ and $(\mathbf X_i,\mathbf q_i)$.
        \STATE {\color{InterpColor} EMA: Interpolation $\mathbf Y_i^{(r)}=(1-\eta_r)\mathbf B_i^{(r)}+\eta_r\mathbf T_i^{(r)}$, where $\mathbf T_i^{(r)}=\operatorname{diag}(\mathbf a)^{-1}\pi_i^{(r)}\mathbf X_i$.}
    \ENDFOR
    \STATE {\color{GossipColor} Run $S_r$ gossip steps over
$\{\mathbf Y_i^{(r)}\}_{i=1}^{n}$ and set
$\mathbf B_i^{(r+1)}=\sum_j[\mathbf W^{S_r}]_{ij}\mathbf Y_j^{(r)}$.}
\ENDFOR
\RETURN Local support estimates $\{\mathbf B_i^{(R)}\}_{i=1}^{n}$.
\end{algorithmic}
\end{algorithm}
\vspace{-0.75em}

\begin{remark}[\textbf{Generalized $\mathbb W_p$ Barycenter Solver}]
Within our MM framework, the case $p=2$ yields a quadratic support subproblem after freezing the optimal transport plans, whose minimizer is simply the arithmetic average of the barycentric projections. Notably, our analysis framework effectively accommodates both centralized and decentralized settings. Existing centralized free-support methods, such as those by \citet{pmlr-v32-cuturi14} and \citet{you2025particle}, are developed exclusively for the squared $\mathbb{W}_2$ barycenter objective, which corresponds to a special case of our framework in the centralized setting. However, our construction naturally extends to any finite $p \in [1, \infty)$. For $p \neq 2$, the support update transforms into an atom-wise Euclidean $p$-Fréchet problem, which is solved as a decentralized convex subproblem rather than through linear averaging. Thus, the $\mathbb{W}_2$ barycenter update is merely a closed-form special case of our broader decentralized $\mathbb{W}_p$ framework. For details on the inner convex solver of the $\mathbb{W}_p$ barycenter, please refer to \cref{app:generalized_wp_solver}.
\end{remark}

\clearpage
\section{Theoretical Analysis}
\label{sec:theory}

We state the theoretical guarantees of \cref{eq:method_compact} in \cref{alg:interpolation_then_gossip}. All algorithmic objects have been defined in \cref{sec:preliminaries,sec:method}. Throughout the main analysis, $\eta_r\equiv\eta\in(0,1]$ and local transport problems are solved exactly, e.g., by the network simplex algorithm \cite{orlin1997polynomial,peyre2019computational}. An auxiliary exact entropy-regularized result is deferred to \cref{app:entropic_variant,app:proof:arbitrary_topology_sinkhorn_rate}. Experiments are conducted with a fixed gossip depth, while \cref{cor:increasing_gossip_clarke_stationarity} establishes asymptotic Clarke stationarity of exact transport as the depth increases. We first introduce the following assumption.

\begin{assumption}
\label{assump:exact_compact_support}
There exists a compact convex set $\mathcal K\subset\mathbb R^d$ containing every initial barycenter atom and every positive-mass local support point. Let $D_{\mathcal K}=\sup_{\mathbf x,\mathbf y\in\mathcal K}\|\mathbf x-\mathbf y\|_2$.
\end{assumption}

\subsection{Fully Connected Aggregation}
\label{subsec:theory_fully_connected}

\textbf{Notation.} For the network average $\bar{\mathbf B}^{(r)}=n^{-1}\sum_i\mathbf B_i^{(r)}$,
we use one displacement residual in both communication regimes:
$\Delta(\mathbf B;\mathbf T)=\frac1m\|\mathbf T-\mathbf B\|_F^2,\
\Delta^{(r)}=\Delta(\bar{\mathbf B}^{(r)};\mathbf T^{(r)}).$

Under fully connected aggregation, $\bar{\mathbf B}^{(r)}=\mathbf B^{(r)}$ and
\cref{eq:method_compact} becomes
$\mathbf B^{(r+1)}=(1-\eta)\mathbf B^{(r)}+\eta\mathbf T^{(r)}$.
For any selected exact plans, \cref{prop:exact_clarke_interpretation} gives
$\boldsymbol\xi^{(r)}:=2m^{-1}(\mathbf B^{(r)}-\mathbf T^{(r)})
=\nabla\mathcal Q^{(r)}(\mathbf B^{(r)})\in\partial^C F(\mathbf B^{(r)})$.
Hence $\Delta^{(r)}=(m/4)\|\boldsymbol\xi^{(r)}\|_F^2$ and
$\operatorname{dist}^2(0,\partial^C F(\mathbf B^{(r)}))\le4\Delta^{(r)}/m$.
With $\gamma_\eta=\eta(2-\eta)$, we obtain the following descent and stationarity bounds.

\begin{mdframed}[style=MyFrame1]
\vspace{-0.5em}
\begin{restatable}[\textbf{Monotonicity and Best-Iterate Clarke-Subgradient Bound}]{theorem}{thmFCExactDescentRate}
\label{thm:fc_exact_descent_rate}
Let $\{\mathbf B^{(r)}\}_{r\ge0}$ be any fully-connected aggregation sequence generated under arbitrary exact optimal-plan selections, and let $F_m^{\inf}$ be the infimum of $F$ over the $m$-atom support family. Then $F(\mathbf B^{(r+1)})\le F(\mathbf B^{(r)})-\gamma_\eta\Delta^{(r)}$ for every $r\ge0$. Moreover, for every $R\ge1$,
\begin{equation}
\min_{0\le r<R}\Delta^{(r)}
\le
\frac{F(\mathbf B^{(0)})-F_m^{\inf}}{R\gamma_\eta}
=
\mathcal O(\frac1R).
\end{equation}
\end{restatable}
\vspace{-1.9em}
\end{mdframed}

\vspace{-1.5em}
\begin{proof}[\textbf{Proof Sketch}]
See the detailed proof in \cref{app:proof:fc_exact_descent_rate}. At iteration $r$, let $\pi_i^{(r)}\in\Pi(\mathbf a,\mathbf q_i)$ be an exact optimal transport plan between the current support estimate $\mathbf B^{(r)}$ and the local discrete measure $\mu_i$. For any candidate support matrix $\mathbf Z\in\mathbb R^{m\times d}$, the frozen-coupling surrogate is
\vspace{-0.3em}
\begin{equation}
    \mathcal Q^{(r)}(\mathbf Z)
    =
    \frac1n\sum_{i=1}^{n}
    \sum_{k=1}^{m}
    \sum_{\ell=1}^{N_i}
    [\pi_i^{(r)}]_{k\ell}
    \|\mathbf z_k-\mathbf x_{i,\ell}\|_2^2 .
\end{equation}
\vspace{-0.6em}
\begin{figure}[htbp]
\centering
\vspace{-0.35em}
\resizebox{\linewidth}{!}{%
\begin{tikzpicture}[
    box/.style={draw=black!70, thick, rounded corners, align=center, minimum height=1.1cm, fill=blue!5, inner sep=1.6mm},
    arrow/.style={->, thick, >=stealth},
    label/.style={font=\footnotesize, align=center}
]
    \node[box] (Fnext) at (0, 0) {$F(\mathbf B^{(r+1)})$\\ \scriptsize Next iterate};
    \node[box] (Qnext) at (4.0, 0) {$\mathcal Q^{(r)}(\mathbf B^{(r+1)})$\\ \scriptsize Surrogate next};
    \node[box] (Qcurr) at (8.5, 0) {$\mathcal Q^{(r)}(\mathbf B^{(r)})$\\ \scriptsize Surrogate current};
    \node[box] (Fcurr) at (12.2, 0) {$F(\mathbf B^{(r)})$\\ \scriptsize Current iterate};

    \draw[arrow] (Fnext) -- node[above] {\ding{172} $\le$} node[below, yshift=-0.08cm, label] {Majorization\\(Frozen plans)} (Qnext);
    \draw[arrow] (Qnext) -- node[above] {\ding{173} $\le$} node[below, yshift=-0.08cm, label] {Minimization\\(Surrogate descent)} (Qcurr);
    \draw[arrow] (Qcurr) -- node[above] {$=$} node[below, yshift=-0.08cm, label] {Tangency\\(Current plans)} (Fcurr);

    \draw[->, very thick, dashed, blue!60]
        (Fnext.south) to[bend right=15]
        node[below, text=blue!60, font=\small\bfseries]
        {Monotonic descent: $F(\mathbf B^{(r+1)})\le F(\mathbf B^{(r)})$}
        (Fcurr.south);
\end{tikzpicture}
}
\vspace{-1.5em}
\label{fig:mm_flowchart}
\end{figure}

\vspace{-1em}
\ding{172} The first inequality follows because fixing feasible transport plans gives an upper bound on the Wasserstein objective. The equality follows because $\pi_i^{(r)}$ is optimal at the current support $\mathbf B^{(r)}$. \\
\ding{173} The middle inequality follows from relaxed minimization of the quadratic surrogate. Its minimizer is $\mathbf T^{(r)}=n^{-1}\sum_{i=1}^{n}\mathbf T_i^{(r)}$, where $\mathbf T_i^{(r)}=\operatorname{diag}(\mathbf a)^{-1}\pi_i^{(r)}\mathbf X_i$. Therefore, $\mathbf B^{(r+1)}=(1-\eta)\mathbf B^{(r)}+\eta\mathbf T^{(r)}$ is a relaxed MM step. Summing the resulting descent inequality yields the $\mathcal O(1/R)$ bound.
\end{proof}

\subsection{Arbitrary Connected Topologies}
\label{subsec:theory_arbitrary_topology}

Let $\delta_r^2=(nm)^{-1}\sum_i\|\mathbf B_i^{(r)}-\bar{\mathbf B}^{(r)}\|_F^2$
measure disagreement. The selected plans are now optimal at the local supports
$\mathbf B_i^{(r)}$; $\mathbf T^{(r)}$ and $\Delta^{(r)}$ retain their definitions.
Gossip preserves the average, so
$\Delta^{(r)}=(m\eta^2)^{-1}\|\bar{\mathbf B}^{(r+1)}-\bar{\mathbf B}^{(r)}\|_F^2$.
This residual measures network-average motion. Its Clarke-subgradient
interpretation above uses plans optimal at a common support.

\begin{mdframed}[style=MyFrame1]
\begin{restatable}[\textbf{Fixed Gossip Depth: Disagreement and Average-Update Bound}]{theorem}{thmArbitraryTopologyExactRate}
\label{thm:arbitrary_topology_exact_rate}
Under \cref{assump:exact_compact_support} and $\delta_0=0$, let $\eta\in(0,1]$ and $S_r\equiv S\ge1$. We have that
$\delta_r\le\eta D_{\mathcal K}\rho^S/[1-(1-\eta)\rho^S]$ and
$F(\bar{\mathbf B}^{(r+1)})\le F(\bar{\mathbf B}^{(r)})-\gamma_\eta\Delta^{(r)}+4D_{\mathcal K}\delta_r$. Hence, for every $R\ge1$,
\begin{equation}
\label{eq:arbitrary_topology_exact_residual}
\min_{0\le r<R}\Delta^{(r)}
\le
\frac{F(\bar{\mathbf B}^{(0)})-F_m^{\inf}}{R\gamma_\eta}
+
\frac{4\eta D_{\mathcal K}^{2}\rho^S}{\gamma_\eta[1-(1-\eta)\rho^S]}
=\mathcal O(1/R)+\mathcal O(\rho^S).
\end{equation}
\end{restatable}
\end{mdframed}
\vspace{-0.7em}
With fixed-depth gossip, we establish topology-dependent bounds on inter-agent disagreement and network-average motion. Under an increasing gossip depth with summable communication errors, we further prove asymptotic consensus and Clarke stationarity of accumulation points. Under a mild $\mathbf W^S\succeq0$ assumption, fixed-depth gossip also yields eventual linear convergence of all local supports and geometric convergence of $F(\bar{\mathbf B}^{(r)})$ to its limiting value, even from arbitrary local initializations in \cref{app:proof:arbitrary_topology_exact_rate}. We also establish a $2$-approximation under fully connected aggregation and $(2+\epsilon)$-approximation under fixed-depth gossip for public-support initialization within the atom budget in \cref{app:itg-global-approximation}. In comparison, \citet{song2025relax} achieves a $(5+O(\varepsilon))$-approximation, while \citet{10.24963/ijcai.2024/588} provides a $(2+\sqrt{\beta})^2$-approximation (approximately $9$ when $\beta\approx1$), both using clustering-based approaches. Our result achieves a smaller approximation factor while explicitly accounting for finite-depth decentralized communication under a initialization assumption.

\begin{mdframed}[style=MyFrame2]
\begin{restatable}[\textbf{Clarke-Stationary Accumulation Points with Increasing Gossip Depth}]{corollary}{corIncreasingGossipClarkeStationarity}
\label{cor:increasing_gossip_clarke_stationarity}
Under \cref{assump:exact_compact_support}, let $\eta\in(0,1]$ and choose finite integers $S_r\ge1$ so that $\sum_{r=0}^{\infty}\rho^{S_r}<\infty$. Then $F(\bar{\mathbf B}^{(r)})$ converges, $\delta_r\to0$, and $\Delta^{(r)}\to0$. Every accumulation point $\mathbf B^\star$ of the average sequence, and accumulation point of each local sequence, satisfies
$0\in\partial^C F(\mathbf B^\star)$. We have,
\begin{equation}
\label{eq:increasing_gossip_best_update}
\min_{0\le r<R}\Delta^{(r)}
\le
\frac{F(\bar{\mathbf B}^{(0)})-F_m^{\inf}+4D_{\mathcal K}\delta_0+4D_{\mathcal K}^2\sum_{t=0}^{R-1}\rho^{S_t}}{R\gamma_\eta}
=\mathcal O(1/R).
\end{equation}
\end{restatable}
\end{mdframed}
\vspace{-0.8em}
\cref{cor:increasing_gossip_clarke_stationarity} characterize the effects of finite gossip and network connectivity. For known $0<\rho<1$, $S_r=\lceil c\log(r+2)\rceil$ with $c>1/\log(1/\rho)$ gives $\mathcal O(R\log R)$ cumulative gossip. Without using $\rho$, $S_r=\lceil(\log(r+2))^2\rceil$ works for every fixed $\rho<1$ with $\mathcal O(R\log^2 R)$ gossip.
\vspace{-0.5em}
\paragraph{Entropy-regularized counterpart.}
For the entropically regularized OT variant, we further establish a stationarity guarantee for the smooth objective under a map-stability condition, assuming exact solutions to the entropic OT subproblems. The corresponding bound is presented in \cref{app:entropic_variant}.

\vspace{-0.5em}

\section{Experiments}
\label{sec:experiments}
\vspace{-0.5em}
\paragraph{\textsc{Setup}}

We compare \cref{alg:interpolation_then_gossip} with representative fixed-support decentralized WB methods~\citep{8619160,NEURIPS2018_161882dd,pmlr-v97-kroshnin19a,zhang2023asynchronous} and the centralized free-support method of \citet{pmlr-v32-cuturi14}. We omit \citet{baheri2025geometry} because the available description is not sufficient for a verifiable reproduction. Our experimental design follows established benchmarks from the corresponding literature. The Gaussian experiment follows the setting used by \citet{zhang2023asynchronous,dvinskikh2021decentralized}. The MNIST experiment follows \citet{NEURIPS2018_161882dd}. The sharp-feature experiment follows the benchmark of \citet{pmlr-v80-claici18a}. The point-cloud experiment is adapted from \citet{pmlr-v267-adamo25a}. The cooperative DRO experiment follows \citet{cherukuri2019cooperative}. We retain the original data construction, evaluation criteria, and experimental protocol whenever they are specified by the source work. We extend these benchmarks to larger decentralized networks, typically with 1,024 agents, and evaluate several communication topologies to study the effect of decentralized communication at scale.

Unless stated otherwise, the WB objective in the main solver comparisons is evaluated at the network-average support $\bar{\mathbf B}=n^{-1}\sum_i\mathbf B_i$. We therefore additionally evaluate the objectives obtained from the local supports and study the effect of a finite final gossip phase. All agents use the same ordered initialization. Local OT subproblems in the main experiments are solved by the network simplex~\citep{orlin1997polynomial}. Additional material is organized in the appendix as follows: experiment details (\cref{app:experiment-details}), robust learning (\cref{app:robust-learning}), consensus diagnostics (\cref{app:consensus-diagnostics}), solution quality (\cref{app:benchmark-results}), the Sinkhorn variant (\cref{app:solver-variants}), hyperparameter sensitivity (\cref{app:hyperparameter-sensitivity}), consensus accuracy (\cref{app:consensus-accuracy}), and resource controls (\cref{app:resource-controls}).

\newpage

\usetikzlibrary{calc,patterns}
\providecolor{BaselineRefGray}{HTML}{374151}
\providecolor{BaselineMethodFigureColor}{HTML}{B23A48}
\providecolor{BaselineUribeFigureColor}{HTML}{0072B2}
\providecolor{BaselineDvureFigureColor}{HTML}{D55E00}
\providecolor{BaselineKroshninFigureColor}{HTML}{56B4E9}
\providecolor{BaselineZhangFigureColor}{HTML}{7A5195}
\makeatletter
\@ifundefined{BaselineObjectiveBox}{\newsavebox{\BaselineObjectiveBox}}{}
\@ifundefined{BaselineObjectiveW}{\newlength{\BaselineObjectiveW}}{}
\@ifundefined{BaselineObjectiveH}{\newlength{\BaselineObjectiveH}}{}
\makeatother
\providecommand{\BaselineObjectiveLegendFont}{\footnotesize}
\providecommand{\BaselineLegendTriangle}[1]{}
\providecommand{\BaselineLegendSquare}[1]{}
\providecommand{\BaselineLegendDiamond}[1]{}
\providecommand{\BaselineLegendCircle}[1]{}
\providecommand{\BaselineLegendPlus}[1]{}
\providecommand{\BaselineLegendCross}[1]{}
\providecommand{\BaselineObjectiveLegend}{}
\providecommand{\BaselineObjectiveLinkedFigure}[2][\linewidth]{}
\renewcommand{\BaselineLegendTriangle}[1]{\begin{tikzpicture}[baseline=-0.45ex,x=1cm,y=1cm]\draw[#1,opacity=0.22,line width=5pt,line cap=round] (0,0)--(0.48,0);\draw[#1,line width=1.45pt] (0,0)--(0.48,0);\fill[#1] (0.24,0.105)--(0.125,-0.095)--(0.355,-0.095)--cycle;\filldraw[fill=#1,draw=BaselineRefGray,line width=0.35pt] (0.58,-0.105) rectangle (0.82,0.105);\path[pattern=north east lines,pattern color=white] (0.58,-0.105) rectangle (0.82,0.105);\end{tikzpicture}}
\renewcommand{\BaselineLegendSquare}[1]{\begin{tikzpicture}[baseline=-0.45ex,x=1cm,y=1cm]\draw[#1,opacity=0.22,line width=5pt,line cap=round] (0,0)--(0.48,0);\draw[#1,dashed,line width=1.45pt] (0,0)--(0.48,0);\fill[#1] (0.14,-0.10) rectangle (0.34,0.10);\filldraw[fill=#1,draw=BaselineRefGray,line width=0.35pt] (0.58,-0.105) rectangle (0.82,0.105);\path[pattern=north west lines,pattern color=white] (0.58,-0.105) rectangle (0.82,0.105);\end{tikzpicture}}
\renewcommand{\BaselineLegendDiamond}[1]{\begin{tikzpicture}[baseline=-0.45ex,x=1cm,y=1cm]\draw[#1,opacity=0.22,line width=5pt,line cap=round] (0,0)--(0.48,0);\draw[#1,dash dot,line width=1.45pt] (0,0)--(0.48,0);\fill[#1] (0.24,0.13)--(0.37,0)--(0.24,-0.13)--(0.11,0)--cycle;\filldraw[fill=#1,draw=BaselineRefGray,line width=0.35pt] (0.58,-0.105) rectangle (0.82,0.105);\path[pattern=crosshatch,pattern color=white] (0.58,-0.105) rectangle (0.82,0.105);\end{tikzpicture}}
\renewcommand{\BaselineLegendCircle}[1]{\begin{tikzpicture}[baseline=-0.45ex,x=1cm,y=1cm]\draw[#1,opacity=0.22,line width=5pt,line cap=round] (0,0)--(0.48,0);\draw[#1,dotted,line width=1.45pt] (0,0)--(0.48,0);\fill[#1] (0.24,0) circle[radius=0.105];\filldraw[fill=#1,draw=BaselineRefGray,line width=0.35pt] (0.58,-0.105) rectangle (0.82,0.105);\path[pattern=dots,pattern color=white] (0.58,-0.105) rectangle (0.82,0.105);\end{tikzpicture}}

\renewcommand{\BaselineLegendPlus}[1]{\begin{tikzpicture}[baseline=-0.45ex,x=1cm,y=1cm]\draw[#1,dash pattern=on 4pt off 1.5pt on 1pt off 1.5pt,line width=1.45pt] (0,0)--(0.48,0);\draw[#1,line width=1.45pt] (0.24,-0.11)--(0.24,0.11);\draw[#1,line width=1.45pt] (0.13,0)--(0.35,0);\filldraw[fill=#1,draw=BaselineRefGray,line width=0.35pt] (0.58,-0.105) rectangle (0.82,0.105);\path[pattern=grid,pattern color=white] (0.58,-0.105) rectangle (0.82,0.105);\end{tikzpicture}}
\renewcommand{\BaselineLegendCross}[1]{\begin{tikzpicture}[baseline=-0.45ex,x=1cm,y=1cm]\draw[#1,dash pattern=on 1pt off 1.25pt,line width=1.45pt] (0,0)--(0.48,0);\draw[#1,line width=1.45pt] (0.14,-0.11)--(0.34,0.11);\draw[#1,line width=1.45pt] (0.14,0.11)--(0.34,-0.11);\filldraw[fill=#1,draw=BaselineRefGray,line width=0.35pt] (0.58,-0.105) rectangle (0.82,0.105);\path[pattern=horizontal lines,pattern color=white] (0.58,-0.105) rectangle (0.82,0.105);\end{tikzpicture}}

\newcommand{\BaselinePaperRef}[2]{%
  \hyperlink{cite.#1}{\textcolor{darkblue}{#2}}%
}

\renewcommand{\BaselineObjectiveLegend}{%
  \begin{tabular}{@{}l@{\hspace{0.35em}}l@{}}
    \BaselineLegendTriangle{BaselineMethodFigureColor} & \cref{alg:interpolation_then_gossip}\\\noalign{\vskip0.22em}
    \BaselineLegendSquare{BaselineUribeFigureColor} & \BaselinePaperRef{8619160}{Uribe et al., CDC'18}\\\noalign{\vskip0.22em}
    \BaselineLegendDiamond{BaselineDvureFigureColor} & \BaselinePaperRef{NEURIPS2018_161882dd}{Dvurechensky et al., NeurIPS'18}\\\noalign{\vskip0.22em}
    \BaselineLegendCircle{BaselineKroshninFigureColor} & \BaselinePaperRef{pmlr-v97-kroshnin19a}{Kroshnin et al., ICML'19}\\\noalign{\vskip0.22em}
    \BaselineLegendCross{BaselineZhangFigureColor} & \BaselinePaperRef{zhang2023asynchronous}{Zhang et al., arXiv'23}
  \end{tabular}%
}

\renewcommand{\BaselineObjectiveLinkedFigure}[2][\linewidth]{%
  \sbox{\BaselineObjectiveBox}{\includegraphics[width=#1]{#2}}%
  \setlength{\BaselineObjectiveW}{\wd\BaselineObjectiveBox}%
  \setlength{\BaselineObjectiveH}{\ht\BaselineObjectiveBox}%
  \begin{tikzpicture}
    \node[anchor=south west, inner sep=0pt, outer sep=0pt] (BaselineImage) at (0,0)
      {\usebox{\BaselineObjectiveBox}};%
    \node[anchor=south west, inner sep=0pt, outer sep=0pt,
          font=\BaselineObjectiveLegendFont]
      at ($(BaselineImage.south west)+(0.755\BaselineObjectiveW,0.3\BaselineObjectiveH)$)
      {\BaselineObjectiveLegend};%
  \end{tikzpicture}%
}

\begin{figure}[t]
\vspace{-1.5em}
  \centering
  \BaselineObjectiveLinkedFigure[0.87\linewidth]{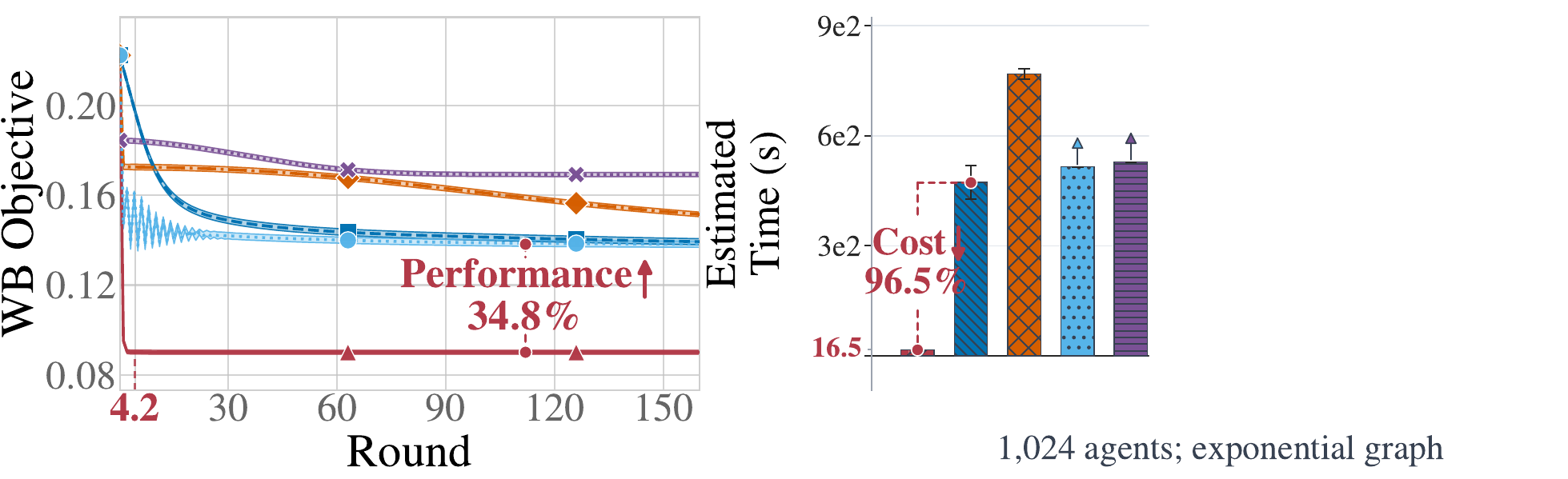}
  \vspace{-2em}
  \caption{\textbf{WB objective and wall-clock times across decentralized solvers in the Gaussian setting.}
  \textbf{Left:} mean WB objective. Shaded bands denote $\pm1$ sample standard deviation over 5 random seeds.\\
  \textbf{Right:} Wall-clock time. Upward arrows indicate that at least one run did not meet the stability criterion. The experiment uses a 1,024-agent exponential topology. More results are in \cref{tab:decentralized-baseline-comparison}.}
  \label{fig:decentralized_baseline_wb_objective_curves}
  \vspace{-0.7em}
\end{figure}

\newcommand{\costbar}[1]{%
\begin{tikzpicture}[baseline=-0.55ex]
    \pgfmathsetmacro{\barwidth}{min(max(#1,0),100)*0.0125}
    \pgfmathsetmacro{\visiblewidth}{ifthenelse(#1>0, max(\barwidth,0.045), 0)}
    \fill[gray!18] (0,0) rectangle (1.25,0.12);
    \fill[black!65] (0,0) rectangle ({\visiblewidth},0.12);
\end{tikzpicture}%
}
\newcommand{\costcell}[3]{%
\makecell[c]{#1\\[-0.08em]\costbar{#2}\\[-0.22em]{\scriptsize #3}}%
}
\newcommand{\objbar}[1]{%
\costbar{#1}%
}
\newcommand{\objcell}[3]{%
\makecell[c]{#1\\[-0.08em]\objbar{#2}\\[-0.22em]{\scriptsize #3}}%
}
\newcommand{\objrefcell}[1]{%
\makecell[c]{#1\\[-0.15em]{\scriptsize reference}}%
}

\definecolor{MNISTRefGray}{HTML}{374151}

\newsavebox{\MNISTSnapshotBox}
\newlength{\MNISTSnapshotW}
\newlength{\MNISTSnapshotH}
\newcommand{\MNISTSnapshotRefFont}{\footnotesize}

\newcommand{\MNISTSnapshotLinkedFigure}[2][\linewidth]{%
  \sbox{\MNISTSnapshotBox}{\includegraphics[width=#1]{#2}}%
  \setlength{\MNISTSnapshotW}{\wd\MNISTSnapshotBox}%
  \setlength{\MNISTSnapshotH}{\ht\MNISTSnapshotBox}%
  \begin{tikzpicture}
    \node[anchor=south west, inner sep=0pt, outer sep=0pt] (MNISTImage) at (0,0)
      {\usebox{\MNISTSnapshotBox}};%

    \node[anchor=center, inner sep=0pt, outer sep=0pt,
          text=MNISTRefGray, font=\MNISTSnapshotRefFont]
      at ($(MNISTImage.south west)+(0.166\MNISTSnapshotW,-0.035\MNISTSnapshotH)$)
      {\citet{NEURIPS2018_161882dd}};%

    \node[anchor=center, inner sep=0pt, outer sep=0pt,
          text=MNISTRefGray, font=\MNISTSnapshotRefFont]
      at ($(MNISTImage.south west)+(0.500\MNISTSnapshotW,-0.035\MNISTSnapshotH)$)
      {\citet{NEURIPS2018_161882dd}};%

    \node[anchor=center, inner sep=0pt, outer sep=0pt,
          text=MNISTRefGray, font=\MNISTSnapshotRefFont]
      at ($(MNISTImage.south west)+(0.834\MNISTSnapshotW,-0.035\MNISTSnapshotH)$)
      {(\cref{alg:interpolation_then_gossip})};%
  \end{tikzpicture}%
}
\begin{figure*}[t]
  \centering
  \MNISTSnapshotLinkedFigure[0.81\linewidth]{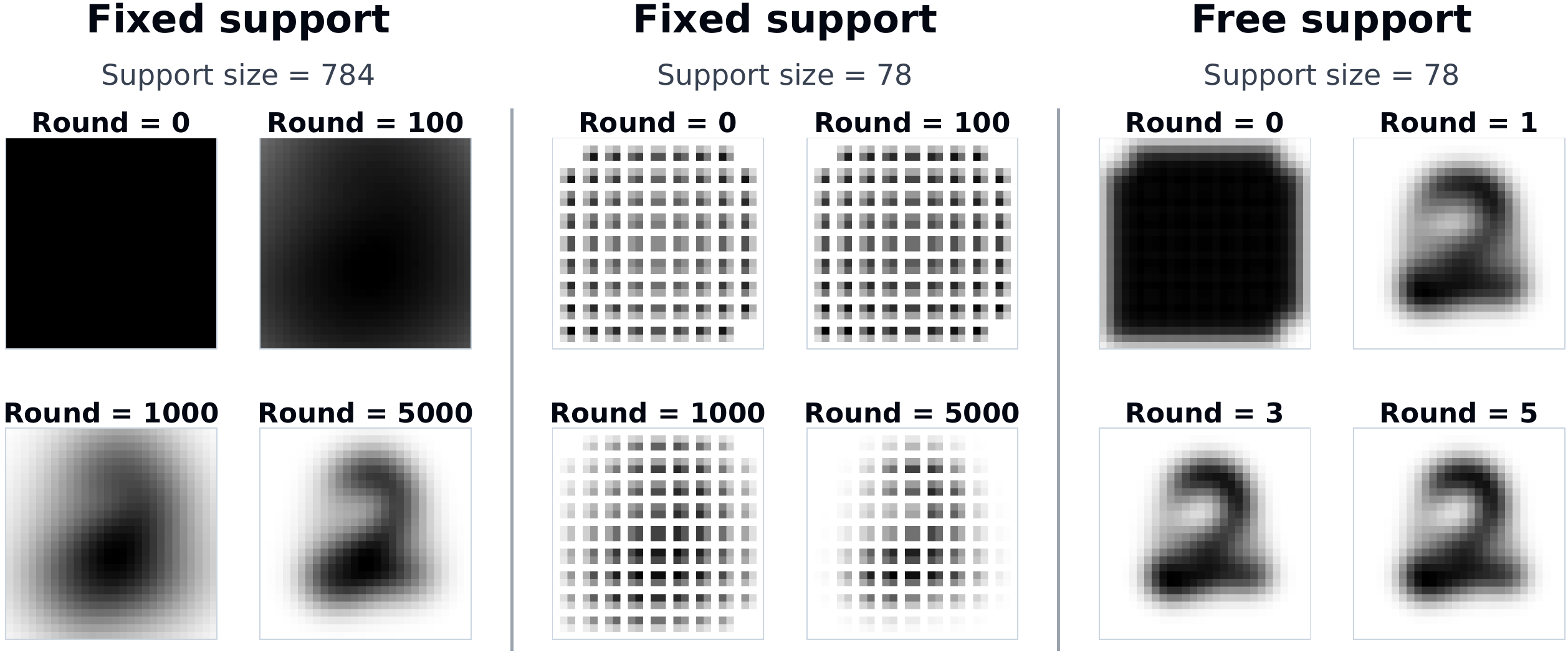}
  \vspace{-0.5em}
  \caption{\textbf{WB visualization for MNIST digit 2.}
  The experiment uses a 1,024-agent Erd\H{o}s--R\'enyi topology. Each agent holds a local measure with 784 or 78 prescribed pixel locations for fixed support and 78 movable atoms for free support. 
  More quantitative results are in \cref{tab:mnist_cost_quality}.}
  \label{fig:mnist_fixed_vs_free}
  \vspace{-0.8em}
\end{figure*}

\definecolor{PointCloudRed}{HTML}{750608}
\definecolor{PointCloudBlue}{HTML}{74A5BE}
\newsavebox{\PointCloudFigureBox}
\newlength{\PointCloudFigureW}
\newlength{\PointCloudFigureH}
\newcommand{\PointCloudRefFont}{\scriptsize\bfseries}

\newcommand{\PointCloudLinkedFigure}[2][\linewidth]{%
  \sbox{\PointCloudFigureBox}{\includegraphics[width=#1]{#2}}%
  \setlength{\PointCloudFigureW}{\wd\PointCloudFigureBox}%
  \setlength{\PointCloudFigureH}{\ht\PointCloudFigureBox}%
  \begin{tikzpicture}
    \node[anchor=south west, inner sep=0pt, outer sep=0pt] (PointCloudImage) at (0,0)
      {\usebox{\PointCloudFigureBox}};%
\node[anchor=center, inner sep=0pt, outer sep=0pt,
      text=PointCloudRed, font=\PointCloudRefFont]
  at ($(PointCloudImage.south west)+(0.350\PointCloudFigureW,0.755\PointCloudFigureH)$)
  {(\cref{alg:interpolation_then_gossip})};%

\node[anchor=center, inner sep=0pt, outer sep=0pt,
      text=PointCloudBlue, font=\PointCloudRefFont]
  at ($(PointCloudImage.south west)+(0.58\PointCloudFigureW,0.755\PointCloudFigureH)$)
  {\citet{pmlr-v32-cuturi14}};%

  \end{tikzpicture}%
}
\begin{figure}[h]
  \centering
  \vspace{-1em}
  \PointCloudLinkedFigure[0.9\linewidth]{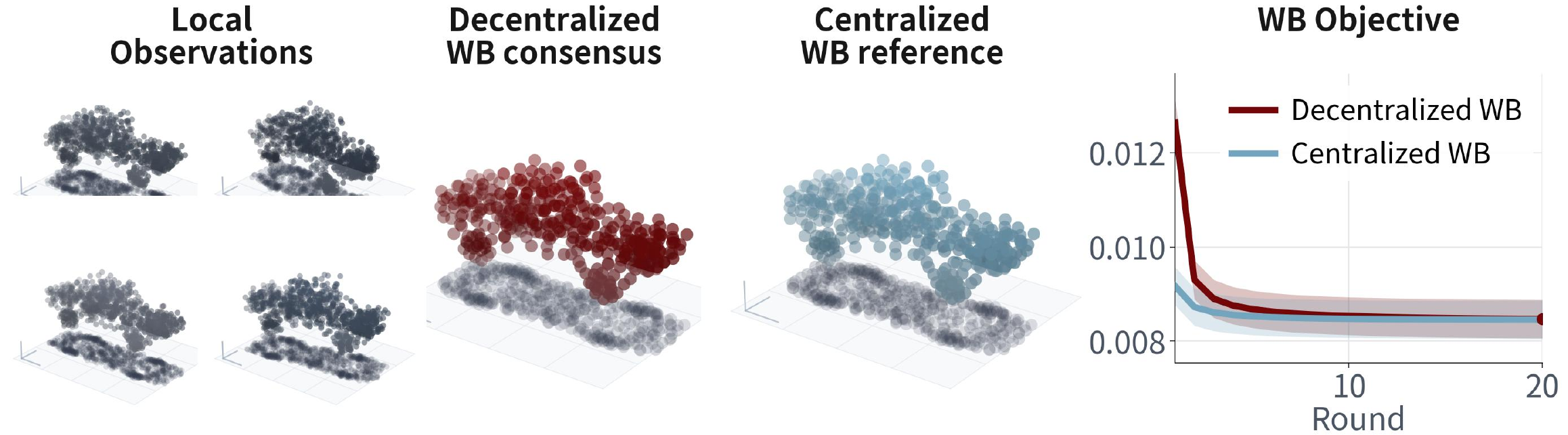}
  \vspace{-0.75em}
\caption{\textbf{WB visualization of 3D point-cloud distributions.}
Each agent holds a local perturbed measure with 1024 points, and the WB is computed with 384 atoms.
More results are in \cref{tab:pointcloud-quantitative-metrics}.}
  \label{fig:pointcloud_barycenter}
\end{figure}

\vspace{-0.6em}
\textbf{\Cref{fig:decentralized_baseline_wb_objective_curves} shows that learning the support improves objective quality and efficiency under the same 64-point budget.}
Under the common 64-location budget, \cref{alg:interpolation_then_gossip} has a $34.8\%$ lower network-average WB objective than the best reported fixed-support value. Using the best fixed-support value in each resource column, the reductions in stable rounds, computation, communication, and wall-clock time are $98.7\%$, $98.7\%$, $94.8\%$, and $96.5\%$. Additional checks on node-local WB quality, consensus accuracy, and resource costs are provided in \cref{app:consensus-diagnostics,app:consensus-accuracy,app:resource-controls}.

\textbf{\Cref{fig:mnist_fixed_vs_free} shows that only 78 movable atoms recover the geometry encoded by all 784 MNIST pixels within 5 rounds.}
At round 5, the 78-atom free-support result has a $16.2\%$ lower WB objective than the 784-location fixed-support result after $5{,}000$ rounds, where \cref{alg:interpolation_then_gossip} uses $90\%$ fewer support and $99.9\%$ fewer rounds. More results on local WB quality and fixed-support comparisons under matched support and communication budgets are provided in \cref{app:consensus-diagnostics,app:resource-controls}.

\textbf{\Cref{fig:pointcloud_barycenter} shows that finite-gossip decentralized WB closely matches the centralized reference while preserving the vehicle-like geometry.}
Under the same 384-atom budget, the decentralized and centralized results differ by only $10^{-4}$ in both Chamfer distance and $W_2$, while the decentralized solution achieves $3.0\%$ higher mean coverage. All three differences are well within the reported variability, indicating no detectable loss of geometric fidelity from finite communication. Additional quantitative results are provided in \cref{app:benchmark-results}.
\clearpage

\definecolor{SharpFeatureRefBlue}{HTML}{1F45D8}
\newsavebox{\SharpFeatureFigureBox}
\newlength{\SharpFeatureFigureW}
\newlength{\SharpFeatureFigureH}
\newcommand{\SharpFeatureRefFont}{\footnotesize\bfseries}
\newcommand{\SharpFeatureLinkedFigure}[2][\linewidth]{%
  \sbox{\SharpFeatureFigureBox}{\includegraphics[width=#1]{#2}}%
  \setlength{\SharpFeatureFigureW}{\wd\SharpFeatureFigureBox}%
  \setlength{\SharpFeatureFigureH}{\ht\SharpFeatureFigureBox}%
  \begin{tikzpicture}
    \node[anchor=south west, inner sep=0pt, outer sep=0pt] (SharpFeatureImage) at (0,0)
      {\usebox{\SharpFeatureFigureBox}};%
    \node[anchor=center, inner sep=0pt, outer sep=0pt,
          text=SharpFeatureRefBlue, font=\SharpFeatureRefFont]
      at ($(SharpFeatureImage.south west)+(0.210\SharpFeatureFigureW,0.880\SharpFeatureFigureH)$)
      {\textcolor{SharpFeatureRefBlue}{\citet{pmlr-v32-cuturi14}}};%
    \node[anchor=center, inner sep=0pt, outer sep=0pt,
          text=SharpFeatureRefBlue, font=\SharpFeatureRefFont]
      at ($(SharpFeatureImage.south west)+(0.514\SharpFeatureFigureW,0.880\SharpFeatureFigureH)$)
      {\textcolor{SharpFeatureRefBlue}{(\cref{alg:interpolation_then_gossip})}};%
    \node[anchor=center, inner sep=0pt, outer sep=0pt,
          text=SharpFeatureRefBlue, font=\SharpFeatureRefFont]
      at ($(SharpFeatureImage.south west)+(0.825\SharpFeatureFigureW,0.880\SharpFeatureFigureH)$)
      {\textcolor{SharpFeatureRefBlue}{\citet{NEURIPS2018_161882dd}}};%
  \end{tikzpicture}%
}

\begin{figure}[t]
  \centering
  \vspace{-0.8em}
  \SharpFeatureLinkedFigure[0.80\linewidth]{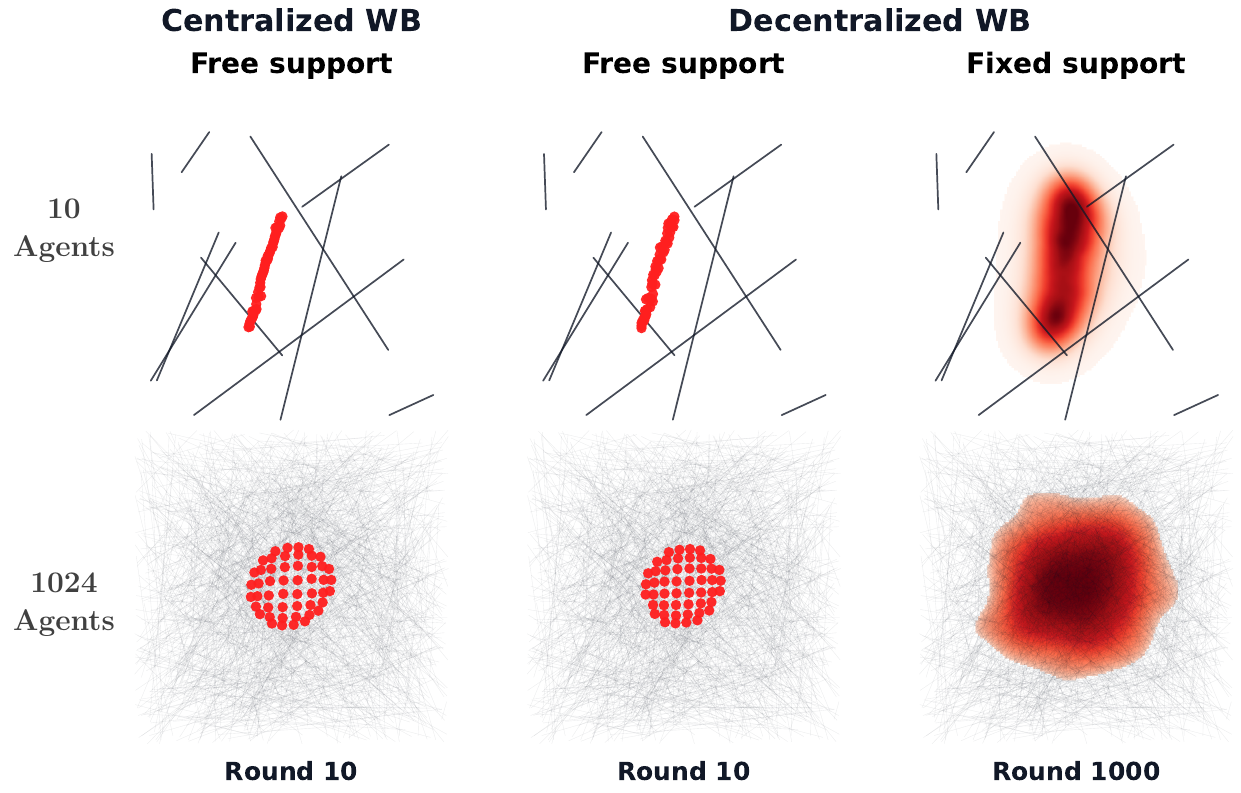}
  \vspace{-1.1em}
\caption{\textbf{WB visualization on a sharp-featured distribution over exponential graphs.}
Fixed-support WB solver uses 20,022 grid points, while free-support WB solvers use 50 movable atoms.}
\vspace{-1.2em}
\label{fig:sharp_features_fixed_vs_free}
\vspace{-1em}
\end{figure}

\usetikzlibrary{calc}

\definecolor{MethodComparisonRefBlue}{HTML}{1F45D8}

\newsavebox{\MethodComparisonFigureBox}
\newlength{\MethodComparisonFigureW}
\newlength{\MethodComparisonFigureH}

\newcommand{\MethodComparisonRefFont}{\footnotesize\bfseries}

\newcommand{\MethodComparisonTACRef}{\citet{cherukuri2019cooperative}
}
\newcommand{\MethodComparisonAlgorithmRef}{\cref{alg:interpolation_then_gossip}}
\newcommand{\MethodComparisonLinkedLabel}[1]{%
  \resizebox{!}{0.050\MethodComparisonFigureH}{%
    {\MethodComparisonRefFont\strut
     \textcolor{MethodComparisonRefBlue}{#1}}%
  }%
}

\newcommand{\MethodComparisonLinkedFigure}[2][\linewidth]{%
  \sbox{\MethodComparisonFigureBox}{%
    \includegraphics[width=#1]{#2}%
  }%

  \setlength{\MethodComparisonFigureW}{\wd\MethodComparisonFigureBox}%
  \setlength{\MethodComparisonFigureH}{\ht\MethodComparisonFigureBox}%

  \begin{tikzpicture}
    \node[
      anchor=south west,
      inner sep=0pt,
      outer sep=0pt
    ] (MethodComparisonImage) at (0,0)
      {\usebox{\MethodComparisonFigureBox}};

    \node[
      anchor=center,
      inner sep=0pt,
      outer sep=0pt
    ] at ($(MethodComparisonImage.south west)+
      (0.280\MethodComparisonFigureW,
       0.755\MethodComparisonFigureH)$)
      {\MethodComparisonLinkedLabel{\MethodComparisonTACRef}};

    \node[
      anchor=center,
      inner sep=0pt,
      outer sep=0pt
    ] at ($(MethodComparisonImage.south west)+
      (0.750\MethodComparisonFigureW,
       0.755\MethodComparisonFigureH)$)
      {\MethodComparisonLinkedLabel{\MethodComparisonAlgorithmRef}};
  \end{tikzpicture}%
}

\begin{wrapfigure}{r}{0.405\columnwidth}
  \centering
  \vspace{-0.5em}
  \MethodComparisonLinkedFigure[0.92\linewidth]{%
    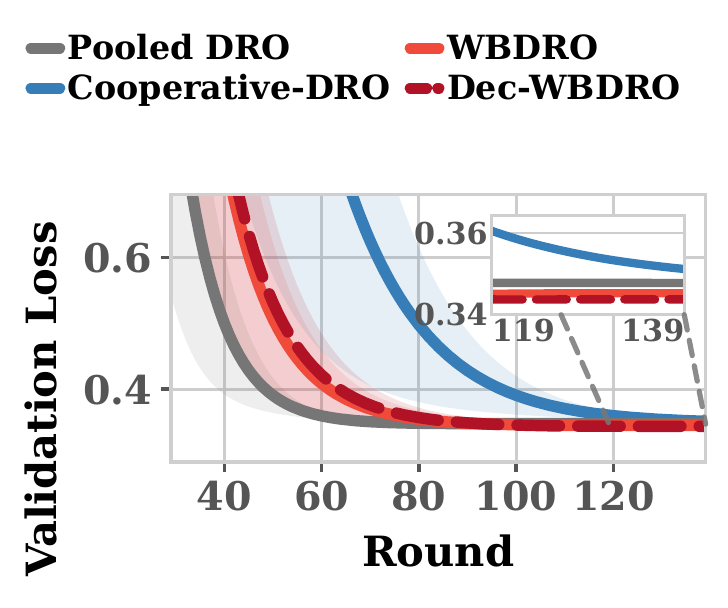%
  }
  \vspace{-1em}
  \caption{\textbf{Least-squares DRO comparison.} We report results over 30 seeds.}
  \label{fig:WBDRO}
\end{wrapfigure}

\textbf{\Cref{fig:sharp_features_fixed_vs_free} shows that a compact movable support preserves the thin line structure that the fixed grid smooths away.}
At both network scales, the round-10 decentralized result closely follows the centralized 50-atom free-support reference. The complete free-support run uses only 50 atoms and 20 optimization rounds, compared with 20,022 support locations and 1,000 rounds for the fixed-support baseline, corresponding to reductions of $99.75\%$ in support size and $98.0\%$ in executed rounds.
The movable support preserves geometric structure that the fixed grid smooths. Additional sensitivity results on support size, communication, and local OT solver are provided in \cref{app:hyperparameter-sensitivity,app:solver-variants}.

\textbf{\Cref{fig:WBDRO} shows that barycentric nominal distributions can also improve downstream robust optimization.}
Following \citet{cherukuri2019cooperative}, pooled DRO, our Cooperative-DRO reproduction, and Dec-WBDRO obtain mean validation losses of $0.3473$, $0.3481$, and $0.3436$, respectively. Dec-WBDRO therefore lowers the mean loss of our Cooperative-DRO reproduction by $1.30\%$. The x-axis counts synchronous communication rounds for Cooperative-DRO and local optimization iterations for the other methods. Notably, Dec-WBDRO requires communication only during decentralized barycenter construction, averaging just $22.8$ synchronous gossip rounds over 30 paired seeds, while the subsequent robust optimization is performed locally without further communication. A two-sided paired $t$-test over the 30 seeds gives $p=0.001411$. Additional local evaluations and reproduction details are provided in \cref{app:benchmark-results,app:robust-learning}.

\noindent\textbf{\Cref{fig:stationarity_page10} evaluates the first-order stationarity residual $\frac{2}{m}\|\bar{\mathbf B}^{(r)}-\widehat{\mathbf T}^{(r)}\|_F$ on Gaussian, MNIST, and 3D point clouds.}
Across all three settings, increasing gossip and exact aggregation progressively reduce the residual to near machine precision, while fixed gossip may exhibit a residual floor. Importantly, independently randomized local initializations yield comparable convergence behavior to shared initialization, demonstrating robustness to heterogeneous initial supports.
\par\vspace{0.12em}

\noindent\textbf{\Cref{tab:general_p_page10} demonstrates that our method handles free-support $p$-Wasserstein barycenters beyond the quadratic case.}
We evaluate the final exact $[\mathbf W_p^p$ objective for $p\in\{1.5,3,10\}$
on Gaussian, MNIST, and 3D point clouds.
Our method outperforms APDSGD in all nine comparisons.
\par\vspace{0.12em}

\noindent\textbf{\Cref{tab:joint_optimization_page10} shows that jointly optimizing weights and supports incurs approximately $50\%$ additional communication with marginal benefits in standard settings.}
To further examine the role of weight optimization,  we additionally evaluate unbalanced bimodal distributions with
mode separation $0.65$, using $m\in\{8,16\}$ atoms and mixture
ratios of $90{:}10$ and $99{:}1$, with $500$ optimization rounds
for both methods. Joint optimization provides noticeable gains under extreme imbalance ($99{:}1$), while support-only optimization remains more communication-efficient in general.
\vspace{-0.02em}

\newcommand{\StationarityPageTenPDF}{Figures/stationarity_shared_and_random_5seeds.pdf}
\IfFileExists{Figures/stationarity_shared_and_random_5seeds.pdf}{}{%
  \renewcommand{\StationarityPageTenPDF}{Figures/stationarity_shared_and_random_5seeds.pdf}%
}
\newsavebox{\StationarityPageTenBox}
\newlength{\StationarityPageTenW}
\newlength{\StationarityPageTenH}
\newcommand{\StationarityPageTenLinkedFigure}[1][0.89\linewidth]{%
  \sbox{\StationarityPageTenBox}{\includegraphics[width=#1]{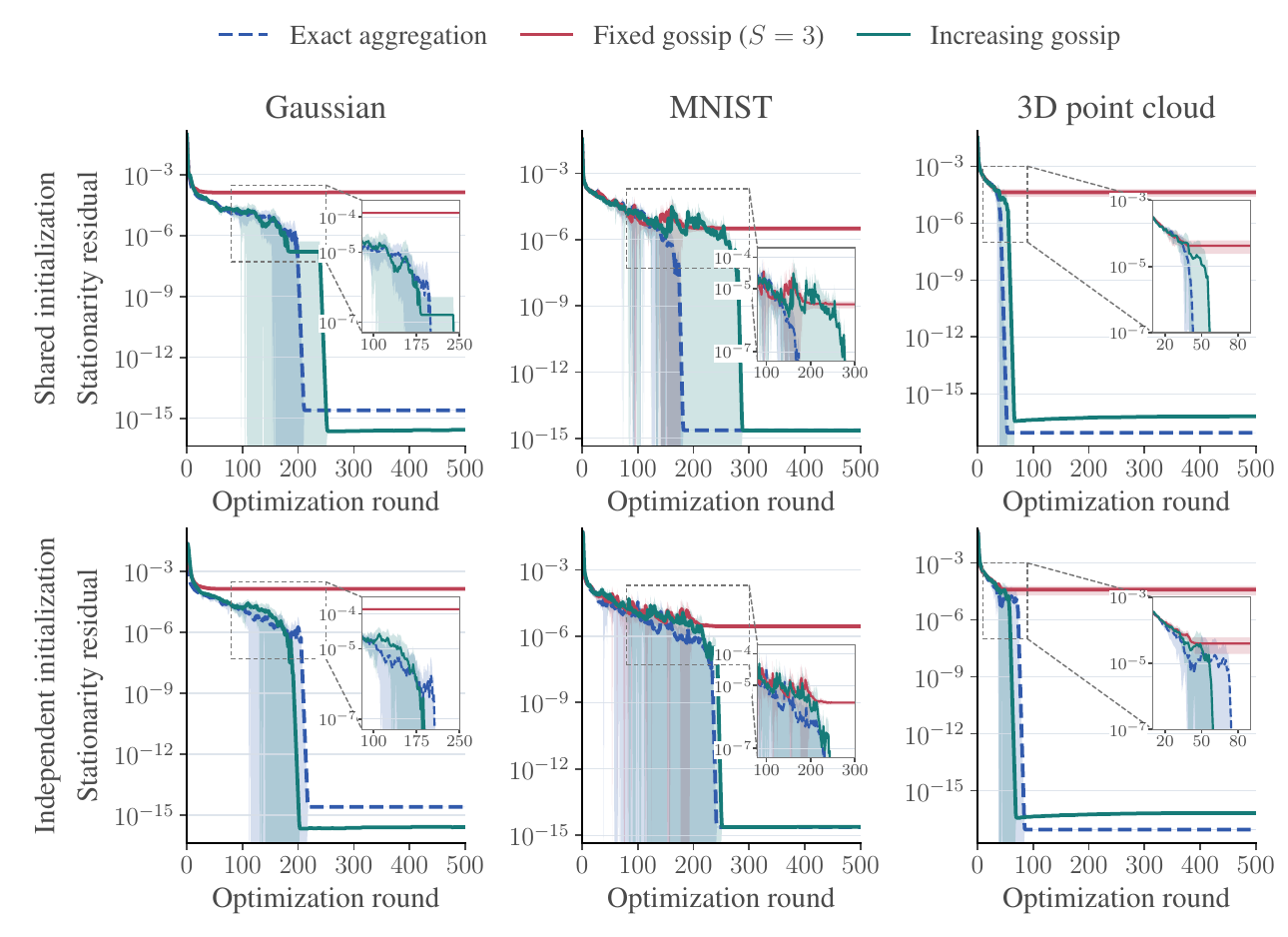}}%
  \setlength{\StationarityPageTenW}{\wd\StationarityPageTenBox}%
  \setlength{\StationarityPageTenH}{\ht\StationarityPageTenBox}%
  \begin{tikzpicture}
    \node[anchor=south west,inner sep=0pt,outer sep=0pt]
      (StationarityPageTenImage) at (0,0) {\usebox{\StationarityPageTenBox}};
    \node[anchor=center,inner sep=0pt,outer sep=0pt,font=\scriptsize\bfseries]
      at ($(StationarityPageTenImage.south west)+
        (0.315\StationarityPageTenW,0.928\StationarityPageTenH)$)
      {(\cref{thm:fc_exact_descent_rate})};
    \node[anchor=center,inner sep=0pt,outer sep=0pt,font=\scriptsize\bfseries]
      at ($(StationarityPageTenImage.south west)+
        (0.559\StationarityPageTenW,0.928\StationarityPageTenH)$)
      {(\cref{thm:arbitrary_topology_exact_rate})};
    \node[anchor=center,inner sep=0pt,outer sep=0pt,font=\scriptsize\bfseries]
      at ($(StationarityPageTenImage.south west)+
        (0.794\StationarityPageTenW,0.928\StationarityPageTenH)$)
      {(\cref{cor:increasing_gossip_clarke_stationarity})};
  \end{tikzpicture}%
}

\begingroup
\setlength{\intextsep}{3pt}
\captionsetup{font=small,skip=3pt}

\begin{figure}[H]
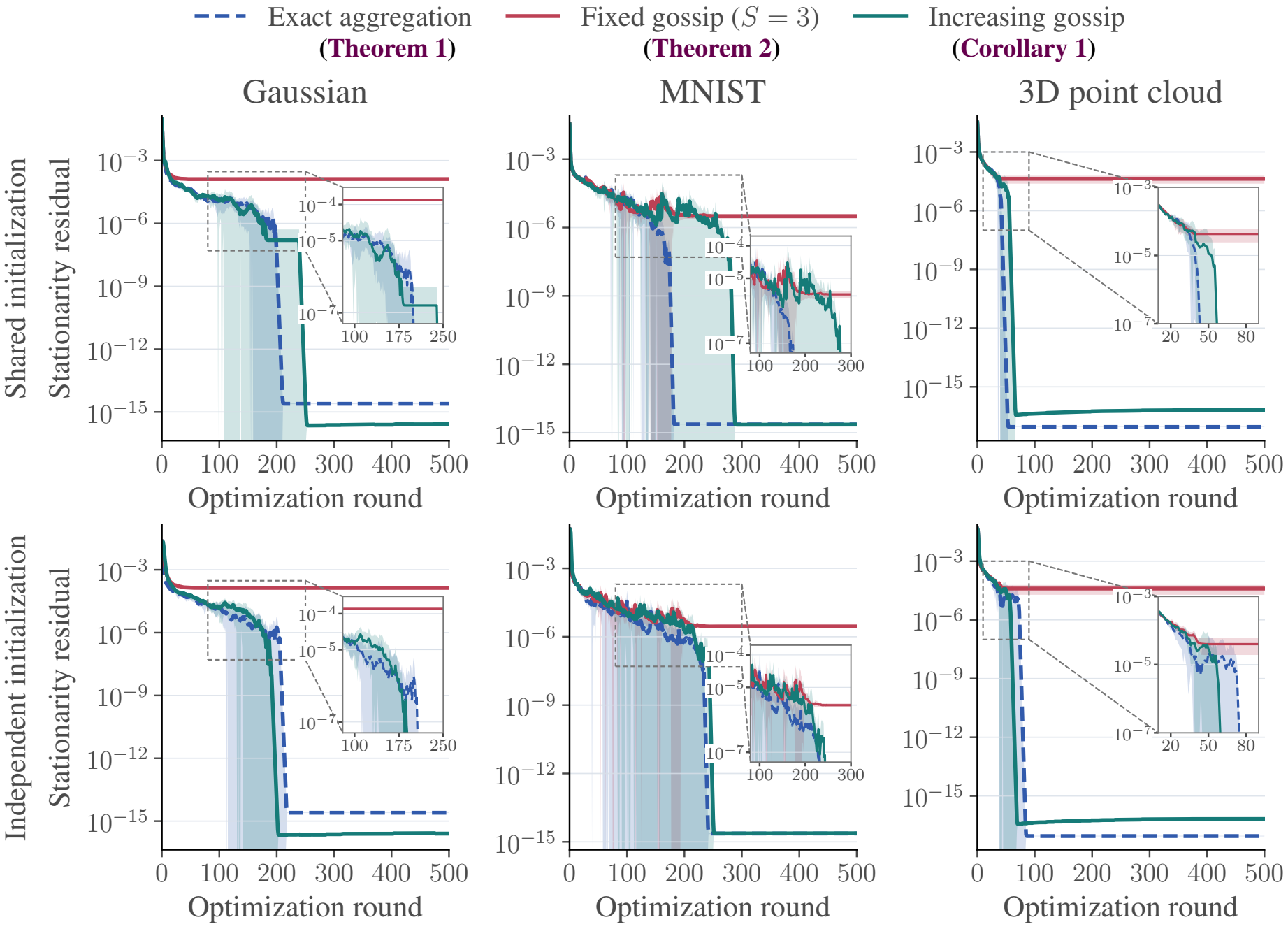

  \centering
  \vspace{-0.25em}
  \StationarityPageTenLinkedFigure[0.9\linewidth]
  \vspace{-0.45em}
  \caption{\textbf{Stationarity under different gossip regimes.} Shared (top) and independent (bottom) initialization.}
  \label{fig:stationarity_page10}
\end{figure}

\begin{table}[H]
  \centering
  \caption{\textbf{General-$p$ WB comparison.} $\mathbf W_p^p$ barycenter objectives  ($\downarrow$) and relative reductions with fixed support.}
  \label{tab:general_p_page10}
  {\small\setlength{\tabcolsep}{7pt}\renewcommand{\arraystretch}{1.01}
  \begin{tabular*}{0.94\linewidth}{@{\extracolsep{\fill}}clccc@{}}
    \toprule
    $p$ & Setting & Ours & \citet{NEURIPS2018_161882dd} & Reduction $\uparrow$ \\
    \midrule
    \multirow{3}{*}{$1.5$}
      & Gaussian & $\mathbf{0.1633}$ & $0.1870$ & $12.7\%$ \\
      & MNIST & $\mathbf{0.02047}$ & $0.02483$ & $17.6\%$ \\
      & 3D point cloud & $\mathbf{0.02583}$ & $0.1494$ & $82.7\%$ \\
    \addlinespace[0.08em]
    \multirow{3}{*}{$3$}
      & Gaussian & $\mathbf{0.02817}$ & $0.03823$ & $26.3\%$ \\
      & MNIST & $\mathbf{7.491\times10^{-4}}$ & $1.102\times10^{-3}$ & $32.0\%$ \\
      & 3D point cloud & $\mathbf{9.563\times10^{-4}}$ & $0.03503$ & $97.3\%$ \\
    \addlinespace[0.08em]
    \multirow{3}{*}{$10$}
      & Gaussian & $\mathbf{1.224\times10^{-5}}$ & $3.959\times10^{-4}$ & $96.9\%$ \\
      & MNIST & $\mathbf{1.588\times10^{-9}}$ & $3.699\times10^{-8}$ & $95.7\%$ \\
      & 3D point cloud & $\mathbf{8.287\times10^{-10}}$ & $1.800\times10^{-4}$ & $>99.99\%$ \\
    \bottomrule
  \end{tabular*}}
\end{table}

\begin{table}[H]
\centering
\caption{\textbf{Support-only vs. Support-weight joint optimization.}
We report WB objectives $\downarrow$, relative objective reductions (Gain $\uparrow$), and additional communication of joint optimization under standard benchmarks and unbalanced bimodal settings. Positive gain indicates improvement.}
\label{tab:joint_optimization_page10}
\begingroup
\footnotesize
\setlength{\tabcolsep}{3pt}
\renewcommand{\arraystretch}{1.12}

\begin{minipage}[t]{0.49\linewidth}
  \centering
  \textbf{Standard benchmarks}\par
  \vspace{0.25em}
  \resizebox{\linewidth}{!}{%
  \begin{tabular}{@{}lrrrr@{}}
    \toprule
    Setting & Support & Joint &
    Gain & Extra comm. \\
    \midrule
    Gaussian
      & $0.095189$
      & $\mathbf{0.095181}$
      & $+0.01\%$
      & $+50.0\%$ \\

    MNIST
      & $0.009333$
      & $\mathbf{0.009331}$
      & $+0.02\%$
      & $+50.0\%$ \\

    Sharp feature
      & $\mathbf{3.9813}$
      & $4.0244$
      & $-1.08\%$
      & $+50.0\%$ \\

    3D point cloud
      & $0.012409$
      & $\mathbf{0.012354}$
      & $+0.44\%$
      & $+33.3\%$ \\
    \bottomrule
  \end{tabular}}
\end{minipage}
\hfill
\begin{minipage}[t]{0.49\linewidth}
  \centering
  \textbf{Unbalanced Bimodal}\par
  \vspace{0.25em}
  \resizebox{\linewidth}{!}{%
  \begin{tabular}{@{}lrrrr@{}}
    \toprule
    Atoms / Ratio & Support & Joint &
    Gain & Extra comm. \\
    \midrule
    $8,\;90{:}10$
      & $0.010089$
      & $\mathbf{0.009561}$
      & $+5.23\%$
      & $+50.0\%$ \\

    $8,\;99{:}1$
      & $0.006919$
      & $\mathbf{0.004905}$
      & $+29.11\%$
      & $+50.0\%$ \\

    $16,\;90{:}10$
      & $\mathbf{0.007743}$
      & $0.008545$
      & $-10.36\%$
      & $+50.0\%$ \\

    $16,\;99{:}1$
      & $0.006582$
      & $\mathbf{0.004454}$
      & $+32.33\%$
      & $+50.0\%$ \\
    \bottomrule
  \end{tabular}}
\end{minipage}

\endgroup
\end{table}

\vspace{-0.5em}
\section{Conclusion}
\vspace{-0.45em}
This paper introduces the first fully decentralized MM framework for free-support Wasserstein barycenter computation, enabling direct optimization of barycenter support locations without a predefined common grid. By integrating local OT-based barycentric updates with neighbor-only gossip, our method learns compact, geometry-adaptive WBs while maintaining communication efficiency over general networks. We further establish convergence guarantees under different communication regimes, providing theoretical foundations for decentralized free-support optimization. Extensive experiments demonstrate the effectiveness of our approach in preserving geometric structure, achieving competitive WBs objectives, and reducing computational and communication costs.

\section*{AI Use Disclosure}

In this work, we used generative AI tools to \textbf{(i)} assist with the implementation and refinement of experimental code, \textbf{(ii)} to support the analysis and interpretation of experimental data, and to polish the manuscript for readability, fluency, and clarity. \textbf{(iii)} We also used generative AI tools to review theoretical derivations and proofs for potential errors and to suggest corrections to mathematical terminology and notation to improve technical rigor.

All AI-assisted code was inspected and tested by the authors, and all AI-assisted data analyses, textual suggestions, and theoretical suggestions were independently reviewed and verified before incorporation. The authors take full responsibility for the final content of this work, including all implementations, data analyses, theoretical claims, proofs, experimental results, and manuscript text.

\section*{Acknowledgments}
This work is supported in part by the General Research Fund (project number 14202723, 14207624), Area of Excellence Scheme grant (project number AoE/E-601/22-R), Collaborative Research Fund (C5101-25YF), and NSFC/RGC Collaborative Research Scheme (project number CRS\_HKUST603/22, CRS\_HKU702/24), all from the Research Grants Council of Hong Kong.
This work was supported by the China Postdoctoral Science Foundation (Grant No. 2026M804461).

\bibliography{mybib}
\bibliographystyle{iclr2027_conference}

\clearpage
\appendix
\onecolumn

\startcontents[appendixtoc]
\printcontents[appendixtoc]{l}{1}{
  \begin{center}
    {\Large \bfseries Table of Contents}
  \end{center}
}

\newpage

\section*{Notation}
\phantomsection

Subscripts $i,k,\ell$ identify the agent, barycenter atom, and local data point;
$(r)$ denotes the outer round. Bold symbols are vectors or matrices, with
support atoms stored row-wise. Subscripts $p$ and $\tau$ identify the
general-cost and entropy-regularized extensions. Hats denote approximate
inner outputs. A function argument specifies the support where a map is
evaluated; a superscript $(r)$ refers to the plans or quantities used in that
round.

\vspace{+2em}

\begingroup
\small
\renewcommand{\arraystretch}{1}
\setlength{\LTpre}{0pt}
\setlength{\LTpost}{0pt}
\begin{longtable}{@{}>{\raggedright\arraybackslash}p{0.31\textwidth}@{\hspace{1em}}>{\raggedright\arraybackslash}p{\dimexpr0.69\textwidth-1em\relax}@{}}
\caption{Notation used in the main text and extensions.}
\label{tab:notation}\\
\toprule
\textbf{Symbol} & \textbf{Meaning}\\
\midrule
\endfirsthead
\multicolumn{2}{@{}l}{\textbf{Table \thetable\ (continued): Notation}}\\[3pt]
\toprule
\textbf{Symbol} & \textbf{Meaning}\\
\midrule
\endhead
\midrule
\endfoot
\bottomrule
\endlastfoot

\multicolumn{2}{@{}l}{\textbf{Data and support representation}}\\[2pt]
$n,m,d,N_i$ & Number of agents, barycenter atoms, ambient dimensions, and local atoms at agent $i$.\\
$\mu_i,\mathbf X_i,\mathbf q_i$ & Local measure, its support matrix, and its mass vector:
$\mu_i=\sum_{\ell=1}^{N_i}q_{i,\ell}\delta_{\mathbf x_{i,\ell}}$.\\
$\mathbf a$ & Prescribed barycenter masses, $\mathbf a=m^{-1}\mathbf1_m$.\\
$\mathbf B,\mathcal B(\mathbf B)$ & Support matrix $\mathbf B=[\mathbf b_1,\ldots,\mathbf b_m]^\top$ and represented measure
$\mathcal B(\mathbf B)=\sum_k a_k\delta_{\mathbf b_k}$.\\
$\mathbf B_i^{(r)},\bar{\mathbf B}^{(r)}$ & Local support and network average,
$\bar{\mathbf B}^{(r)}=n^{-1}\sum_i\mathbf B_i^{(r)}$.
At consensus, all equal the common support $\mathbf B^{(r)}$.\\
$\mathbb W_p,\Pi(\mathbf a,\mathbf q_i)$ & Wasserstein-$p$ distance and the set of nonnegative transport matrices with marginals $\mathbf a,\mathbf q_i$.\\

\midrule
\multicolumn{2}{@{}l}{\textbf{Network and algorithm}}\\[2pt]
$\mathcal G,\mathcal E,\mathcal N_i$ & Communication graph, edge set, and neighbors of agent $i$.\\
$\mathbf W,\mathbf J,\rho$ & Mixing matrix, averaging matrix $\mathbf J=n^{-1}\mathbf1\mathbf1^\top$, and contraction factor $\rho=\|\mathbf W-\mathbf J\|_2<1$.\\
$r,R;\ \eta_r,S_r$ & Outer round and total rounds; interpolation stepsize and gossip steps per round. Constant choices are denoted by $\eta,S$.\\
$\pi_i^{(r)}$ & Selected optimal local transport plan at round $r$; computed at $\mathbf B_i^{(r)}$, or at the common $\mathbf B^{(r)}$ under exact aggregation.\\
$\mathbf T_i^{(r)},\mathbf T^{(r)}$ & Computed local target and its average:
$\mathbf T_i^{(r)}=\operatorname{diag}(\mathbf a)^{-1}\pi_i^{(r)}\mathbf X_i$,
$\mathbf T^{(r)}=n^{-1}\sum_i\mathbf T_i^{(r)}$.\\
$\mathbf Y_i^{(r)}$ & Interpolated support,
$(1-\eta_r)\mathbf B_i^{(r)}+\eta_r\mathbf T_i^{(r)}$.\\
$\mathsf T$ & Optimal transport map in the geodesic property; bold $\mathbf T$ denotes a support target matrix.\\

\midrule
\multicolumn{2}{@{}l}{\textbf{Quadratic objective and convergence analysis}}\\[2pt]
$F,\mathcal Q^{(r)}$ & Unregularized $\mathbb W_2^2$ barycenter objective and its surrogate formed by freezing the selected round-$r$ plans; see \cref{eq:method_global_objective,eq:method_mm_surrogate}.\\
$\Delta(\mathbf B;\mathbf T)$ & Normalized squared target displacement,
$m^{-1}\|\mathbf T-\mathbf B\|_F^2$; the target argument records the selected-plan dependence.\\
$\Delta^{(r)}$ & Round residual $\Delta(\bar{\mathbf B}^{(r)};\mathbf T^{(r)})$.
For ITG, it equals
$\|\bar{\mathbf B}^{(r+1)}-\bar{\mathbf B}^{(r)}\|_F^2/(m\eta_r^2)$.\\
$\delta_r$ & Root-mean-square support disagreement:
$\delta_r^2=(nm)^{-1}\sum_i\|\mathbf B_i^{(r)}-\bar{\mathbf B}^{(r)}\|_F^2$.\\
$\partial^C F,\boldsymbol\xi^{(r)}$ & Clarke subdifferential and selected subgradient at a common support:
$\boldsymbol\xi^{(r)}=2m^{-1}(\mathbf B^{(r)}-\mathbf T^{(r)})$.
Then $\Delta^{(r)}=(m/4)\|\boldsymbol\xi^{(r)}\|_F^2$.\\
$\gamma_\eta;\ \mathcal K,D_{\mathcal K}$ & Descent factor $\gamma_\eta=\eta(2-\eta)$; compact convex atom domain and its Euclidean diameter.\\
$F_m^{\inf}$ & Infimum of $F$ over the prescribed-mass $m$-atom support family. The same convention applies to $F_{p,m}^{\inf}$ and $F_{\tau,m}^{\inf}$.\\

\newpage
\multicolumn{2}{@{}l}{\textbf{General-$p$ extension}}\\[2pt]
$F_p,\mathcal Q_p^{(r)}$ & Objective and frozen-plan surrogate for cost $\|\mathbf b-\mathbf x\|_2^p$.
For $p=2$, $F_2=F$ and $\mathcal Q_2^{(r)}=\mathcal Q^{(r)}$.\\
$\mathbf T_p^{(r)},\Delta_p^{(r)}$ & Selected minimizer of $\mathcal Q_p^{(r)}$ and surrogate gap
$\mathcal Q_p^{(r)}(\mathbf B^{(r)})-\mathcal Q_p^{(r)}(\mathbf T_p^{(r)})$.
At a common support, $\mathbf T_2^{(r)}=\mathbf T^{(r)}$ and $\Delta_2^{(r)}=\Delta^{(r)}$.\\
$\nu_{i,k}^{(r)},\Phi_{i,p}^{(r)}$ & Conditional measure obtained by normalizing row $k$ of $\pi_i^{(r)}$, and local convex objective after conditional displacement interpolation; see \cref{eq:app_wp_conditional_measure,eq:app_wp_local_inner_objective}.\\
$\widehat{\mathbf B},\widehat{\mathbf T}_p,\widehat{\mathbf Z}$ & Approximate common inner output, its associated target, and the returned inner iterate.
For the concrete inner solver, the output becomes the next outer iterate:
$\mathbf B^{(r+1)}=\widehat{\mathbf B}^{(r+1)}=\widehat{\mathbf Z}^{(T_r)}$.
The accuracy is $\varepsilon_r$; $T_r$ is the inner iteration count.\\

\midrule
\multicolumn{2}{@{}l}{\textbf{Entropy-regularized extension}}\\[2pt]
$\tau,F_\tau,\pi_{i,\tau}(\mathbf B)$ & Regularization strength, regularized quadratic objective, and exact regularized local plan evaluated at support $\mathbf B$.\\
$\mathbf T_{i,\tau}(\mathbf B)$,\newline $\mathbf T_\tau(\mathbf B)$ & Regularized local target map and its common-input average,
$\mathbf T_\tau(\mathbf B)=n^{-1}\sum_i\mathbf T_{i,\tau}(\mathbf B)$.\\
$\mathbf T_\tau^{(r)}$ & Average of the targets actually computed by agents,
$n^{-1}\sum_i\mathbf T_{i,\tau}(\mathbf B_i^{(r)})$.
The target recomputed at the average support is written explicitly as
$\mathbf T_\tau(\bar{\mathbf B}^{(r)})$.\\
$\mathcal Q_\tau(\mathbf Z\mid\mathbf B)$ & Regularized surrogate with plans frozen at $\mathbf B$ and candidate support $\mathbf Z$; includes the entropy constant.\\
$\Delta_\tau(\mathbf B)$ & Common-input residual
$\Delta(\mathbf B;\mathbf T_\tau(\mathbf B))=(m/4)\|\nabla F_\tau(\mathbf B)\|_F^2$.
Evaluate at $\mathbf B^{(r)}$ or $\bar{\mathbf B}^{(r)}$ as appropriate.\\

\midrule
\multicolumn{2}{@{}l}{\textbf{Norms and inner iterations}}\\[2pt]
$\|\cdot\|_F,\|\cdot\|_2$ & Frobenius norm; Euclidean norm for vectors and spectral norm for matrices. The normalized support distance is $m^{-1/2}\|\cdot\|_F$.\\
$\|\cdot\|_1,\|\cdot\|_\infty$ & For transport-plan and cost matrices, the entrywise norms
$\|\mathbf A\|_1=\sum_{k,\ell}|A_{k\ell}|$ and
$\|\mathbf A\|_\infty=\max_{k,\ell}|A_{k\ell}|$.\\
$\langle\cdot,\cdot\rangle_m$ & Normalized Frobenius inner product,
$\langle\mathbf U,\mathbf V\rangle_m=m^{-1}\sum_k\langle\mathbf u_k,\mathbf v_k\rangle$.\\
$t,T,T_r;\ \alpha_t$ & Inner iteration, total inner iterations for a fixed outer round, inner budget at round $r$, and inner stepsize.\\
\end{longtable}
\endgroup

\clearpage

\section*{Broader Impacts}

This work provides a communication-efficient primitive for decentralized geometric data aggregation. 
It may benefit distributed sensing, point-cloud fusion, multi-agent perception, and networked data analysis, where raw observations are naturally distributed across agents and centralizing all data is costly or undesirable. 
By learning free support locations, the proposed method can better preserve geometric structure than fixed-grid aggregation under limited communication.

The method also has potential privacy implications. 
Many fixed-support decentralized WB methods operate over a prescribed global support grid and communicate grid-level variables, gradients, or dual-type updates associated with this grid. 
In contrast, our method communicates only the current movable support estimates. 
In many geometric aggregation tasks, the original empirical measure may contain tens or hundreds of thousands of support points, whereas our method transmits only an $m$-atom summary, often with tens to hundreds of movable atoms. 
This compression substantially reduces the communication surface and makes exact reconstruction of the original local measure highly underdetermined without strong side information.
Nevertheless, the communicated support atoms may still reveal coarse geometric information about local data distributions, especially across repeated communication rounds or when combined with auxiliary information.

\vspace{-0.25em}
\section{Related Work}
\label{app:scope-discussion}

\paragraph{Centralized free-support methods.}
\citet{pmlr-v32-cuturi14} develop a centralized free-support $2$-WB algorithm whose support locations are updated by closed-form weighted centroids obtained from optimal transport (OT) plans. This quadratic-surrogate update is also the main connection to our $2$-WB method: squared Euclidean transport costs naturally yield the centroid-type updates familiar from $k$-means. Their explicit free-support solver, however, addresses centralized $2$-WB, while their more general $p$-formulation concerns prescribed supports. Our framework extends movable-support computation to arbitrary finite $p\geq1$ and decentralized networks, with corresponding convergence analysis. The quadratic update of \citet{pmlr-v32-cuturi14} is recovered in the centralized $p=2$ case; see \cref{app:generalized_wp_solver}.
\citet{xu2026unified} minimize the unregularized $2$-WB objective over probability measures using Fisher--Rao mirror descent. Their method accepts both discrete and absolutely continuous inputs and updates a single absolutely continuous barycenter iterate using a weighted sum of Kantorovich potentials, without prescribing a finite atom budget. Their analysis bounds the best-iterate objective gap, assuming finite KL divergence to the initialization when at least one input is absolutely continuous, or using a smoothing argument with interior support points when all inputs are discrete. In contrast, our main formulation optimizes the locations of a prescribed number of equal-mass atoms for finite $p\geq1$ using local OT and neighbor gossip on support locations. For $p=2$, our convergence analysis addresses consensus and Clarke stationarity under increasing gossip depth with summable errors, rather than an objective gap to the unrestricted barycenter.

\paragraph{Decentralized fixed-support methods..}
\citet{doi:10.1137/19M1268252} compute Wasserstein consensus by updating each agent's probability measure using its neighbors' current measures. Their main results concern measures on the real line; for equally weighted empirical measures, the $W_2$ update averages neighboring sorted atom locations. \citet{cisneros2022distributed} instead randomly select an edge and perform pairwise OT and displacement interpolation between the two agents' current measures. Both approaches operate on neighboring \emph{measure representations}: their standard discrete implementations require access to neighboring atom locations and weights (or sorted locations in the one-dimensional empirical case). In particular, a first exchange of an unchanged measure can reveal its original local representation. In our attempts to reproduce the latter method, we also observed higher communication costs and difficulties achieving convergence in the tested settings. Our method differs in what is communicated: OT is solved locally against each agent's fixed input measure, while neighbors exchange only barycenter-support updates, never the original input measures or OT plans.

\paragraph{Other computational settings.}
\citet{you2025particle} study pooled particle-flow updates for continuously movable supports, while \citet{lin2026federated} use a global coordinator and select barycenter supports from a prescribed candidate set. In peer-to-peer networks, \citet{baheri2025geometry} employ neighbor gossip for fixed-support histograms. These settings differ from our fully decentralized computation of continuously movable supports without a central coordinator or shared local measures.

\newpage
\section{Definitions}
\label{app:definitions}

\subsection{Formal Definition of Network Topologies}
\label{app:network_topologies}

\begin{figure*}[h]
  \centering
  \begin{minipage}{0.49\textwidth}
    \centering
    \subcaptionbox{Line/ring\label{fig:line_ring}}{%
      \includegraphics[width=\linewidth]{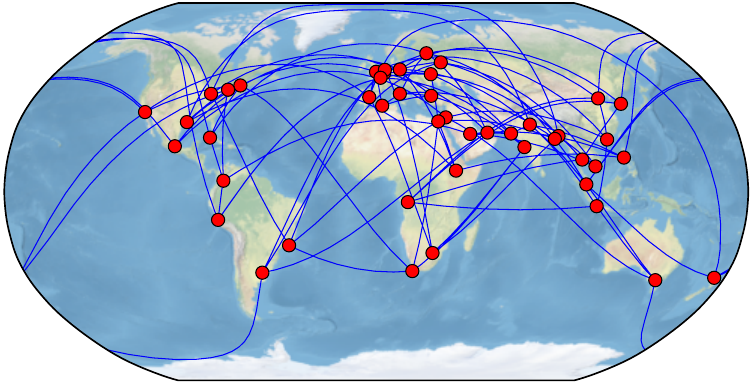}%
    }
  \end{minipage}%
  \hfill
  \begin{minipage}{0.49\textwidth}
    \centering
    \subcaptionbox{Mesh\label{fig:mesh}}{%
      \includegraphics[width=\linewidth]{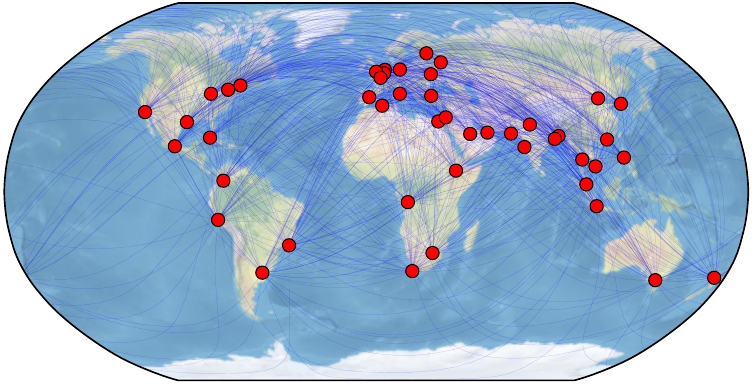}%
    }
  \end{minipage}

  \vspace{0.5em}

  \begin{minipage}{0.49\textwidth}
    \centering
    \subcaptionbox{Star\label{fig:star}}{%
      \includegraphics[width=\linewidth]{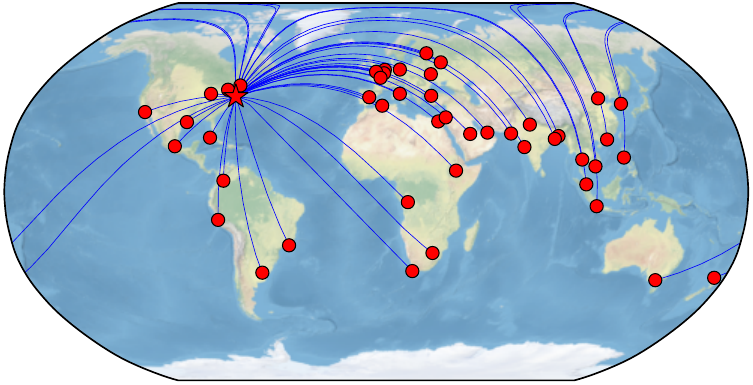}%
    }
  \end{minipage}%
  \hfill
  \begin{minipage}{0.49\textwidth}
    \centering
    \subcaptionbox{Hybrid\label{fig:hybrid}}{%
      \includegraphics[width=\linewidth]{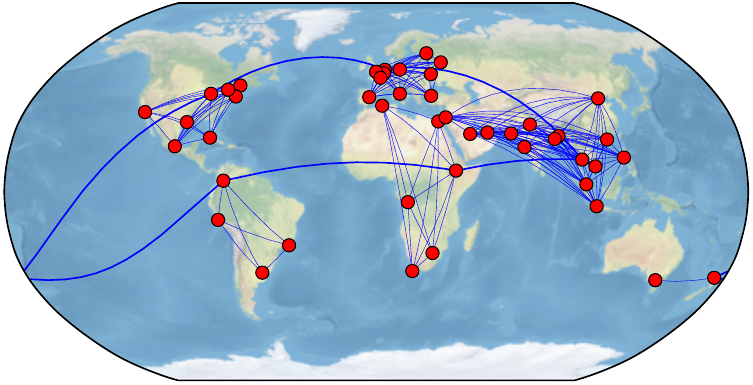}%
    }
  \end{minipage}
  \caption{
Common communication topologies in decentralized learning.  
(a) Line or ring, where each node communicates with two neighbors.  
(b) Mesh, supporting multi-neighbor communication.  
(c) Star, which includes a central node but differs from centralized settings by decentralizing model updates.  
(d) Hybrid, combining properties of multiple structures to balance efficiency and robustness.  
}
\label{fig:network_topologies}
\end{figure*}
Decentralized computing systems can be deployed over a diverse array of network topologies, each presenting distinct architectural trade-offs that influence communication efficiency, reliability, scalability, and consensus speed. 
The selection of an appropriate topology depends on the requirements of the application domain, including communication bandwidth constraints, robustness to node or link failures, and the desired rate of information mixing.

In the \textbf{line or ring topology} (\cref{fig:line_ring}), nodes communicate only with their immediate neighbors, forming a sparse sequential communication pattern. 
This minimal connectivity structure has low per-node communication overhead and is straightforward to implement. 
However, these benefits come at the cost of slow information propagation, since information must travel through many intermediate nodes before reaching distant agents. 
The graph diameter scales linearly with the number of nodes, which can lead to slow consensus in large-scale networks, as local barycenter estimates require $O(n)$ gossip rounds to propagate across the graph.

The \textbf{mesh or grid topology} (\cref{fig:mesh}) improves information diffusion by allowing each node to communicate with multiple local neighbors. 
Compared with a line or ring, this increased local connectivity reduces the effective graph diameter and enables faster propagation of local estimates across the network. 
The presence of multiple communication paths also improves robustness against isolated node or link failures. 
However, these advantages come with increased per-round communication cost, since each node must exchange messages with more neighbors at every gossip step.

The \textbf{star topology} (\cref{fig:star}) introduces a hub-like relay node connected to all other nodes. 
This structure can substantially reduce the number of communication rounds required for global information exchange, since all peripheral nodes can communicate through the hub. 
However, the relay node becomes a communication bottleneck and a single point of failure. 
As the network scales, the bandwidth and processing requirements of the hub grow with the number of agents, making this topology less suitable for settings that require fully peer-to-peer robustness.

\textbf{Hybrid topologies} (\cref{fig:hybrid}) combine the strengths of multiple communication patterns while mitigating their individual weaknesses. 
Such designs may incorporate local mesh connections for stable neighbor communication, long-range shortcut links for faster information propagation, or hierarchical structures for more efficient coordination. 
For example, exponential graphs connect nodes to neighbors at exponentially increasing distances and have been shown to be effective for decentralized averaging and training~\citep{ying2021exponential}. 
In our context, exponential graphs can be viewed as shortcut-enhanced hybrid topologies: they preserve sparse communication while reducing the effective graph diameter and accelerating gossip mixing. 
These hybrid designs can offer favorable trade-offs between communication cost, consensus speed, and robustness, though they may require more careful construction of the communication matrix.

These topology choices reflect fundamental considerations in decentralized barycenter computation: the interplay between \emph{bandwidth constraints}, which limit the number of neighbors each agent can communicate with; \emph{fault tolerance}, which benefits from redundant communication paths; \emph{mixing speed}, which determines how rapidly local barycenter estimates approach consensus; and \emph{scalability}, which determines how communication cost grows with the number of agents. 
Our theory does not rely on a specific topology and only requires the communication graph to be connected with a mixing matrix satisfying \cref{def:communication_matrix}.

\subsection{Formal Definition of Wasserstein Distance}
\label{app:def_wasserstein}

The Wasserstein distance is a distance between probability measures derived from optimal transport theory. 
Its basic idea is to view one distribution as a pile of mass and another distribution as the target pile of mass. 
The distance is defined as the minimum transportation cost required to move the mass from one distribution to the other. 
Unlike pointwise distances between densities, the Wasserstein distance uses the geometry of the underlying space, and is therefore well suited for comparing distributions whose supports may be spatially shifted or geometrically misaligned.

\begin{definition}[\textbf{Wasserstein-$p$ Distance}]
Let $\mathcal P_p(\mathbb R^d)$ denote the set of probability measures on $\mathbb R^d$ with finite $p$-th moment. 
For two probability measures $\mu,\nu\in\mathcal P_p(\mathbb R^d)$, the Wasserstein-$p$ distance is defined as
\begin{equation}
    \mathbb W_p(\mu,\nu)
    \triangleq
    \left(
    \inf_{\pi\in\Pi(\mu,\nu)}
    \int_{\mathbb R^d\times\mathbb R^d}
    \|\mathbf u-\mathbf v\|_2^p
    \,d\pi(\mathbf u,\mathbf v)
    \right)^{1/p},
\end{equation}
where $\Pi(\mu,\nu)$ denotes the set of all couplings between $\mu$ and $\nu$. 
A coupling $\pi\in\Pi(\mu,\nu)$ specifies how much mass is transported from each point $\mathbf u$ under $\mu$ to each point $\mathbf v$ under $\nu$, while preserving the two marginals. 
In this paper, we mainly use the quadratic case $p=2$.
\end{definition}

For the discrete atomic measures used in our finite-dimensional implementation, the above optimal transport problem reduces to a matrix optimization problem. 
Consider an atomic barycenter
$
\mathcal B=\sum_{k=1}^{m}a_k\delta_{\mathbf b_k}
$
and the local empirical measure at agent $i$
$
\mu_i=\sum_{\ell=1}^{N_i}q_{i,\ell}\delta_{\mathbf x_{i,\ell}}.
$
Here, $\mathbf b_k\in\mathbb R^d$ is the $k$-th barycenter atom, $\mathbf x_{i,\ell}\in\mathbb R^d$ is the $\ell$-th local atom at agent $i$, and the masses satisfy $a_k\geq0$, $\sum_{k=1}^{m}a_k=1$, $q_{i,\ell}\geq0$, and $\sum_{\ell=1}^{N_i}q_{i,\ell}=1$.

A discrete coupling between $\mathcal B$ and $\mu_i$ can be represented by a nonnegative matrix
$\pi_i=(\pi_{i,k\ell})_{k,\ell}\in\mathbb R_+^{m\times N_i}$.
The entry $\pi_{i,k\ell}$ denotes the amount of mass transported from barycenter atom $\mathbf b_k$ to local atom $\mathbf x_{i,\ell}$. 
The coupling must satisfy the marginal constraints
\begin{equation}
    \sum_{\ell=1}^{N_i}\pi_{i,k\ell}=a_k,
    \qquad
    \sum_{k=1}^{m}\pi_{i,k\ell}=q_{i,\ell}.
\end{equation}
The first constraint ensures that all mass leaving barycenter atom $\mathbf b_k$ equals its mass $a_k$, while the second ensures that all mass arriving at local atom $\mathbf x_{i,\ell}$ equals its mass $q_{i,\ell}$.

Equivalently, define the discrete transport polytope as
\begin{equation}
    \Pi(\mathbf a,\mathbf q_i)
    =
    \left\{
    \pi_i\in\mathbb R_+^{m\times N_i}
    :
    \pi_i\mathbf 1_{N_i}=\mathbf a,\;
    \pi_i^\top\mathbf 1_m=\mathbf q_i
    \right\}.
\end{equation}
Then the discrete Wasserstein-$p$ distance between $\mathcal B$ and $\mu_i$ is
\begin{equation}
    \mathbb W_p^p(\mathcal B,\mu_i)
    =
    \min_{\pi_i\in\Pi(\mathbf a,\mathbf q_i)}
    \sum_{k=1}^{m}\sum_{\ell=1}^{N_i}
    \pi_{i,k\ell}
    \|\mathbf b_k-\mathbf x_{i,\ell}\|_2^p .
\end{equation}
\clearpage
\section{Generalized \texorpdfstring{$\mathbb W_p$}{Wp} Barycenter Solver}
\label{app:generalized_wp_solver}

\textbf{Main Intuition.}
We retain the equal-mass atom vector
$\mathbf a=\frac1m\mathbf 1_m$ and the ordered support representation used in
\cref{sec:preliminaries,sec:method}. The quadratic case $p=2$ is special:
after the local optimal transport plans are frozen, the resulting MM surrogate
is quadratic in the barycenter support, and its minimizer is obtained by
arithmetic averaging. For a finite exponent $p\in[1,\infty)$, the same
frozen-coupling majorization remains valid, but the surrogate minimizer is an
atom-wise minimizer of a Euclidean $p$-Fr\'echet functional rather than an
arithmetic mean. This is consistent with the standard interpretation of
Wasserstein barycenters as Fr\'echet minimizers in Wasserstein space
\citep{doi:10.1137/100805741}.

The required generalization is therefore not an unrestricted Wasserstein
barycenter of the full locally interpolated measures. Such an optimization may
rematch mass associated with different ordered barycenter atoms. Instead, we keep
the barycenter-atom index $k$ fixed and solve one Wasserstein Fr\'echet problem per
atom, with the optimization variable restricted to a Dirac measure. Because
$\mathbb W_p^p(\delta_{\mathbf z},\nu)$ is the $p$-th moment of $\nu$ around
$\mathbf z$, each restricted problem is exactly a Euclidean $p$-Fr\'echet
minimization. When $p=2$, this construction reduces to the support averaging in
the main text.

\subsection{Methodology}
\label{subsec:app_wp_methodology}

\subsubsection{Frozen-Coupling Majorization}
\label{subsubsec:app_wp_majorization}

For a support matrix
$\mathbf B=[\mathbf b_1,\ldots,\mathbf b_m]^\top\in\mathbb R^{m\times d}$,
let
$\mathcal B(\mathbf B)=\sum_{k=1}^{m}a_k\delta_{\mathbf b_k}$, where
$\mathbf a=\frac1m\mathbf 1_m$. Define
\begin{equation}
    \label{eq:app_wp_objective}
    F_p(\mathbf B)
    =
    \frac1n\sum_{i=1}^{n}
    \mathbb W_p^p\bigl(\mathcal B(\mathbf B),\mu_i\bigr),
    \qquad p\in[1,\infty).
\end{equation}
In particular, $F_2=F$ in \cref{eq:method_global_objective}. Since the local
measures considered in this paper are finitely supported, they have finite
$p$-th moments for every finite $p$, so \cref{eq:app_wp_objective} is well
defined throughout the stated range.

We first consider fully connected aggregation, so all agents share the same support
$\mathbf B^{(r)}$. Agent $i$ selects an optimal plan
\begin{equation}
    \label{eq:app_wp_local_ot}
    \pi_i^{(r)}
    \in
    \mathop{\arg\min}_{\pi\in\Pi(\mathbf a,\mathbf q_i)}
    \sum_{k=1}^{m}\sum_{\ell=1}^{N_i}
    \pi_{k\ell}
    \|\mathbf b_k^{(r)}-\mathbf x_{i,\ell}\|_2^p .
\end{equation}
Freezing these plans gives
\begin{equation}
    \label{eq:app_wp_surrogate}
    \mathcal Q_p^{(r)}(\mathbf Z)
    =
    \frac1n\sum_{i=1}^{n}
    \sum_{k=1}^{m}\sum_{\ell=1}^{N_i}
    \pi_{i,k\ell}^{(r)}
    \|\mathbf z_k-\mathbf x_{i,\ell}\|_2^p,
\end{equation}
where
$\mathbf Z=[\mathbf z_1,\ldots,\mathbf z_m]^\top$.
The notation follows the main text: $(r)$ identifies the frozen plans and $p$
identifies the cost exponent; in particular,
$\mathcal Q_2^{(r)}=\mathcal Q^{(r)}$.
Since each Wasserstein term minimizes over all feasible plans, while
\cref{eq:app_wp_surrogate} evaluates the transport cost at a frozen feasible
plan,
\begin{equation}
    \label{eq:app_wp_majorization_tangency}
    F_p(\mathbf Z)
    \leq
    \mathcal Q_p^{(r)}(\mathbf Z),
    \qquad
    F_p(\mathbf B^{(r)})
    =
    \mathcal Q_p^{(r)}(\mathbf B^{(r)}).
\end{equation}
Thus the majorization and tangency properties used in the main text hold for
every finite $p\geq1$.

For each ordered barycenter atom $k$, normalize the $k$-th row of the transport plan
to obtain the probability measure
\begin{equation}
    \label{eq:app_wp_conditional_measure}
    \nu_{i,k}^{(r)}
    =
    \frac1{a_k}
    \sum_{\ell=1}^{N_i}
    \pi_{i,k\ell}^{(r)}
    \delta_{\mathbf x_{i,\ell}}.
\end{equation}
The row-sum constraint
$\sum_{\ell}\pi_{i,k\ell}^{(r)}=a_k$ ensures that
$\nu_{i,k}^{(r)}$ has unit mass. Moreover,
\begin{equation}
    \label{eq:app_wp_surrogate_conditional}
    \mathcal Q_p^{(r)}(\mathbf Z)
    =
    \sum_{k=1}^{m}a_k
    \left[
    \frac1n\sum_{i=1}^{n}
    \mathbb W_p^p\bigl(\delta_{\mathbf z_k},\nu_{i,k}^{(r)}\bigr)
    \right].
\end{equation}
Hence the exact surrogate minimization separates over the ordered atoms. For
each $k$, select
\begin{equation}
    \label{eq:app_wp_target}
    \mathbf t_{p,k}^{(r)}
    \in
    \mathop{\arg\min}_{\mathbf t\in\mathbb R^d}
    \frac1n\sum_{i=1}^{n}
    \mathbb W_p^p\bigl(\delta_{\mathbf t},\nu_{i,k}^{(r)}\bigr)
    =
    \mathop{\arg\min}_{\mathbf t\in\mathbb R^d}
    \frac1{na_k}
    \sum_{i=1}^{n}\sum_{\ell=1}^{N_i}
    \pi_{i,k\ell}^{(r)}
    \|\mathbf t-\mathbf x_{i,\ell}\|_2^p .
\end{equation}
Let
$\mathbf T_p^{(r)}
=[\mathbf t_{p,1}^{(r)},\ldots,\mathbf t_{p,m}^{(r)}]^\top$.
The objective in \cref{eq:app_wp_target} is continuous and coercive, so its
argmin set is nonempty. For $p>1$, it is strictly convex, and hence the
minimizer is unique. With the convention
$\|\mathbf 0\|_2^{p-2}\mathbf 0=\mathbf 0$, it satisfies
\begin{equation}
    \label{eq:app_wp_first_order}
    \sum_{i=1}^{n}\sum_{\ell=1}^{N_i}
    \pi_{i,k\ell}^{(r)}
    \|\mathbf t_{p,k}^{(r)}-\mathbf x_{i,\ell}\|_2^{p-2}
    \bigl(\mathbf t_{p,k}^{(r)}-\mathbf x_{i,\ell}\bigr)
    =
    \mathbf 0.
\end{equation}
For $p=1$, \cref{eq:app_wp_target} is a weighted geometric-median problem and
may have multiple minimizers. For $p=2$,
\begin{equation}
    \label{eq:app_wp_p2_reduction}
    \mathbf T_2^{(r)}
    =
    \frac1n\sum_{i=1}^{n}
    \operatorname{diag}(\mathbf a)^{-1}
    \pi_i^{(r)}\mathbf X_i
    =
    \mathbf T^{(r)},
\end{equation}
which is exactly the target in \cref{eq:method_global_target}.

\subsubsection{Fr\'echet Minimization}
\label{subsubsec:app_wp_interpolation}

Under fully connected aggregation, define the displacement interpolation induced by the
row-normalized plan in \cref{eq:app_wp_conditional_measure}:
\begin{equation}
    \label{eq:app_wp_conditional_interpolation}
    \nu_{i,k,\eta_r}^{(r)}
    =
    \Bigl(
    \mathbf x\mapsto
    (1-\eta_r)\mathbf b_k^{(r)}+\eta_r\mathbf x
    \Bigr)_{\#}
    \nu_{i,k}^{(r)}
    =
    \frac1{a_k}
    \sum_{\ell=1}^{N_i}
    \pi_{i,k\ell}^{(r)}
    \delta_{(1-\eta_r)\mathbf b_k^{(r)}
    +\eta_r\mathbf x_{i,\ell}},
    \qquad
    \eta_r\in(0,1].
\end{equation}
The next position of atom $k$ is selected by minimizing the Wasserstein
Fr\'echet functional over Dirac measures:
\begin{equation}
    \label{eq:app_wp_interpolated_target}
    \mathbf b_k^{(r+1)}
    \in
    \mathop{\arg\min}_{\mathbf z\in\mathbb R^d}
    \frac1n\sum_{i=1}^{n}
    \mathbb W_p^p
    \bigl(\delta_{\mathbf z},\nu_{i,k,\eta_r}^{(r)}\bigr).
\end{equation}
The following identity gives the precise relation to the relaxed MM step and
also handles the non-unique case $p=1$.

\begin{mdframed}[style=MyFrame2]
\begin{restatable}[\textbf{Argmin Equivalence for the Interpolated Update}]{proposition}{propWpInterpolatedUpdate}
\label{prop:app_wp_equivalence}
For every $k\in[m]$ and $\eta_r\in(0,1]$,
\begin{align}
    &\mathop{\arg\min}_{\mathbf z\in\mathbb R^d}
    \frac1n\sum_{i=1}^{n}
    \mathbb W_p^p
    \bigl(\delta_{\mathbf z},\nu_{i,k,\eta_r}^{(r)}\bigr)
    \notag\\
    &\qquad=
    (1-\eta_r)\mathbf b_k^{(r)}
    +
    \eta_r
    \mathop{\arg\min}_{\mathbf t\in\mathbb R^d}
    \frac1n\sum_{i=1}^{n}
    \mathbb W_p^p
    \bigl(\delta_{\mathbf t},\nu_{i,k}^{(r)}\bigr).
    \label{eq:app_wp_argmin_equivalence}
\end{align}
Consequently, any selected minimizer
$\mathbf t_{p,k}^{(r)}$ in \cref{eq:app_wp_target} yields the valid update
\begin{equation}
    \label{eq:app_wp_relaxed_mm}
    \mathbf B^{(r+1)}
    =
    (1-\eta_r)\mathbf B^{(r)}
    +
    \eta_r\mathbf T_p^{(r)}.
\end{equation}
For $p>1$, the update is unique. For $p=1$, every minimizer of
\cref{eq:app_wp_interpolated_target} corresponds to a minimizer of
\cref{eq:app_wp_target}, and conversely.
\end{restatable}
\end{mdframed}
The proof is provided in \cref{app:proof:wp_equivalence}.

For $p=2$, combining \cref{eq:app_wp_relaxed_mm,eq:app_wp_p2_reduction}
gives
\begin{equation}
    \label{eq:app_wp_p2_exact_update}
    \mathbf B^{(r+1)}
    =
    \frac1n\sum_{i=1}^{n}
    \left[
    (1-\eta_r)\mathbf B^{(r)}
    +
    \eta_r\mathbf T_i^{(r)}
    \right],
\end{equation}
which is the fully-connected aggregation counterpart of the interpolation-then-gossip
update in \cref{eq:method_compact}.

\begin{remark}[\textbf{Why the conditional transport mass must be retained}]
An unrestricted Wasserstein barycenter of the full interpolated measures need
not preserve the correspondence between the $k$-th atoms. Moreover, for
$p\neq2$, replacing each $\nu_{i,k}^{(r)}$ by one local $p$-Fr\'echet minimizer
and then aggregating those points need not recover \cref{eq:app_wp_target}.
For example, let $p=4$,
$\nu_{1}=\delta_0$, and
$\nu_{2}=\frac12\delta_0+\frac12\delta_2$.
Their individual $4$-Fr\'echet minimizers are $0$ and $1$, whose equal-weight
$4$-Fr\'echet minimizer is $1/2$. In contrast, the pooled objective is
proportional to
$3t^4+(t-2)^4$ and is minimized at
$t=2/(1+\sqrt[3]{3})\neq1/2$.
Thus the row-wise mass splitting in the frozen plans cannot, in general, be
compressed before global aggregation.
\end{remark}

\subsubsection{Decentralized Realization}
\label{subsubsec:app_wp_decentralized}

The preceding identities describe the fully-connected aggregation MM step. On an
arbitrary connected graph, each agent applies the same construction at its
local support and approximately solves the resulting convex consensus problem.

\paragraph{\ding{182} Initialization.}
All agents start from an arbitrary ordered support:
\begin{equation}
    \label{eq:app_wp_init}
    \mathbf B_i^{(0)}
    =
    \mathbf B^{(0)},
    \qquad i\in[n].
\end{equation}

\paragraph{\ding{183} Local $\mathbb W_p$ transport and conditional displacement interpolation.}
At round $r$, agent $i$ computes
\begin{equation}
    \label{eq:app_wp_local_ot_decentralized}
    \pi_i^{(r)}
    \in
    \mathop{\arg\min}_{\pi\in\Pi(\mathbf a,\mathbf q_i)}
    \sum_{k=1}^{m}\sum_{\ell=1}^{N_i}
    \pi_{k\ell}
    \|\mathbf b_{i,k}^{(r)}-\mathbf x_{i,\ell}\|_2^p.
\end{equation}
It then forms, for each ordered atom $k$,
\begin{equation}
    \label{eq:app_wp_local_interpolation}
    \nu_{i,k,\eta_r}^{(r)}
    =
    \frac1{a_k}
    \sum_{\ell=1}^{N_i}
    \pi_{i,k\ell}^{(r)}
    \delta_{(1-\eta_r)\mathbf b_{i,k}^{(r)}
    +\eta_r\mathbf x_{i,\ell}}.
\end{equation}
Unlike a single barycentric projection, this measure retains the conditional
mass splitting represented by the $k$-th row of $\pi_i^{(r)}$.

\paragraph{\ding{184} Atom-wise Fr\'echet aggregation.}
For
$\mathbf Z=[\mathbf z_1,\ldots,\mathbf z_m]^\top$, define the local convex
objective
\begin{equation}
    \label{eq:app_wp_local_inner_objective}
    \Phi_{i,p}^{(r)}(\mathbf Z)
    =
    \sum_{k=1}^{m}\sum_{\ell=1}^{N_i}
    \pi_{i,k\ell}^{(r)}
    \left\|
    \mathbf z_k-
    \bigl[(1-\eta_r)\mathbf b_{i,k}^{(r)}
    +\eta_r\mathbf x_{i,\ell}\bigr]
    \right\|_2^p.
\end{equation}
The network approximately solves the standard consensus optimization problem
\begin{equation}
    \label{eq:app_wp_consensus_subproblem}
    \begin{aligned}
    \min_{\{\mathbf Z_i\}_{i=1}^{n}}
    &\quad
    \frac1n\sum_{i=1}^{n}
    \Phi_{i,p}^{(r)}(\mathbf Z_i)\\
    \text{subject to}
    &\quad
    \mathbf Z_i=\mathbf Z_j,
    \qquad
    (i,j)\in\mathcal E.
    \end{aligned}
\end{equation}
Only support-sized primal or first-order variables need to be exchanged; the
local point clouds remain at their agents. Any decentralized convex
optimization routine compatible with the communication graph and mixing matrix
$\mathbf W$ can be used for this inner problem.

When $p=2$, let
$\mathbf Y_i^{(r)}=(1-\eta_r)\mathbf B_i^{(r)}+
\eta_r\mathbf T_i^{(r)}$ as in \cref{eq:method_interpolation}, and let
$\mathbf y_{i,k}^{(r)}$ denote its $k$-th row. Completing the square gives
\begin{equation}
    \label{eq:app_wp_p2_inner_reduction}
    \Phi_{i,2}^{(r)}(\mathbf Z)
    =
    \sum_{k=1}^{m}a_k
    \|\mathbf z_k-\mathbf y_{i,k}^{(r)}\|_2^2
    +C_i^{(r)},
\end{equation}
where $C_i^{(r)}$ is independent of $\mathbf Z$. Hence the optimizer of
\cref{eq:app_wp_consensus_subproblem} is the arithmetic average of the local
interpolated support matrices. Choosing $S$ linear gossip steps to approximate
this average gives exactly the update in \cref{eq:method_gossip}. For
$p\neq2$, this quadratic reduction is unavailable and the inner aggregation is
generally nonlinear.

\begin{algorithm}[H]
\caption{\textbf{Generalized Decentralized Free-Support $\mathbb W_p$ Barycenter Solver}}
\label{alg:generalized_wp_barycenter}
\begin{algorithmic}[1]
\REQUIRE local measures $\{\mu_i\}$, mixing matrix $\mathbf W$, exponent
$p\in[1,\infty)$, number of atoms $m$, outer rounds $R$, interpolation
parameters $\{\eta_r\}_{r=0}^{R-1}$, and a prescribed inner stopping rule
\STATE Initialize $\mathbf B_i^{(0)}=\mathbf B^{(0)}$ and
$\mathbf a=\frac1m\mathbf 1_m$ for all agents.
\FOR{$r=0,1,\ldots,R-1$}
    \FOR{each agent $i$ in parallel}
        \STATE Compute $\pi_i^{(r)}$ from
        \cref{eq:app_wp_local_ot_decentralized}.
        \STATE Form $\Phi_{i,p}^{(r)}$ according to
        \cref{eq:app_wp_local_inner_objective}.
    \ENDFOR
    \STATE Approximately solve \cref{eq:app_wp_consensus_subproblem} over
    $\mathcal G$ using neighbor communication governed by $\mathbf W$, and set
    the resulting local variables as $\{\mathbf B_i^{(r+1)}\}_{i=1}^{n}$.
\ENDFOR
\RETURN Local support estimates $\{\mathbf B_i^{(R)}\}_{i=1}^{n}$.
\end{algorithmic}
\end{algorithm}

\subsubsection{Joint Optimization of Weights and Support}
\label{app:joint_weights_support}
The fixed-weight specialization in the main text isolates the contribution of movable support locations. Here we give a neighbor-only extension that also learns the atom weights. We describe the quadratic cost; this extension is an algorithmic construction, and the main-text convergence guarantees are not asserted for its joint iterates.

\paragraph{Joint objective and positive masses.}
Let $\mathcal B(\mathbf a,\mathbf B)=\sum_{k=1}^m a_k\delta_{\mathbf b_k}$ and define
\begin{equation}
 F_{\mathrm{joint}}(\mathbf a,\mathbf B)
 =\frac1n\sum_{i=1}^n f_i(\mathbf a;\mathbf B),\qquad
 f_i(\mathbf a;\mathbf B)=\min_{\pi\in\Pi(\mathbf a,\mathbf q_i)}
 \sum_{k,\ell}\pi_{k\ell}\|\mathbf b_k-\mathbf x_{i,\ell}\|_2^2.
\end{equation}
The general definition permits $\mathbf a\in\Delta_m$. To keep the relocation formula well-defined, the algorithm uses
$\Delta_m^\epsilon=\{\mathbf a:\mathbf1_m^\top\mathbf a=1,\ a_k\ge\epsilon\}$ with $0<\epsilon<1/m$. This is a positive-mass restriction of the general problem; zero-mass atoms would instead require an explicit removal or reinitialization rule. Each agent stores local variables $(\mathbf a_i,\mathbf B_i)$ with common atom labels.

\paragraph{Weight subproblem at frozen support.}
For any fixed $\mathbf B_i$, $f_i(\cdot;\mathbf B_i)$ is convex in its first marginal. Indeed, its transport dual is
\begin{equation}
 f_i(\mathbf a;\mathbf B_i)
 =\max_{\mathbf u,\mathbf v}
 \left\{\mathbf u^\top\mathbf a+\mathbf v^\top\mathbf q_i:
 u_k+v_\ell\le\|\mathbf b_{i,k}-\mathbf x_{i,\ell}\|_2^2\right\}.
\end{equation}
An optimal source potential $\mathbf u_i$ is therefore a subgradient with respect to $\mathbf a$. Its additive ambiguity can be removed by
$\mathbf h_i=\mathbf u_i-m^{-1}(\mathbf1_m^\top\mathbf u_i)\mathbf1_m$; the removed constant has no effect on simplex-constrained updates.
At outer round $r$, freeze the supports $\{\mathbf B_i^{(r)}\}$ and run $L_r$ projected consensus-subgradient steps, initialized at $\mathbf c_i^{(0)}=\mathbf a_i^{(r)}$:
\begin{equation}
 \mathbf c_i^{(t+1)}=\operatorname{Proj}_{\Delta_m^\epsilon}
 \left(\sum_j w_{ij}\mathbf c_j^{(t)}-\beta_{r,t}\mathbf h_i^{(t)}\right),
 \quad t=0,\ldots,L_r-1.
 \label{eq:joint_weight_step}
\end{equation}
Here $\mathbf h_i^{(t)}$ is obtained by local OT with marginals $(\mathbf c_i^{(t)},\mathbf q_i)$ and support $\mathbf B_i^{(r)}$, and $\beta_{r,t}>0$ is a weight stepsize. Only mass vectors are communicated. Set $\widetilde{\mathbf a}_i^{(r)}=\mathbf c_i^{(L_r)}$. Finite $L_r$ gives an approximate convex consensus solve and need not yield identical masses at different agents.

\paragraph{Support update with the updated masses.}
After the weight block, recompute a local optimal plan
$\widetilde\pi_i^{(r)}\in\Pi(\widetilde{\mathbf a}_i^{(r)},\mathbf q_i)$ at support $\mathbf B_i^{(r)}$. This recomputation is essential: a plan computed before changing the weights generally has the wrong row marginal. Form
\begin{equation}
 \mathbf T_i^{(r)}=\operatorname{diag}(\widetilde{\mathbf a}_i^{(r)})^{-1}
 \widetilde\pi_i^{(r)}\mathbf X_i,\qquad
 \mathbf Y_i^{(r)}=(1-\eta_r)\mathbf B_i^{(r)}+\eta_r\mathbf T_i^{(r)},
 \quad 0<\eta_r\le1.
\end{equation}
When local masses differ, exchange both masses and mass-weighted support moments rather than averaging locations alone. Initialize
$\mathbf d_i^{(0)}=\widetilde{\mathbf a}_i^{(r)}$ and
$\mathbf M_i^{(0)}=\operatorname{diag}(\widetilde{\mathbf a}_i^{(r)})\mathbf Y_i^{(r)}$.
For $s=0,\ldots,S_r-1$, apply
\begin{equation}
 \mathbf d_i^{(s+1)}=\sum_jw_{ij}\mathbf d_j^{(s)},\qquad
 \mathbf M_i^{(s+1)}=\sum_jw_{ij}\mathbf M_j^{(s)}.
 \label{eq:joint_moment_gossip}
\end{equation}
Finally set
\begin{equation}
 \mathbf a_i^{(r+1)}=\mathbf d_i^{(S_r)},\qquad
 \mathbf B_i^{(r+1)}=\operatorname{diag}(\mathbf d_i^{(S_r)})^{-1}\mathbf M_i^{(S_r)}.
 \label{eq:joint_recovery}
\end{equation}
Convex averaging preserves $\Delta_m^\epsilon$, so every division is well-defined. Double stochasticity preserves network-average masses and first moments; the communicated payload per moment-gossip step is $m(d+1)$ scalars per message. Local samples, couplings and target-side dual potentials remain at their agents.

\begin{algorithm}[H]

\caption{Joint Weight--Support Interpolation-Then-Gossip}
\label{alg:joint_weights_support}
\begin{algorithmic}[1]
\REQUIRE local measures $\{\mu_i\}$, mixing matrix $\mathbf W$, $m$, $R$, $\epsilon$, weight depths $\{L_r\}$, gossip depths $\{S_r\}$, stepsizes $\{\beta_{r,t}\}$ and $\{\eta_r\}$
\STATE Initialize $\mathbf a_i^{(0)}=m^{-1}\mathbf1_m$ and ordered supports $\mathbf B_i^{(0)}$.
\FOR{$r=0,\ldots,R-1$}
 \STATE Freeze $\{\mathbf B_i^{(r)}\}$; run $L_r$ steps of \cref{eq:joint_weight_step} to obtain $\{\widetilde{\mathbf a}_i^{(r)}\}$.
 \FOR{each agent $i$ in parallel}
  \STATE Recompute $\widetilde\pi_i^{(r)}$ using the updated mass marginal.
  \STATE Compute $\mathbf T_i^{(r)}$ and interpolate to $\mathbf Y_i^{(r)}$.
 \ENDFOR
 \STATE Run $S_r$ neighbor-gossip steps on masses and moments via \cref{eq:joint_moment_gossip}.
 \STATE Recover $(\mathbf a_i^{(r+1)},\mathbf B_i^{(r+1)})$ via \cref{eq:joint_recovery}.
\ENDFOR
\RETURN local weighted barycenters $\sum_k a_{i,k}^{(R)}\delta_{\mathbf b_{i,k}^{(R)}}$.
\end{algorithmic}

\end{algorithm}

\paragraph{Relation to the main-text method and guarantees.}
Disabling the weight block and keeping all masses uniform makes \cref{eq:joint_moment_gossip,eq:joint_recovery} exactly the support gossip in the main text. Thus the original solver is a fixed-weight specialization of this extension.
For an ideal alternating scheme starting from a common support, an exactly solved common weight block cannot increase $F_{\mathrm{joint}}$ at fixed support. Recomputed optimal plans then define the usual quadratic majorizer in the support block. Exact aggregation of the targets and a damped support step therefore cannot increase the joint objective either. This blockwise descent argument requires common variables and exact subproblem solves. It does not establish monotonicity or joint stationarity for finite $L_r,S_r$, where local supports and masses can disagree. Such guarantees require additional control of both weight-solver and mixing errors; the main-text fixed-weight theorems are unchanged.

For a general finite exponent $p$, the weight block remains convex with cost $\|\mathbf b_k-\mathbf x_{i,\ell}\|_2^p$. The quadratic barycentric support update must then be replaced by the corresponding coupling-weighted convex location subproblem, as in the generalized support construction. No arithmetic-average reduction is asserted for $p\ne2$.

\subsection{Theoretical Analysis}
\label{subsec:app_wp_theory}

\subsubsection{Fully-Connected Aggregation Descent Analysis}
\label{subsubsec:app_wp_exact_descent}

For a selected exact surrogate minimizer $\mathbf T_p^{(r)}$, define the
surrogate gap
\begin{equation}
    \label{eq:app_wp_residual}
    \Delta_p^{(r)}
    =
    \mathcal Q_p^{(r)}(\mathbf B^{(r)})
    -
    \min_{\mathbf Z}\mathcal Q_p^{(r)}(\mathbf Z)
    =
    \mathcal Q_p^{(r)}(\mathbf B^{(r)})
    -
    \mathcal Q_p^{(r)}(\mathbf T_p^{(r)}).
\end{equation}
This quantity is nonnegative and vanishes exactly when the current support
minimizes the frozen surrogate associated with the selected optimal plans.

Let $p\in[1,\infty)$, let $\eta\in(0,1]$ be constant, and suppose
$\mathbf B^{(r+1)}=(1-\eta)\mathbf B^{(r)}
+\eta\mathbf T_p^{(r)}$, where $\mathbf T_p^{(r)}$ minimizes
$\mathcal Q_p^{(r)}(\cdot)$. Let $F_{p,m}^{\inf}$ be the infimum of $F_p$
over the fixed-mass $m$-atom family.

\begin{mdframed}[style=MyFrame1]
\begin{restatable}[\textbf{Monotonicity and Best-Iterate Surrogate-Gap Bound}]{theorem}{thmWpSurrogateGap}
\label{thm:app_wp_descent}
For every $r\ge0$ and $R\ge1$,
\begin{equation}
    \label{eq:app_wp_descent}
    F_p(\mathbf B^{(r+1)})
    \leq
    F_p(\mathbf B^{(r)})
    -
    \eta\Delta_p^{(r)},
\end{equation}
and
\begin{equation}
    \label{eq:app_wp_rate}
    \min_{0\leq r<R}\Delta_p^{(r)}
    \leq
    \frac{F_p(\mathbf B^{(0)})-F_{p,m}^{\inf}}{R\eta}
    =
    \mathcal O\!\left(\frac1R\right).
\end{equation}
\end{restatable}
\end{mdframed}
The proof is provided in \cref{app:proof:wp_descent}.

\begin{remark}[\textbf{Recovery of the quadratic result}]
For $p=2$ and $F_2=F$, $\mathbf T_2^{(r)}=\mathbf T^{(r)}$, and
\begin{equation}
    \label{eq:app_wp_p2_residual}
    \Delta_2^{(r)}
    =
    m^{-1}\|\mathbf T^{(r)}-\mathbf B^{(r)}\|_F^2
    =
    \Delta^{(r)}.
\end{equation}
The exact quadratic expansion used in \cref{thm:fc_exact_descent_rate}
sharpens the generic coefficient $\eta$ in \cref{eq:app_wp_descent} to
$\eta(2-\eta)$. Thus the generalized result matches the main-text target and
rate order, while the main-text theorem exploits additional quadratic
structure.
\end{remark}

\begin{mdframed}[style=MyFrame2]
\begin{restatable}[\textbf{Clarke interpretation under fully connected aggregation}]{proposition}{propExactClarkeInterpretation}
\label{prop:exact_clarke_interpretation}
Let $\mathbf B$ be a common support, let $\pi_i$ be any exact optimal
transport plan between $(\mathbf B,\mathbf a)$ and $(\mathbf X_i,\mathbf q_i)$,
and define
\[
\mathbf T_i=\operatorname{diag}(\mathbf a)^{-1}\pi_i\mathbf X_i,
\qquad
\mathbf T=\frac1n\sum_{i=1}^n\mathbf T_i .
\]
For the uniform masses $\mathbf a=m^{-1}\mathbf 1_m$ used in this paper,
\begin{equation}
\label{eq:app_selected_clarke_subgradient}
\boldsymbol\xi(\mathbf B;\mathbf T)
:=\frac{2}{m}(\mathbf B-\mathbf T)
\in\partial^C F(\mathbf B).
\end{equation}
Consequently, the residual satisfies
\begin{equation}
\label{eq:app_clarke_residual_identity}
\Delta(\mathbf B;\mathbf T)
=m^{-1}\|\mathbf T-\mathbf B\|_F^2
=\frac{m}{4}\|\boldsymbol\xi(\mathbf B;\mathbf T)\|_F^2,
\qquad
\operatorname{dist}^2\!\left(0,\partial^C F(\mathbf B)\right)
\le \frac{4}{m}\Delta(\mathbf B;\mathbf T).
\end{equation}
Thus, under fully connected aggregation, every selected set of exact optimal plans
produces a valid Clarke subgradient, and the quantity in
\cref{thm:fc_exact_descent_rate} is its squared norm up to the stated constant.
\end{restatable}
\end{mdframed}

\begin{proof}
The reason is that, under fully connected aggregation, all selected plans are optimal at the same support. For agent $i$, expanding the squared transport cost gives
\[
f_i(\mathbf B)=\sum_{k=1}^m a_k\|\mathbf b_k\|_2^2-g_i(\mathbf B),
\]
where $g_i$ is the maximum, over the transport polytope, of affine functions of $\mathbf B$:
\[
g_i(\mathbf B)=
\max_{\pi\in\Pi(\mathbf a,\mathbf q_i)}
\left\{2\sum_{k,\ell}\pi_{k\ell}\langle\mathbf b_k,\mathbf x_{i,\ell}\rangle
-
\sum_{k,\ell}\pi_{k\ell}\|\mathbf x_{i,\ell}\|_2^2\right\}.
\]
Thus $F=H-G$, with $H(\mathbf B)=m^{-1}\|\mathbf B\|_F^2$ smooth and $G=n^{-1}\sum_i g_i$ convex and polyhedral. If $\pi_i$ is optimal at $\mathbf B$, its affine function attains the maximum in $g_i$; therefore its slope $2\pi_i\mathbf X_i$ is a subgradient. Averaging gives
\[
\frac2n\sum_{i=1}^n\pi_i\mathbf X_i\in\partial G(\mathbf B).
\]
For a smooth function minus a convex polyhedral function, Clarke calculus gives
$\partial^C F(\mathbf B)=\nabla H(\mathbf B)-\partial G(\mathbf B)$
\citep{clarke1990optimization}. Since uniform masses imply $\mathbf T_i=m\pi_i\mathbf X_i$,
\[
\frac{2}{m}(\mathbf B-\mathbf T)
=
\nabla H(\mathbf B)-\frac2n\sum_{i=1}^n\pi_i\mathbf X_i
\in\partial^C F(\mathbf B).
\]
This proves \cref{eq:app_selected_clarke_subgradient}; the norm identities follow directly. Nonuniqueness causes no problem: every selected optimal plan defines an active affine function and hence a valid subgradient.
\end{proof}

\paragraph{What fixed and increasing gossip depths guarantee.}
With fixed gossip depth, $\pi_i^{(r)}$ is optimal at the local support $\mathbf B_i^{(r)}$ and need not be optimal at the network average $\bar{\mathbf B}^{(r)}$. The preceding common-support argument therefore does not apply at the average. In particular,
\begin{equation}
\label{eq:app_finite_gossip_update_identity}
\Delta^{(r)}
=
\frac{1}{m\eta^2}
\|\bar{\mathbf B}^{(r+1)}-\bar{\mathbf B}^{(r)}\|_F^2
\end{equation}
is exactly the squared size of the network-average update, scaled by $m\eta^2$. Local directions may cancel even when the true Clarke subgradients at the average are not small. Accordingly, \cref{thm:arbitrary_topology_exact_rate} bounds disagreement and average-update size.

\Cref{cor:increasing_gossip_clarke_stationarity} uses a different communication regime. The condition $\sum_r\rho^{S_r}<\infty$ makes the total mixing error finite, so disagreement and average motion both vanish. Along a convergent subsequence, all agents approach the same support. Compactness provides limiting transport plans, and continuity of the linear-program costs shows that these plans are optimal at the common limit. Their averaged target equals that limit; \cref{prop:exact_clarke_interpretation} then gives a zero Clarke subgradient. This proves stationarity of every accumulation point without assuming that the exact-OT plan map is continuous or unique.

If the local plans are unique at an accumulation point, \cref{cor:unique_plan_refinement} additionally controls the ordinary Clarke residual along the approaching subsequence. The entropy-regularized theorem concerns exactly solved regularized subproblems.

\clearpage
\subsubsection{Inexact Common Inner-Solution Analysis}
\label{subsubsec:app_wp_inexact}

The next result records the effect of an inexact but common inner solution.

Let $p\in[1,\infty)$ and $\eta\in(0,1]$. Assume that every outer
round starts from a common support and returns a common inner solution
$\widehat{\mathbf B}^{(r+1)}$, which is used as the next outer iterate:
$\mathbf B^{(r+1)}:=\widehat{\mathbf B}^{(r+1)}$.
Hats mark the output of the approximate inner solve. Define
\begin{equation}
    \label{eq:app_wp_inexact_target}
    \widehat{\mathbf T}_p^{(r)}
    =
    \frac{\widehat{\mathbf B}^{(r+1)}
    -(1-\eta)\mathbf B^{(r)}}{\eta},
\end{equation}
and suppose
\begin{equation}
    \label{eq:app_wp_inner_accuracy}
    \mathcal Q_p^{(r)}(\widehat{\mathbf T}_p^{(r)})
    \leq
    \min_{\mathbf Z}\mathcal Q_p^{(r)}(\mathbf Z)
    +
    \varepsilon_r.
\end{equation}
Equivalently, the interpolated inner objective has gap at most
$\eta^p\varepsilon_r$:
\begin{equation}
    \label{eq:app_wp_interpolated_accuracy}
    \frac1n\sum_{i=1}^{n}
    \Phi_{i,p}^{(r)}(\widehat{\mathbf B}^{(r+1)})
    -
    \min_{\mathbf Z}
    \frac1n\sum_{i=1}^{n}\Phi_{i,p}^{(r)}(\mathbf Z)
    \leq
    \eta^p\varepsilon_r.
\end{equation}

\begin{mdframed}[style=MyFrame2]
\begin{restatable}[\textbf{Inexact Common Inner Solution}]{corollary}{corWpInexactInner}
\label{cor:app_wp_inexact}
For every $R\ge1$,
\begin{equation}
    \label{eq:app_wp_inexact_descent}
    F_p(\widehat{\mathbf B}^{(r+1)})
    \leq
    F_p(\mathbf B^{(r)})
    -
    \eta\Delta_p^{(r)}
    +
    \eta\varepsilon_r,
\end{equation}
and
\begin{equation}
    \label{eq:app_wp_inexact_rate}
    \min_{0\leq r<R}\Delta_p^{(r)}
    \leq
    \frac{F_p(\mathbf B^{(0)})-F_{p,m}^{\inf}}{R\eta}
    +
    \frac1R\sum_{r=0}^{R-1}\varepsilon_r.
\end{equation}
\end{restatable}
\end{mdframed}
The proof is provided in \cref{app:proof:wp_inexact}.

\begin{remark}[\textbf{Finite inner consensus and topology dependence}]
\Cref{cor:app_wp_inexact} applies when the inner routine returns a common
approximate solution. After finitely many inner communication rounds, local
inner iterates may also disagree. Bounding that disagreement requires the
convergence properties of the specific decentralized convex optimizer used in
\cref{eq:app_wp_consensus_subproblem}. The case $p=2$ is exceptional because
the inner problem reduces to arithmetic averaging, so the direct $\rho^S$
contraction analysis in the main text applies.
\end{remark}

\begin{remark}[\textbf{Entropy-regularized local transport}]
The same construction applies when \cref{eq:app_wp_local_ot_decentralized} is
replaced by entropy-regularized optimal transport with ground cost
$\|\mathbf b_{i,k}^{(r)}-\mathbf x_{i,\ell}\|_2^p$. Once the regularized plans
are frozen, the entropy terms are constant with respect to the candidate
support. Therefore the atom-wise surrogate target and the fully-connected aggregation MM
arguments remain unchanged for the corresponding regularized objective
\citep{cuturi2013sinkhorn}.
\end{remark}

\subsubsection{A Concrete Finite-Communication Inner Solver}
\label{subsubsec:app_wp_tree_inner_solver}

We now specify one concrete realization of the inner consensus problem in
\cref{eq:app_wp_consensus_subproblem}. Fix an outer round $r$ with a common
support $\mathbf B^{(r)}$, let $\eta_r=\eta$, and define
\begin{equation}
    \label{eq:app_wp_tree_inner_objective}
    \Phi_p^{(r)}(\mathbf Z)
    =
    \frac1n\sum_{i=1}^{n}\Phi_{i,p}^{(r)}(\mathbf Z).
\end{equation}
For this subsection, suppose that the compact support domain has the form
$\mathcal X=\mathcal K^m$, where
$\mathcal K\subset\mathbb R^d$ is compact and convex and contains every row
$\mathbf b_k^{(r)}$ of $\mathbf B^{(r)}$ and every local support point. Choose a rooted spanning tree
$\mathcal T\subseteq\mathcal G$ with height $h_{\mathcal T}$. At inner
iteration $t$, every agent computes
$\mathbf G_i^{(t)}\in\partial\Phi_{i,p}^{(r)}(\mathbf Z^{(t)})$,
runs a tree convergecast and broadcast to obtain
$\bar{\mathbf G}^{(t)}=n^{-1}\sum_i\mathbf G_i^{(t)}$, and applies
\begin{equation}
    \label{eq:app_wp_tree_inner_update}
    \mathbf Z^{(t+1)}
    =
    \operatorname{Proj}_{\mathcal X}
    \left(
    \mathbf Z^{(t)}-\alpha_t\bar{\mathbf G}^{(t)}
    \right).
\end{equation}
All agents start from the same $\mathbf Z^{(0)}\in\mathcal X$ and therefore keep an exactly
common inner iterate.

Define
\begin{equation}
    \label{eq:app_wp_tree_constants}
    D_{\mathcal X}
    =
    \sup_{\mathbf Z,\mathbf Z'\in\mathcal X}
    \|\mathbf Z-\mathbf Z'\|_F,
    \qquad
    G_p
    =
    pD_{\mathcal K}^{p-1}\|\mathbf a\|_2.
\end{equation}
For $p\ge2$, also set
\begin{equation}
    \label{eq:app_wp_tree_smoothness}
    L_p
    =
    p(p-1)a_{\max}D_{\mathcal K}^{p-2},
    \qquad
    a_{\max}=\max_k a_k.
\end{equation}

For $1\le p<2$, use
$\alpha_t=D_{\mathcal X}/(G_p\sqrt T)$ and return the averaged iterate
$\widehat{\mathbf Z}^{(T)}
=T^{-1}\sum_{t=0}^{T-1}\mathbf Z^{(t)}$.
For $p\ge2$, use $\alpha_t=1/L_p$ and set
$\widehat{\mathbf Z}^{(T)}=\mathbf Z^{(T)}$.

\begin{mdframed}[style=MyFrame1]
\begin{restatable}[\textbf{Finite-Communication Inner Rate}]{theorem}{thmWpTreeInnerRate}
\label{thm:app_wp_tree_inner_rate}
The common inner output satisfies
\begin{equation}
    \label{eq:app_wp_tree_inner_rate}
    \Phi_p^{(r)}(\widehat{\mathbf Z}^{(T)})
    -
    \min_{\mathbf Z\in\mathcal X}\Phi_p^{(r)}(\mathbf Z)
    \le
    \begin{cases}
    D_{\mathcal X}G_p/\sqrt T, & 1\le p<2,\\[1mm]
    L_pD_{\mathcal X}^2/(2T), & p\ge2.
    \end{cases}
\end{equation}
Each inner iteration uses $2h_{\mathcal T}$ synchronous communication rounds.
\end{restatable}
\end{mdframed}

The proof is provided in \cref{app:proof:wp_tree_inner_rate}. At outer round $r$,
set $\widehat{\mathbf B}^{(r+1)}:=\widehat{\mathbf Z}^{(T_r)}$ and
$\mathbf B^{(r+1)}:=\widehat{\mathbf B}^{(r+1)}$.
To connect the inner rate to \cref{cor:app_wp_inexact}, choose $T_r$ so that
\begin{equation}
    \label{eq:app_wp_tree_required_gap}
    \Phi_p^{(r)}(\widehat{\mathbf B}^{(r+1)})
    -
    \min_{\mathbf Z\in\mathcal X}\Phi_p^{(r)}(\mathbf Z)
    \le
    \eta^p\varepsilon_r.
\end{equation}
It is sufficient to take
\begin{equation}
    \label{eq:app_wp_tree_iterations}
    T_r
    \ge
    \begin{cases}
    \left(
    D_{\mathcal X}G_p/(\eta^p\varepsilon_r)
    \right)^2, & 1\le p<2,\\[1mm]
    L_pD_{\mathcal X}^2/(2\eta^p\varepsilon_r), & p\ge2.
    \end{cases}
\end{equation}

\begin{mdframed}[style=MyFrame2]
\begin{restatable}[\textbf{End-to-End Communication Bound for the Selected Surrogate Gap}]{corollary}{corWpTreeOuterRate}
\label{cor:app_wp_tree_outer_rate}
If \cref{eq:app_wp_tree_required_gap} holds at every outer round, then
\begin{equation}
    \label{eq:app_wp_tree_outer_rate}
    \min_{0\le r<R}\Delta_p^{(r)}
    \le
    \frac{F_p(\mathbf B^{(0)})-F_{p,m}^{\inf}}{R\eta}
    +
    \frac1R\sum_{r=0}^{R-1}\varepsilon_r.
\end{equation}
With $\varepsilon_r=\epsilon/2$ and
$R=\left\lceil
2(F_p(\mathbf B^{(0)})-F_{p,m}^{\inf})/(\eta\epsilon)
\right\rceil$, the total communication-round complexity is
\begin{equation}
    \label{eq:app_wp_tree_total_complexity}
    \begin{cases}
    \mathcal O\!\left(
    h_{\mathcal T}
    (F_p(\mathbf B^{(0)})-F_{p,m}^{\inf})
    D_{\mathcal X}^2G_p^2/
    (\eta^{2p+1}\epsilon^3)
    \right), & 1\le p<2,\\[1mm]
    \mathcal O\!\left(
    h_{\mathcal T}
    (F_p(\mathbf B^{(0)})-F_{p,m}^{\inf})
    L_pD_{\mathcal X}^2/
    (\eta^{p+1}\epsilon^2)
    \right), & p\ge2.
    \end{cases}
\end{equation}
\end{restatable}
\end{mdframed}
This is a finite neighbor-communication result whose topology dependence is
through $h_{\mathcal T}$.
The proof is provided in \cref{app:proof:wp_tree_outer_rate}.
The complexity guarantees an $\epsilon$-accurate selected frozen-surrogate gap; for $p=2$ in this common-support setting, it specializes to the fully-connected aggregation Clarke residual in \cref{prop:exact_clarke_interpretation}.

\newpage
\section{Proofs}
\label{app:theory_proofs}

\textbf{Notation.} The Frobenius norm is $\|\cdot\|_F$; normalized support
distances use $m^{-1/2}\|\cdot\|_F$, with normalization factors written
explicitly. Unsubscripted matrix inner products are Frobenius inner products.
Gossip identities use the local supports $\mathbf B_i^{(r)}$ and
interpolated supports $\mathbf Y_i^{(r)}$ (or $\mathbf Y_{i,\tau}^{(r)}$
for the regularized variant); mixing-matrix entries act on the agent index.

\subsection*{Auxiliary Lemmata}
\label{app:proof:auxiliary_lemmata}
\label{app:proof_topology_lemmas}
\label{app:proof_sinkhorn_stability}

We first collect several elementary inequalities and regularity facts used in
the convergence proofs.

\begin{mdframed}[style=MyFrame2]
\begin{lemma}[\textbf{Cauchy--Schwarz under the normalized Frobenius inner product}]
\label{lem:weighted_cauchy_schwarz}
For support matrices $\mathbf U=[\mathbf u_1,\ldots,\mathbf u_m]^\top$ and
$\mathbf V=[\mathbf v_1,\ldots,\mathbf v_m]^\top$, define
\[
    \langle \mathbf U,\mathbf V\rangle_m
    \triangleq
    \frac1m\sum_{k=1}^{m}\langle \mathbf u_k,\mathbf v_k\rangle .
\]
Then
\begin{equation}
    |\langle \mathbf U,\mathbf V\rangle_m|
    \le
    m^{-1/2}\|\mathbf U\|_F\,m^{-1/2}\|\mathbf V\|_F.
\end{equation}
\end{lemma}
\end{mdframed}

\begin{proof}
By definition,
\[
    m^{-1}\|\mathbf U\|_{F}^{2}
    =
    \frac1m\sum_{k=1}^{m}\|\mathbf u_k\|_2^2,
    \qquad
    m^{-1}\|\mathbf V\|_{F}^{2}
    =
    \frac1m\sum_{k=1}^{m}\|\mathbf v_k\|_2^2.
\]
Therefore,
\begin{align}
    |\langle \mathbf U,\mathbf V\rangle_m|
    &=
    \left|
    \frac1m\sum_{k=1}^{m}
    \langle \mathbf u_k,\mathbf v_k\rangle
    \right| \notag\\
    &\le
    \left(\frac1m\sum_{k=1}^{m}\|\mathbf u_k\|_2^2\right)^{1/2}
    \left(\frac1m\sum_{k=1}^{m}\|\mathbf v_k\|_2^2\right)^{1/2},
\end{align}
which proves the claim.
\end{proof}

\begin{mdframed}[style=MyFrame2]
\begin{lemma}[\textbf{Young's inequality}]
\label{lem:young_inequality}
For any $a,b\ge0$ and any $\theta>0$,
\begin{equation}
    2ab
    \le
    \theta a^2+\frac{1}{\theta}b^2 .
\end{equation}
Consequently, for any support matrices $\mathbf U,\mathbf V$ and any
$\theta>0$,
\begin{equation}
    2|\langle \mathbf U,\mathbf V\rangle_m|
    \le
    \theta m^{-1}\|\mathbf U\|_F^2
    +
    \frac{1}{\theta}m^{-1}\|\mathbf V\|_F^2 .
\end{equation}
\end{lemma}
\end{mdframed}

\begin{proof}
The scalar inequality follows from
\[
    0
    \le
    \left(\sqrt{\theta}a-\frac{1}{\sqrt{\theta}}b\right)^2
    =
    \theta a^2-2ab+\frac{1}{\theta}b^2 .
\]
The matrix form follows by applying
\cref{lem:weighted_cauchy_schwarz} and then the scalar inequality with
$a=m^{-1/2}\|\mathbf U\|_F$ and $b=m^{-1/2}\|\mathbf V\|_F$.
\end{proof}

\textbf{Entropy-regularized notation and auxiliary results.}
\label{app:entropic_variant}
Replacing \cref{eq:method_ot} by the regularized local problem changes only the
transport plan used to form the barycentric target; interpolation and gossip
remain unchanged. The statements below concern exact solutions of the
regularized transport subproblems; Sinkhorn iterations are one numerical
approximation.

For $\tau>0$, define the entropy-regularized $\mathbb W_2$ barycenter objective
\begin{equation}
\label{eq:app_entropic_objective}
F_\tau(\mathbf B)
=
\frac1n\sum_{i=1}^{n}
\min_{\pi\in\Pi(\mathbf a,\mathbf q_i)}
\left\{
\sum_{k=1}^{m}\sum_{\ell=1}^{N_i}
\pi_{k\ell}\|\mathbf b_k-\mathbf x_{i,\ell}\|_2^2
+
\tau\sum_{k=1}^{m}\sum_{\ell=1}^{N_i}
\pi_{k\ell}\log\pi_{k\ell}
\right\},
\end{equation}
where $0\log0$ is interpreted as zero. Let $F_{\tau,m}^{\inf}$ be the infimum of $F_\tau$ over the $m$-atom support family.

Write $\pi_{i,\tau}(\mathbf B)$ for the exact entropy-regularized optimal
plan at support $\mathbf B$, and define the local target map and its average by
\[
\mathbf T_{i,\tau}(\mathbf B)
=\operatorname{diag}(\mathbf a)^{-1}\pi_{i,\tau}(\mathbf B)\mathbf X_i,
\qquad
\mathbf T_\tau(\mathbf B)
=\frac1n\sum_{i=1}^{n}\mathbf T_{i,\tau}(\mathbf B).
\]
The regularized residual is the same normalized target displacement used in
the main analysis:
\[
\Delta_\tau(\mathbf B)
=\Delta(\mathbf B;\mathbf T_\tau(\mathbf B))
=m^{-1}\|\mathbf T_\tau(\mathbf B)-\mathbf B\|_F^2.
\]
We write $\mathcal Q_\tau(\mathbf Z\mid\mathbf B)$ for the regularized
surrogate whose plans are frozen at the explicitly specified support
$\mathbf B$; its entropy term is retained so that
$\mathcal Q_\tau(\mathbf B\mid\mathbf B)=F_\tau(\mathbf B)$.

\begin{mdframed}[style=MyFrame2]
\begin{lemma}[\textbf{Fully-connected aggregation descent for entropy-regularized transport}]
\label{lem:fc_sinkhorn_exact_aggregation}
At round $r$, let $\mathbf T_\tau^{(r)}=\mathbf T_\tau(\mathbf B^{(r)})$
be the MM target at the common support. Its residual is
$\Delta_\tau(\mathbf B^{(r)})=m^{-1}\|\mathbf T_\tau^{(r)}-\mathbf B^{(r)}\|_F^2$.
Then $F_\tau(\mathbf B^{(r+1)})\le
F_\tau(\mathbf B^{(r)})-\gamma_\eta\Delta_\tau(\mathbf B^{(r)})$ and, for every
$R\ge1$,
\begin{equation}
\min_{0\le r<R}\Delta_\tau(\mathbf B^{(r)})
\le
\frac{F_\tau(\mathbf B^{(0)})-F_{\tau,m}^{\inf}}{R\gamma_\eta}.
\end{equation}
\end{lemma}
\end{mdframed}

\begin{proof}
Let $\pi_{i,\tau}^{(r)}=\pi_{i,\tau}(\mathbf B^{(r)})$ be the entropy-regularized optimal coupling between
$(\mathbf B^{(r)},\mathbf a)$ and $(\mathbf X_i,\mathbf q_i)$, and define
$\mathbf T_\tau^{(r)}=n^{-1}\sum_{i=1}^{n}\operatorname{diag}(\mathbf a)^{-1}\pi_{i,\tau}^{(r)}\mathbf X_i$. The frozen
regularized surrogate is
\begin{align}
    \mathcal Q_\tau(\mathbf Z\mid\mathbf B^{(r)})
    &\triangleq
    \frac1n\sum_{i=1}^{n}
    \sum_{k=1}^{m}
    \sum_{\ell=1}^{N_i}
    [\pi_{i,\tau}^{(r)}]_{k\ell}
    \|\mathbf z_k-\mathbf x_{i,\ell}\|_2^2 \notag\\
    &\quad
    +
    \frac{\tau}{n}\sum_{i=1}^{n}
    \sum_{k=1}^{m}
    \sum_{\ell=1}^{N_i}
    [\pi_{i,\tau}^{(r)}]_{k\ell}
    \log [\pi_{i,\tau}^{(r)}]_{k\ell}.
\end{align}
After freezing $\pi_{i,\tau}^{(r)}$, the entropy term does not depend on
$\mathbf Z$. Expanding the squared-distance part exactly as in the proof of
\cref{thm:fc_exact_descent_rate} gives
\begin{align}
    \mathcal Q_\tau(\mathbf Z\mid\mathbf B^{(r)})
    &=
    m^{-1}\|\mathbf Z-\mathbf T_\tau^{(r)}\|_{F}^{2} \notag\\
    &\quad
    +
    \frac1n\sum_{i=1}^{n}
    \sum_{k=1}^{m}
    \sum_{\ell=1}^{N_i}
    [\pi_{i,\tau}^{(r)}]_{k\ell}
    \|\mathbf x_{i,\ell}\|_2^2
    -
    m^{-1}\|\mathbf T_\tau^{(r)}\|_{F}^{2} \notag\\
    &\quad
    +
    \frac{\tau}{n}\sum_{i=1}^{n}
    \sum_{k=1}^{m}
    \sum_{\ell=1}^{N_i}
    [\pi_{i,\tau}^{(r)}]_{k\ell}
    \log [\pi_{i,\tau}^{(r)}]_{k\ell}.
\end{align}
The last three terms appear in both
$\mathcal Q_\tau(\mathbf B^{(r+1)}\mid\mathbf B^{(r)})$ and
$\mathcal Q_\tau(\mathbf B^{(r)}\mid\mathbf B^{(r)})$, and cancel in the
difference. Therefore, the same relaxed-surrogate calculation yields
\begin{equation}
    F_\tau(\mathbf B^{(r+1)})
    \le
    F_\tau(\mathbf B^{(r)})
    -
    \gamma_\eta\Delta_\tau(\mathbf B^{(r)}).
\end{equation}
Summing over $r=0,\ldots,R-1$ and using
$F_\tau(\mathbf B^{(R)})\ge F_{\tau,m}^{\inf}$ proves the lemma.
\end{proof}

With positive active marginals, the entropy-regularized coupling is unique.
For the uniform mass vector $\mathbf a=m^{-1}\mathbf1_m$, Danskin's theorem
gives $\nabla F_\tau(\mathbf B)=2m^{-1}(\mathbf B-\mathbf T_\tau(\mathbf B))$.
Thus $\Delta_\tau(\mathbf B)=(m/4)\|\nabla F_\tau(\mathbf B)\|_F^2$
is a squared-gradient stationarity measure for the smooth regularized objective.

For finite-step gossip, we use the following regularity condition on the regularized interpolation map.

\begin{assumption}
\label{assump:sinkhorn_topology_regular}
\textbf{Regularized-map stability.}
For each agent $i$, define
$\mathbf Y_{i,\tau}(\mathbf B)=(1-\eta)\mathbf B+\eta\mathbf T_{i,\tau}(\mathbf B)$.
For a fixed $\tau>0$, assume that $\mathbf Y_{i,\tau}$ is $L$-Lipschitz on the compact support domain $\mathcal X$ under the normalized Frobenius distance:
$m^{-1/2}\|\mathbf Y_{i,\tau}(\mathbf B)-\mathbf Y_{i,\tau}(\mathbf B')\|_F
\le Lm^{-1/2}\|\mathbf B-\mathbf B'\|_F$
for all $\mathbf B,\mathbf B'\in\mathcal X$.
\end{assumption}

Let
$\bar{\mathbf B}^{(r)}=n^{-1}\sum_{i=1}^{n}\mathbf B_i^{(r)}$ and
$\delta_r^2=n^{-1}\sum_{i=1}^{n}m^{-1}\|\mathbf B_i^{(r)}-\bar{\mathbf B}^{(r)}\|_F^2$.
The residual $\Delta_\tau(\bar{\mathbf B}^{(r)})$ evaluates every local
target map at this same network-average support.
For the next lemmas, suppose that there exists a compact convex set
$\mathcal K\subset\mathbb R^d$ containing every initial barycenter atom and
every positive-mass local support point, and that the support domain in
\cref{assump:sinkhorn_topology_regular} has the product form
$\mathcal X=\mathcal K^m$. Assume $a_{\min}\triangleq\min_k a_k>0$ and remove
zero-mass local atoms, which does not change the represented measures. Let
$D_{\mathcal K}\triangleq
\sup_{\mathbf x,\mathbf y\in\mathcal K}\|\mathbf x-\mathbf y\|_2$.

\begin{mdframed}[style=MyFrame2]
\begin{lemma}[\textbf{Sinkhorn map stability on compact support domains}]
\label{lem:sinkhorn_map_stability}
Under the preceding sufficient conditions, all ITG iterates remain in
$\mathcal X$. Moreover, for every agent $i$, every fixed $\tau>0$, and all
$\mathbf B,\mathbf B'\in\mathcal X$,
\begin{equation}
    \label{eq:proof_sinkhorn_projection_lipschitz}
    m^{-1/2}
    \|\mathbf T_{i,\tau}(\mathbf B)
    -\mathbf T_{i,\tau}(\mathbf B')\|_F
    \le
    \frac{2D_{\mathcal K}^{2}}{a_{\min}\tau}
    m^{-1/2}\|\mathbf B-\mathbf B'\|_F.
\end{equation}
Consequently, $\mathbf Y_{i,\tau}$ is $L$-Lipschitz on $\mathcal X$ with
\begin{equation}
    \label{eq:app_sinkhorn_explicit_L}
    L
    =
    (1-\eta)
    +
    \eta\frac{2D_{\mathcal K}^{2}}{a_{\min}\tau}.
\end{equation}
\end{lemma}
\end{mdframed}

\begin{proof}
For every feasible coupling $\pi\in\Pi(\mathbf a,\mathbf q_i)$,
$\sum_{\ell=1}^{N_i}\pi_{k\ell}=a_k$, so
\begin{equation}
    \frac1{a_k}
    \sum_{\ell=1}^{N_i}
    \pi_{k\ell}\mathbf x_{i,\ell}
    \in\mathcal K
\end{equation}
because it is a convex combination of points in $\mathcal K$. In particular,
$\mathbf T_{i,\tau}(\mathbf B)\in\mathcal X$. Convexity of $\mathcal K$ gives
$\mathbf Y_{i,\tau}(\mathbf B)\in\mathcal X$ whenever
$\mathbf B\in\mathcal X$. Since $\mathbf W^S$ is nonnegative and row
stochastic, the gossip update is again row-wise a convex combination of points
in $\mathcal K$. Induction proves invariance.

Here the matrix norms are entrywise:
$\|\mathbf A\|_1=\sum_{k,\ell}|A_{k\ell}|$ and
$\|\mathbf A\|_\infty=\max_{k,\ell}|A_{k\ell}|$.
Let $\pi$ and $\pi'$ be the entropy-regularized optimal couplings associated
with finite cost matrices $\mathbf C$ and $\mathbf C'$. Positive active
marginals imply that both couplings are strictly positive. The two variational
inequalities give
\begin{equation}
    \label{eq:proof_entropic_variational_inequality}
    \tau
    \langle \log\pi-\log\pi',\pi-\pi'\rangle
    \le
    \langle \mathbf C'-\mathbf C,\pi-\pi'\rangle.
\end{equation}
Because both couplings have total mass one,
\begin{equation}
    \langle \log\pi-\log\pi',\pi-\pi'\rangle
    =
    \operatorname{KL}(\pi\|\pi')
    +
    \operatorname{KL}(\pi'\|\pi)
    \ge
    \|\pi-\pi'\|_1^2,
\end{equation}
where the last inequality applies Pinsker's inequality in both directions.
Thus,
\begin{equation}
    \label{eq:proof_entropic_plan_lipschitz}
    \|\pi-\pi'\|_1
    \le
    \frac1\tau\|\mathbf C-\mathbf C'\|_\infty.
\end{equation}

For
$[\mathbf C_i(\mathbf B)]_{k\ell}
=\|\mathbf b_k-\mathbf x_{i,\ell}\|_2^2$,
\begin{equation}
    \label{eq:proof_cost_lipschitz}
    \|\mathbf C_i(\mathbf B)-\mathbf C_i(\mathbf B')\|_\infty
    \le
    2D_{\mathcal K}\|\mathbf B-\mathbf B'\|_F.
\end{equation}
Let
$\Delta\pi
=\pi_{i,\tau}(\mathbf B)-\pi_{i,\tau}(\mathbf B')$.
The two plans have the same row marginals, so
$\sum_\ell\Delta\pi_{k\ell}=0$. For any $\mathbf x_0\in\mathcal K$,
\begin{equation}
    \mathbf T_{i,\tau}(\mathbf B)_k
    -
    \mathbf T_{i,\tau}(\mathbf B')_k
    =
    \frac1{a_k}
    \sum_{\ell=1}^{N_i}
    \Delta\pi_{k\ell}
    (\mathbf x_{i,\ell}-\mathbf x_0).
\end{equation}
Therefore,
\begin{equation}
    \label{eq:proof_projection_plan_bound}
    m^{-1/2}
    \|\mathbf T_{i,\tau}(\mathbf B)
    -\mathbf T_{i,\tau}(\mathbf B')\|_F
    \le
    \frac{D_{\mathcal K}}{a_{\min}\sqrt m}
    \|\Delta\pi\|_1.
\end{equation}
Combining
\cref{eq:proof_entropic_plan_lipschitz,eq:proof_cost_lipschitz,eq:proof_projection_plan_bound}
proves \cref{eq:proof_sinkhorn_projection_lipschitz}. The interpolation bound
and \cref{eq:app_sinkhorn_explicit_L} follow from the triangle inequality.
\end{proof}

\begin{mdframed}[style=MyFrame2]
\begin{lemma}[\textbf{Average dynamics of finite-step Sinkhorn-ITG}]
\label{lem:sinkhorn_itg_average_dynamics}
For the Sinkhorn variant, define
\[
    \mathbf Y_{i,\tau}(\mathbf B)
    \triangleq
    (1-\eta)\mathbf B+\eta\mathbf T_{i,\tau}(\mathbf B),
    \qquad
    \mathbf Y_\tau(\mathbf B)
    \triangleq
    \frac1n\sum_{i=1}^{n}\mathbf Y_{i,\tau}(\mathbf B).
\]
Let $\mathbf Y_{i,\tau}^{(r)}=\mathbf Y_{i,\tau}(\mathbf B_i^{(r)})$. Then the
averaged finite-gossip Sinkhorn-ITG iterate satisfies
\begin{equation}
    \bar{\mathbf B}^{(r+1)}
    =
    \mathbf Y_\tau(\bar{\mathbf B}^{(r)})
    +
    \mathbf e^{(r)},
\end{equation}
where $\delta_r^2=n^{-1}\sum_{i=1}^{n}m^{-1}\|\mathbf B_i^{(r)}-\bar{\mathbf B}^{(r)}\|_F^2$ and
\begin{equation}
    \mathbf e^{(r)}
    =
    \frac1n\sum_{i=1}^{n}
    \left[
    \mathbf Y_{i,\tau}(\mathbf B_i^{(r)})
    -
    \mathbf Y_{i,\tau}(\bar{\mathbf B}^{(r)})
    \right],
    \qquad
    m^{-1/2}\|\mathbf e^{(r)}\|_{F}\le L\delta_r .
\end{equation}
\end{lemma}
\end{mdframed}

\begin{proof}
The $S$-step Sinkhorn-ITG update is
\begin{equation}
    \mathbf B_i^{(r+1)}
    =\sum_{j=1}^n[\mathbf W^S]_{ij}\mathbf Y_{j,\tau}^{(r)},
    \qquad i\in[n].
\end{equation}
Since $\mathbf W^S$ is doubly stochastic, averaging over agents gives
\begin{equation}
    \bar{\mathbf B}^{(r+1)}
    =
    \frac1n\sum_{i=1}^{n}\mathbf Y_{i,\tau}^{(r)}.
\end{equation}
Adding and subtracting
$n^{-1}\sum_i\mathbf Y_{i,\tau}(\bar{\mathbf B}^{(r)})
=\mathbf Y_\tau(\bar{\mathbf B}^{(r)})$ gives
\begin{equation}
    \bar{\mathbf B}^{(r+1)}
    =
    \mathbf Y_\tau(\bar{\mathbf B}^{(r)})
    +
    \mathbf e^{(r)}.
\end{equation}
Using \cref{lem:sinkhorn_map_stability}, the triangle inequality, and
Cauchy--Schwarz,
\begin{align}
    m^{-1/2}\|\mathbf e^{(r)}\|_{F}
    &\le
    \frac1n\sum_{i=1}^{n}
    m^{-1/2}\|\mathbf Y_{i,\tau}(\mathbf B_i^{(r)})
    -
    \mathbf Y_{i,\tau}(\bar{\mathbf B}^{(r)})\|_{F} \notag\\
    &\le
    L
    \frac1n\sum_{i=1}^{n}
    m^{-1/2}\|\mathbf B_i^{(r)}-\bar{\mathbf B}^{(r)}\|_{F} \notag\\
    &\le
    L\delta_r .
\end{align}
\end{proof}

\begin{mdframed}[style=MyFrame2]
\begin{lemma}[\textbf{Consensus recursion of finite-step Sinkhorn-ITG}]
\label{lem:sinkhorn_itg_consensus_recursion}
Under the preceding compact-domain conditions, the consensus error satisfies
\begin{equation}
    \delta_{r+1}
    \le
    \rho^S\bigl((1-\eta)\delta_r+\eta D_{\mathcal K}\bigr).
\end{equation}
In particular, if $\delta_0=0$, then
\begin{equation}
    \delta_r
    \le
    \frac{\eta D_{\mathcal K}\rho^S}
    {1-(1-\eta)\rho^S},
    \qquad r\ge0.
\end{equation}
\end{lemma}
\end{mdframed}

\begin{proof}
Let $\mathbf J=n^{-1}\mathbf 1\mathbf 1^\top$ and define
\[
    \mathbf T_\tau^{(r)}
    \triangleq
    \frac1n\sum_{i=1}^{n}
    \mathbf T_{i,\tau}(\mathbf B_i^{(r)}).
\]
Since $\mathbf J\mathbf W^S=\mathbf J$, \cref{property:mixing_contraction} gives
\begin{align}
    \delta_{r+1}
    &\le
    \rho^S
    \left(
    \frac1n\sum_{i=1}^{n}
    m^{-1}
    \left\|
    \mathbf Y_{i,\tau}(\mathbf B_i^{(r)})
    -
    \frac1n\sum_{j=1}^{n}
    \mathbf Y_{j,\tau}(\mathbf B_j^{(r)})
    \right\|_F^2
    \right)^{1/2} \notag\\
    &\le
    \rho^S
    \left[
    (1-\eta)\delta_r
    +
    \eta
    \left(
    \frac1n\sum_{i=1}^{n}
    m^{-1}
    \left\|
    \mathbf T_{i,\tau}(\mathbf B_i^{(r)})
    -
    \mathbf T_\tau^{(r)}
    \right\|_F^2
    \right)^{1/2}
    \right].
\end{align}
By compact-domain invariance in \cref{lem:sinkhorn_map_stability}, every row of
$\mathbf T_{i,\tau}(\mathbf B_i^{(r)})$ and
$\mathbf T_\tau^{(r)}$ belongs to $\mathcal K$. Hence the last
root-mean-square term is at most $D_{\mathcal K}$, which proves
\[
    \delta_{r+1}
    \le
    \rho^S\bigl((1-\eta)\delta_r+\eta D_{\mathcal K}\bigr).
\]
With $\delta_0=0$, iterating this recursion yields
\[
    \delta_r
    \le
    \eta D_{\mathcal K}\rho^S
    \sum_{t=0}^{r-1}\bigl((1-\eta)\rho^S\bigr)^t
    \le
    \frac{\eta D_{\mathcal K}\rho^S}
    {1-(1-\eta)\rho^S}.
\]
Because $\eta\in(0,1]$ and $\rho<1$, the denominator is strictly positive
without any additional contraction assumption involving $L$.
\end{proof}

\clearpage
\subsection{Proof of \cref{thm:fc_exact_descent_rate}}
\label{app:proof_fc_exact}
\label{app:proof:fc_exact_descent_rate}

\begin{mdframed}[style=MyFrame1]
\thmFCExactDescentRate*
\end{mdframed}

\begin{proof}
Fix the current iterate $\mathbf B^{(r)}$ and let
$\pi_i^{(r)}\in\Pi(\mathbf a,\mathbf q_i)$ be the optimal transport plan
between the current candidate barycenter $(\mathbf B^{(r)},\mathbf a)$ and the
local measure $(\mathbf X_i,\mathbf q_i)$. For any candidate support matrix
$\mathbf Z=[\mathbf z_1,\ldots,\mathbf z_m]^\top\in\mathbb R^{m\times d}$, define
the frozen-coupling surrogate
\begin{equation}
    \mathcal Q^{(r)}(\mathbf Z)
    \triangleq
    \frac1n\sum_{i=1}^{n}
    \sum_{k=1}^{m}
    \sum_{\ell=1}^{N_i}
    [\pi_i^{(r)}]_{k\ell}
    \|\mathbf z_k-\mathbf x_{i,\ell}\|_2^2 .
\end{equation}
For any fixed $\mathbf Z$, the Wasserstein term is the minimum over all feasible
couplings. Therefore, evaluating the transport cost at the frozen feasible plan
$\pi_i^{(r)}$ gives an upper bound:
\begin{equation}
    F(\mathbf Z)
    \le
    \mathcal Q^{(r)}(\mathbf Z).
\end{equation}
At the current point $\mathbf B^{(r)}$, the frozen plan is optimal by
definition, so the bound is tight:
\begin{equation}
    F(\mathbf B^{(r)})
    =
    \mathcal Q^{(r)}(\mathbf B^{(r)}).
\end{equation}

We next expand the surrogate explicitly. Since
$\sum_{\ell=1}^{N_i}[\pi_i^{(r)}]_{k\ell}=a_k$, we have
\begin{align}
    \mathcal Q^{(r)}(\mathbf Z)
    &=
    \frac1n\sum_{i=1}^{n}
    \sum_{k=1}^{m}
    \sum_{\ell=1}^{N_i}
    [\pi_i^{(r)}]_{k\ell}
    \left(
    \|\mathbf z_k\|_2^2
    -2\langle \mathbf z_k,\mathbf x_{i,\ell}\rangle
    +\|\mathbf x_{i,\ell}\|_2^2
    \right) \notag\\
    &=
    \sum_{k=1}^{m}a_k\|\mathbf z_k\|_2^2
    -
    2\sum_{k=1}^{m}a_k
    \left\langle
    \mathbf z_k,
    \frac1n\sum_{i=1}^{n}
    \frac1{a_k}
    \sum_{\ell=1}^{N_i}
    [\pi_i^{(r)}]_{k\ell}\mathbf x_{i,\ell}
    \right\rangle \notag\\
    &\quad
    +
    \frac1n\sum_{i=1}^{n}
    \sum_{k=1}^{m}
    \sum_{\ell=1}^{N_i}
    [\pi_i^{(r)}]_{k\ell}
    \|\mathbf x_{i,\ell}\|_2^2 .
\end{align}
By the definition
\[
    \mathbf T_i^{(r)}
    =
    \operatorname{diag}(\mathbf a)^{-1}\pi_i^{(r)}\mathbf X_i,
    \qquad
    \mathbf T^{(r)}
    =
    \frac1n\sum_{i=1}^{n}\mathbf T_i^{(r)},
\]
the $k$-th row of $\mathbf T^{(r)}$ is
\[
    [\mathbf T^{(r)}]_k
    =
    \frac1n\sum_{i=1}^{n}
    \frac1{a_k}
    \sum_{\ell=1}^{N_i}
    [\pi_i^{(r)}]_{k\ell}\mathbf x_{i,\ell}.
\]
Completing the square gives the full identity
\begin{align}
    \mathcal Q^{(r)}(\mathbf Z)
    &=
    m^{-1}\|\mathbf Z-\mathbf T^{(r)}\|_{F}^{2} \notag\\
    &\quad
    +
    \frac1n\sum_{i=1}^{n}
    \sum_{k=1}^{m}
    \sum_{\ell=1}^{N_i}
    [\pi_i^{(r)}]_{k\ell}
    \|\mathbf x_{i,\ell}\|_2^2
    -
    m^{-1}\|\mathbf T^{(r)}\|_{F}^{2}.
\end{align}
Thus the minimizer of $\mathcal Q^{(r)}(\cdot)$ is
$\mathbf T^{(r)}$.

Let
\[
    \mathbf D^{(r)}
    =
    \mathbf T^{(r)}-\mathbf B^{(r)} .
\]
The fully-connected aggregation update is
\[
    \mathbf B^{(r+1)}
    =
    (1-\eta)\mathbf B^{(r)}
    +
    \eta\mathbf T^{(r)}
    =
    \mathbf B^{(r)}+\eta\mathbf D^{(r)}.
\]
Therefore,
\[
    \mathbf B^{(r+1)}-\mathbf T^{(r)}
    =
    -(1-\eta)\mathbf D^{(r)}.
\]
Using the full square-completion identity above, the additive term
\[
    \frac1n\sum_{i=1}^{n}
    \sum_{k=1}^{m}
    \sum_{\ell=1}^{N_i}
    [\pi_i^{(r)}]_{k\ell}
    \|\mathbf x_{i,\ell}\|_2^2
    -
    m^{-1}\|\mathbf T^{(r)}\|_{F}^{2}
\]
appears in both
$\mathcal Q^{(r)}(\mathbf B^{(r+1)})$ and
$\mathcal Q^{(r)}(\mathbf B^{(r)})$, and cancels in the
difference. Hence
\begin{align}
    &\mathcal Q^{(r)}(\mathbf B^{(r+1)})
    -
    \mathcal Q^{(r)}(\mathbf B^{(r)}) \notag\\
    &\quad =
    m^{-1}\|\mathbf B^{(r+1)}-\mathbf T^{(r)}\|_{F}^{2}
    -
    m^{-1}\|\mathbf B^{(r)}-\mathbf T^{(r)}\|_{F}^{2} \notag\\
    &\quad =
    (1-\eta)^2m^{-1}\|\mathbf D^{(r)}\|_{F}^{2}
    -
    m^{-1}\|\mathbf D^{(r)}\|_{F}^{2} \notag\\
    &\quad =
    -\eta(2-\eta)m^{-1}\|\mathbf D^{(r)}\|_{F}^{2}
    =
    -\gamma_\eta\Delta^{(r)}.
\end{align}
Combining majorization and tangency yields
\begin{equation}
    F(\mathbf B^{(r+1)})
    \le
    F(\mathbf B^{(r)})
    -
    \gamma_\eta\Delta^{(r)},
\end{equation}
which proves monotonicity.

Summing from $r=0$ to $R-1$ gives
\begin{equation}
    \gamma_\eta
    \sum_{r=0}^{R-1}
    \Delta^{(r)}
    \le
    F(\mathbf B^{(0)})-F(\mathbf B^{(R)})
    \le
    F(\mathbf B^{(0)})-F_m^{\inf}.
\end{equation}
Dividing by $R\gamma_\eta$ and using
\[
    \min_{0\le r<R}\Delta^{(r)}
    \le
    \frac1R\sum_{r=0}^{R-1}\Delta^{(r)}
\]
proves \cref{thm:fc_exact_descent_rate}.
\end{proof}

\clearpage
\subsection{Proof of \cref{thm:arbitrary_topology_exact_rate}}
\label{app:proof:arbitrary_topology_exact_rate}

\begin{mdframed}[style=MyFrame1]
\thmArbitraryTopologyExactRate*
\end{mdframed}

\begin{proof}
We first note that all exact-OT ITG iterates remain in $\mathcal K^m$. Indeed, for every feasible coupling,
$\sum_{\ell=1}^{N_i}\pi_{i,k\ell}^{(r)}=a_k$, and hence
\begin{equation}
    \mathbf t_{i,k}^{(r)}
    =
    \frac1{a_k}
    \sum_{\ell=1}^{N_i}
    \pi_{i,k\ell}^{(r)}\mathbf x_{i,\ell}
\end{equation}
is a convex combination of local support points in $\mathcal K$. Thus
$\mathbf T_i^{(r)}\in\mathcal K^m$. Convexity of $\mathcal K$ implies that the interpolation and gossip updates also remain in $\mathcal K^m$.

For a feasible plan $\pi\in\Pi(\mathbf a,\mathbf q_i)$, define
\begin{equation}
    \mathcal C_i(\mathbf Z,\pi)
    =
    \sum_{k=1}^{m}\sum_{\ell=1}^{N_i}
    \pi_{k\ell}\|\mathbf z_k-\mathbf x_{i,\ell}\|_2^2,
    \qquad
    f_i(\mathbf Z)=\min_{\pi\in\Pi(\mathbf a,\mathbf q_i)}\mathcal C_i(\mathbf Z,\pi).
\end{equation}
The selected exact local plans define the frozen surrogate
\begin{equation}
    \mathcal Q^{(r)}(\mathbf Z)
    =
    \frac1n\sum_{i=1}^{n}\mathcal C_i(\mathbf Z,\pi_i^{(r)}).
\end{equation}
For every $\mathbf Z$, $F(\mathbf Z)\le\mathcal Q^{(r)}(\mathbf Z)$. Since the plans have the common row marginal $\mathbf a=m^{-1}\mathbf1_m$, completing the square as in the proof of \cref{thm:fc_exact_descent_rate} gives
\begin{equation}
    \mathcal Q^{(r)}(\mathbf Z)
    =
    m^{-1}\|\mathbf Z-\mathbf T^{(r)}\|_F^2
    +c_r,
\end{equation}
where $c_r$ is independent of $\mathbf Z$.

Because $\mathbf W$ is doubly stochastic, gossip preserves the network average, and therefore
\begin{equation}
    \bar{\mathbf B}^{(r+1)}
    =
    \frac1n\sum_{i=1}^{n}\mathbf Y_i^{(r)}
    =
    (1-\eta)\bar{\mathbf B}^{(r)}
    +\eta\mathbf T^{(r)}.
\end{equation}
The quadratic identity consequently yields
\begin{equation}
    \mathcal Q^{(r)}(\bar{\mathbf B}^{(r+1)})
    -
    \mathcal Q^{(r)}(\bar{\mathbf B}^{(r)})
    =
    -\gamma_\eta\Delta^{(r)}.
\end{equation}

It remains to control the loss of tangency caused by evaluating locally optimal plans at the network average. For any $\mathbf B,\mathbf B'\in\mathcal K^m$ and any feasible $\pi$, the diameter bound gives
\begin{align}
    |\mathcal C_i(\mathbf B,\pi)-\mathcal C_i(\mathbf B',\pi)|
    &\le
    2D_{\mathcal K}
    \sum_{k=1}^{m}a_k\|\mathbf b_k-\mathbf b_k'\|_2 \\
    &\le
    2D_{\mathcal K}m^{-1/2}\|\mathbf B-\mathbf B'\|_F.
\end{align}
Taking the minimum over feasible plans shows that $f_i$ satisfies the same Lipschitz bound. Since $\pi_i^{(r)}$ is optimal at $\mathbf B_i^{(r)}$,
\begin{align}
    0
    &\le
    \mathcal C_i(\bar{\mathbf B}^{(r)},\pi_i^{(r)})
    -f_i(\bar{\mathbf B}^{(r)}) \\
    &\le
    4D_{\mathcal K}m^{-1/2}
    \|\mathbf B_i^{(r)}-\bar{\mathbf B}^{(r)}\|_F.
\end{align}
Averaging over agents and applying Cauchy--Schwarz gives
\begin{equation}
    0
    \le
    \mathcal Q^{(r)}(\bar{\mathbf B}^{(r)})
    -F(\bar{\mathbf B}^{(r)})
    \le
    4D_{\mathcal K}\delta_r.
\end{equation}
Combining majorization, the quadratic surrogate decrease, and this tangency-gap bound proves
\begin{equation}
    F(\bar{\mathbf B}^{(r+1)})
    \le
    F(\bar{\mathbf B}^{(r)})
    -\gamma_\eta\Delta^{(r)}
    +4D_{\mathcal K}\delta_r.
\end{equation}

We next bound the consensus error. Let
$\mathbf T^{(r)}=n^{-1}\sum_i\mathbf T_i^{(r)}$. By the gossip contraction and Minkowski's inequality,
\begin{align}
    \delta_{r+1}
    &\le
    \rho^S
    \left(
    \frac1n\sum_{i=1}^{n}
    m^{-1}\|\mathbf Y_i^{(r)}-n^{-1}\textstyle\sum_j\mathbf Y_j^{(r)}\|_F^2
    \right)^{1/2} \\
    &\le
    \rho^S\left(
    (1-\eta)\delta_r
    +
    \eta
    \left(
    \frac1n\sum_{i=1}^{n}
    m^{-1}\|\mathbf T_i^{(r)}-\mathbf T^{(r)}\|_F^2
    \right)^{1/2}
    \right).
\end{align}
Every row of both $\mathbf T_i^{(r)}$ and $\mathbf T^{(r)}$ belongs to $\mathcal K$, so the last root-mean-square term is at most $D_{\mathcal K}$. Hence
\begin{equation}
    \delta_{r+1}
    \le
    \rho^S\big((1-\eta)\delta_r+\eta D_{\mathcal K}\big).
\end{equation}
With $\delta_0=0$, solving this scalar recursion gives
\begin{equation}
    \delta_r
    \le
    \eta D_{\mathcal K}\rho^S
    \sum_{t=0}^{r-1}\big((1-\eta)\rho^S\big)^t
    \le
    \frac{\eta D_{\mathcal K}\rho^S}
    {1-(1-\eta)\rho^S}.
\end{equation}
Finally, summing the inexact descent inequality from $r=0$ to $R-1$, using
$F(\bar{\mathbf B}^{(R)})\ge F_m^{\inf}$, and substituting the uniform consensus bound gives
\begin{equation}
    \min_{0\le r<R}\Delta^{(r)}
    \le
    \frac{F(\bar{\mathbf B}^{(0)})-F_m^{\inf}}
    {R\gamma_\eta}
    +
    \frac{4\eta D_{\mathcal K}^{2}\rho^S}
    {\gamma_\eta\big(1-(1-\eta)\rho^S\big)}.
\end{equation}
This proves \cref{thm:arbitrary_topology_exact_rate}.
\end{proof}

The following result strengthens the fixed-depth analysis for the exact
$\mathbb W_2^2$ update. We retain the local supports $\mathbf B_i^{(r)}$
and their network average $\bar{\mathbf B}^{(r)}$, and allow the agents
to start from different supports.

\begin{mdframed}[style=MyFrame2]
\begin{theorem}[\textbf{Eventual linear convergence under fixed gossip depth}]
\label{thm:fixed_depth_eventual_linear}
\label{app:proof:fixed_depth_eventual_linear}
Consider the exact $\mathbb W_2^2$ update with the prescribed masses
$\mathbf a=m^{-1}\mathbf1_m$. Suppose that
\cref{assump:exact_compact_support,def:communication_matrix} hold,
$\eta_r\equiv\eta\in(0,1]$, and $S_r\equiv S\ge1$.
Assume $\mathbf W^S\succeq0$ and that every local OT solve returns
an exact optimal vertex of $\Pi(\mathbf a,\mathbf q_i)$.
The initial supports $\mathbf B_i^{(0)}\in\mathcal K^m$ may differ
across agents.

Then every local sequence converges to a limit $\mathbf B_i^\infty$.
Write $\bar{\mathbf B}^\infty=n^{-1}\sum_{i=1}^n\mathbf B_i^\infty$.
For $0<\eta<1$, there exists a finite integer $r_0\ge1$ such that,
for every integer $r\ge r_0$,
\begin{equation}
\label{eq:fixed_depth_eventual_linear}
\left(\sum_{i=1}^n
 \|\mathbf B_i^{(r)}-\mathbf B_i^\infty\|_F^2\right)^{1/2}
\le (1-\eta)^{r-r_0}
\left(\sum_{i=1}^n
 \|\mathbf B_i^{(r_0)}-\mathbf B_i^\infty\|_F^2\right)^{1/2}.
\end{equation}
Moreover, the WB objective at the network-average support satisfies
\begin{equation}
\label{eq:fixed_depth_objective_linear}
\left|F(\bar{\mathbf B}^{(r)})-F(\bar{\mathbf B}^\infty)\right|
\le C(1-\eta)^{r-r_0},
\qquad
C=\frac{2D_{\mathcal K}}{\sqrt m}
\|\bar{\mathbf B}^{(r_0)}-\bar{\mathbf B}^\infty\|_F.
\end{equation}
Here, $C$ is independent of $r$, and $r_0$ marks the start of the
final linear-convergence regime. When $\eta=1$, all local supports
and the objective value are constant after finitely many rounds.
No uniqueness or general-position assumption on the local OT
solutions is required.
\end{theorem}
\end{mdframed}

\begin{proof}
Write $\mathbf A=\mathbf W^S$. Using the original local-support
notation, the update is
\begin{equation}
\label{eq:proof_fixed_depth_stack}
\mathbf B_i^{(r+1)}
=\sum_{j=1}^n[\mathbf A]_{ij}
\bigl[(1-\eta)\mathbf B_j^{(r)}+\eta\mathbf T_j^{(r)}\bigr].
\end{equation}
The matrix $\mathbf A$ is symmetric, positive semidefinite, and
stochastic, with eigenvalues in $[0,1]$. Let $\mathbf A^\dagger$
be its Moore--Penrose pseudoinverse. For every support-coordinate
entry, its vector of values across agents lies in
$\operatorname{range}(\mathbf A)$ after the first update, regardless
of the initialization. Every target belongs to $\mathcal K^m$;
interpolation and gossip are convex combinations, so all local
iterates remain in $\mathcal K^m$.

For $r\ge1$, define the auxiliary energy along the iterates by
\begin{equation}
\label{eq:proof_fixed_depth_energy}
\begin{aligned}
\mathcal L^{(r)}
&=\frac1n\sum_{i=1}^n f_i(\mathbf B_i^{(r)})\\
&\quad+\frac{1}{nm\eta}\sum_{i,j=1}^n
 [\mathbf A^\dagger-\mathbf I_n]_{ij}
 \langle\mathbf B_i^{(r)},\mathbf B_j^{(r)}\rangle_F,
\end{aligned}
\end{equation}
where $f_i(\mathbf B)=\min_{\pi\in\Pi(\mathbf a,\mathbf q_i)}
\mathcal C_i(\mathbf B,\pi)$ is the local exact-OT cost defined above.
On $\operatorname{range}(\mathbf A)$, every eigenvalue of
$\mathbf A^\dagger$ is at least one. Applying this fact to each
support-coordinate entry shows that the penalty in
\cref{eq:proof_fixed_depth_energy} is nonnegative. Hence
$\mathcal L^{(r)}\ge0$ for every $r\ge1$.

Set $\mathbf D_i^{(r)}=\mathbf B_i^{(r+1)}-\mathbf B_i^{(r)}$.
Freezing the exact plan $\pi_i^{(r)}$ gives
\[
\mathcal C_i(\mathbf Z,\pi_i^{(r)})
=\frac1m\|\mathbf Z\|_F^2
 -\frac2m\langle\mathbf Z,\mathbf T_i^{(r)}\rangle_F+c_i,
\]
where $c_i$ is independent of $\mathbf Z$. Exact optimality at
$\mathbf B_i^{(r)}$ and feasibility at $\mathbf B_i^{(r+1)}$ imply
\[
f_i(\mathbf B_i^{(r+1)})-f_i(\mathbf B_i^{(r)})
\le\frac2m\langle\mathbf B_i^{(r)}-\mathbf T_i^{(r)},
                         \mathbf D_i^{(r)}\rangle_F
   +\frac1m\|\mathbf D_i^{(r)}\|_F^2.
\]
The increments also lie in $\operatorname{range}(\mathbf A)$,
coordinatewise across agents. Multiplying the update by
$\mathbf A^\dagger$ and pairing it with these increments gives
\begin{align*}
&\sum_i\left\langle
\mathbf B_i^{(r)}-\mathbf T_i^{(r)}
+\frac1\eta\sum_j[\mathbf A^\dagger-\mathbf I_n]_{ij}
                  \mathbf B_j^{(r)},\,
\mathbf D_i^{(r)}\right\rangle_F\\
&\qquad=-\frac1\eta\sum_{i,j}
[\mathbf A^\dagger]_{ij}
\langle\mathbf D_i^{(r)},\mathbf D_j^{(r)}\rangle_F.
\end{align*}
For singular $\mathbf A$, this identity uses that
$\mathbf A^\dagger\mathbf A$ is the orthogonal projection onto
$\operatorname{range}(\mathbf A)$: components orthogonal to this
range have zero inner product with the increments.
Expanding the quadratic penalty and combining the preceding
identities yields
\begin{align}
\label{eq:proof_fixed_depth_descent}
\mathcal L^{(r+1)}-\mathcal L^{(r)}
&\le-\frac{1}{nm\eta}\left[
\sum_{i,j}[\mathbf A^\dagger]_{ij}
\langle\mathbf D_i^{(r)},\mathbf D_j^{(r)}\rangle_F
+(1-\eta)\sum_i\|\mathbf D_i^{(r)}\|_F^2\right]\notag\\
&\le-\frac{2-\eta}{nm\eta}\sum_i\|\mathbf D_i^{(r)}\|_F^2.
\end{align}
The last step again uses $\mathbf A^\dagger\succeq\mathbf I_n$
on its range. Summing and using $\mathcal L^{(r)}\ge0$ gives
\[
\sum_{r=1}^{\infty}\sum_{i=1}^n\|\mathbf D_i^{(r)}\|_F^2<\infty,
\qquad \mathbf D_i^{(r)}\longrightarrow\mathbf0
\quad\text{for every }i.
\]

Each transport polytope has finitely many vertices. Thus every
$\mathbf T_i^{(r)}$, and hence every mixed target
\[
\mathbf Z_i^{(r)}=\sum_{j=1}^n[\mathbf A]_{ij}\mathbf T_j^{(r)},
\]
takes values in a finite set. Subtracting consecutive updates gives
\begin{equation}
\label{eq:proof_fixed_depth_target_identification}
\eta(\mathbf Z_i^{(r+1)}-\mathbf Z_i^{(r)})
=\mathbf D_i^{(r+1)}
 -(1-\eta)\sum_j[\mathbf A]_{ij}\mathbf D_j^{(r)}
\longrightarrow\mathbf0.
\end{equation}
A sequence in a finite set whose successive differences tend to
zero is eventually constant. Since there are finitely many agents,
there exist a common finite $r_0\ge1$ and matrices $\mathbf Z_i^\star$
such that $\mathbf Z_i^{(r)}=\mathbf Z_i^\star$ for all $i$ and
$r\ge r_0$. This identifies the mixed targets; individual OT plans
need not stabilize.

From round $r_0$ onward, the update becomes the fixed affine map
\[
\mathbf B_i^{(r+1)}
=(1-\eta)\sum_j[\mathbf A]_{ij}\mathbf B_j^{(r)}
 +\eta\mathbf Z_i^\star.
\]
Because $\|\mathbf A\|_2\le1$, this map is a contraction with factor
$1-\eta$ in the norm $\bigl(\sum_i\|\mathbf B_i\|_F^2\bigr)^{1/2}$.
It therefore has a unique fixed collection $\{\mathbf B_i^\infty\}$,
and all local sequences converge to it. Subtracting the fixed-point
identities gives
\[
\mathbf B_i^{(r+1)}-\mathbf B_i^\infty
=(1-\eta)\sum_j[\mathbf A]_{ij}
 (\mathbf B_j^{(r)}-\mathbf B_j^\infty).
\]
Applying $\|\mathbf A\|_2\le1$ coordinatewise and iterating proves
\cref{eq:fixed_depth_eventual_linear} for $0<\eta<1$.

For $0<\eta<1$, average the last identity over agents to bound
the original objective. Double stochasticity gives
\begin{equation}
\label{eq:fixed_depth_mean_linear}
\bar{\mathbf B}^{(r)}-\bar{\mathbf B}^\infty
=(1-\eta)^{r-r_0}
 (\bar{\mathbf B}^{(r_0)}-\bar{\mathbf B}^\infty),
\qquad r\ge r_0.
\end{equation}
For any $\mathbf B,\mathbf B'\in\mathcal K^m$ and any feasible plan
$\pi$, the diameter estimate used in the proof of
\cref{thm:arbitrary_topology_exact_rate} gives
\[
|\mathcal C_i(\mathbf B,\pi)-\mathcal C_i(\mathbf B',\pi)|
\le\frac{2D_{\mathcal K}}m\sum_k\|\mathbf b_k-\mathbf b'_k\|_2
\le\frac{2D_{\mathcal K}}{\sqrt m}\|\mathbf B-\mathbf B'\|_F.
\]
Taking minima over feasible plans in both directions and averaging
over agents yields
\[
|F(\mathbf B)-F(\mathbf B')|
\le\frac{2D_{\mathcal K}}{\sqrt m}\|\mathbf B-\mathbf B'\|_F.
\]
The iterates and their limits belong to $\mathcal K^m$. Combining
this bound with \cref{eq:fixed_depth_mean_linear} proves
\cref{eq:fixed_depth_objective_linear} for $0<\eta<1$.
For $\eta=1$, every support equals $\mathbf Z_i^\star$ at round
$r_0+1$ and remains there; the objective also stabilizes.
\end{proof}

\noindent\textbf{Scope.}
For symmetric $\mathbf W$, any even gossip depth $S$ satisfies
$\mathbf W^S\succeq0$. The proof establishes a finite $r_0$ but
not an explicit upper bound on it. It identifies the mixed OT targets,
not necessarily the individual OT plans. The objective converges to
$F(\bar{\mathbf B}^\infty)$; the result does not by itself imply
consensus, monotonicity of $F$, or stationarity of the network average.

\clearpage
\subsection{Proof of \cref{cor:increasing_gossip_clarke_stationarity}}
\label{app:proof:increasing_gossip_clarke_stationarity}

\begin{mdframed}[style=MyFrame2]
\corIncreasingGossipClarkeStationarity*
\end{mdframed}

\begin{proof}
All iterates remain in $\mathcal K^m$ by the invariance argument in the proof of \cref{thm:arbitrary_topology_exact_rate}. At round $r$, gossip contraction with depth $S_r$ gives
\begin{equation}
\label{eq:proof_variable_gossip_consensus}
\delta_{r+1}
\le
\rho^{S_r}
\left(
\frac1n\sum_{i=1}^{n}m^{-1}
\left\|\mathbf Y_i^{(r)}-\frac1n\sum_j\mathbf Y_j^{(r)}\right\|_F^2
\right)^{1/2}
\le D_{\mathcal K}\rho^{S_r},
\end{equation}
because every row of every $\mathbf Y_i^{(r)}$ and their average lies in $\mathcal K$. Hence $\sum_r\delta_r<\infty$ and $\delta_r\to0$. The condition is met by $S_r=\lceil c\log(r+2)\rceil$ with $c>1/\log(1/\rho)$ when $0<\rho<1$; the graph-independent choice $S_r=\lceil\log^2(r+2)\rceil$ also suffices for every fixed $\rho<1$.

The average-preservation and tangency-gap arguments for fixed depth do not depend on $S$, so
\begin{equation}
\label{eq:proof_variable_gossip_descent}
F(\bar{\mathbf B}^{(r+1)})
\le
F(\bar{\mathbf B}^{(r)})
-\gamma_\eta\Delta^{(r)}
+4D_{\mathcal K}\delta_r.
\end{equation}
Let $e_r=4D_{\mathcal K}\delta_r$ and
$V_r=F(\bar{\mathbf B}^{(r)})+\sum_{t=r}^{\infty}e_t$.
Then $V_{r+1}\le V_r-\gamma_\eta\Delta^{(r)}$. Since $F$ is bounded below, $V_r$ converges and $\sum_r\Delta^{(r)}<\infty$. The tail $\sum_{t=r}^{\infty}e_t$ vanishes, so $F(\bar{\mathbf B}^{(r)})$ converges and $\Delta^{(r)}\to0$. Summing \cref{eq:proof_variable_gossip_descent}, using \cref{eq:proof_variable_gossip_consensus}, and dividing by $R\gamma_\eta$ yields \cref{eq:increasing_gossip_best_update}.

Let $\bar{\mathbf B}^{(r_j)}\to\mathbf B^\star$. Since
$m^{-1/2}\|\mathbf B_i^{(r)}-\bar{\mathbf B}^{(r)}\|_F\le\sqrt n\,\delta_r$, every local support satisfies $\mathbf B_i^{(r_j)}\to\mathbf B^\star$. Each transport polytope is compact, so after passing to a common further subsequence, $\pi_i^{(r_j)}\to\pi_i^\star$ for every $i$. For every feasible $\pi$,
\[
\mathcal C_i(\mathbf B_i^{(r_j)},\pi_i^{(r_j)})
\le
\mathcal C_i(\mathbf B_i^{(r_j)},\pi).
\]
Taking limits shows that $\pi_i^\star$ is optimal at $\mathbf B^\star$. Moreover, $\Delta^{(r_j)}\to0$ implies
\[
\mathbf B^\star
=
\frac1n\sum_{i=1}^{n}
\operatorname{diag}(\mathbf a)^{-1}\pi_i^\star\mathbf X_i.
\]
Thus exact plans selected at the common support $\mathbf B^\star$ induce the target $\mathbf B^\star$. By \cref{prop:exact_clarke_interpretation},
$0\in\partial^C F(\mathbf B^\star)$. Since $\delta_r\to0$, the average and every local sequence have the same accumulation points. This proves stationarity of all accumulation points; it neither requires nor implies convergence of the full sequence.
\end{proof}

\begin{corollary}[\textbf{Additional conclusion under locally unique OT plans}]
\label{cor:unique_plan_refinement}
Under \cref{cor:increasing_gossip_clarke_stationarity}, let
$\bar{\mathbf B}^{(r_j)}\to\mathbf B^\star$ and suppose every local transport problem has a unique optimal plan at $\mathbf B^\star$. Then, for all sufficiently large $j$, the plans selected at $\mathbf B_i^{(r_j)}$ are also optimal at $\bar{\mathbf B}^{(r_j)}$, and
\[
\operatorname{dist}^2\!\left(0,\partial^C F(\bar{\mathbf B}^{(r_j)})\right)
\le \frac4m\Delta^{(r_j)}\longrightarrow0.
\]
\end{corollary}

\begin{proof}
The transport polytope has finitely many vertices. Uniqueness at $\mathbf B^\star$ gives a positive cost gap between the optimal vertex and every other vertex, so continuity preserves that unique plan in a neighborhood of $\mathbf B^\star$. Both $\mathbf B_i^{(r_j)}$ and $\bar{\mathbf B}^{(r_j)}$ eventually lie in the neighborhood. The claim follows from \cref{prop:exact_clarke_interpretation} and the definition of $\Delta^{(r_j)}$.
\end{proof}

\clearpage
\label{app:proof_topology_theorem}
\label{app:proof:arbitrary_topology_sinkhorn_rate}

\begin{mdframed}[style=MyFrame1]
\begin{corollary}[\textbf{Entropy-Regularized Counterpart}]
\label{cor:arbitrary_topology_sinkhorn_rate}
Under \cref{assump:sinkhorn_topology_regular}, suppose the support domain is $\mathcal X=\mathcal K^m$ for a compact convex $\mathcal K$ containing every initial atom and every positive-mass local support point. Assume common initialization and $\mathbf B_i^{(r)},\bar{\mathbf B}^{(r)}\in\mathcal X$. Let $C_\eta=1+2(1-\eta)^2/\gamma_\eta$. Then, for every $R\ge1$,
\begin{equation}
\label{eq:arbitrary_topology_entropic_stationarity}
\begin{aligned}
\min_{0\le r<R}\Delta_\tau(\bar{\mathbf B}^{(r)})
&\le
\frac{2\{F_\tau(\bar{\mathbf B}^{(0)})-F_{\tau,m}^{\inf}\}}{R\gamma_\eta}
+
\frac{2C_\eta L^2}{\gamma_\eta}
\left(\frac{\eta D_{\mathcal K}\rho^S}{1-(1-\eta)\rho^S}\right)^2\\
&=\mathcal O(1/R)+\mathcal O(\rho^{2S}).
\end{aligned}
\end{equation}
\end{corollary}
\end{mdframed}

\begin{proof}
By \cref{lem:sinkhorn_itg_average_dynamics} and the definition of the
average target map $\mathbf T_\tau$, we have
\begin{equation}
    \bar{\mathbf B}^{(r+1)}
    =
    \mathbf Y_\tau(\bar{\mathbf B}^{(r)})
    +
    \mathbf e^{(r)}
    =
    \bar{\mathbf B}^{(r)}
    +
    \eta\left[
    \mathbf T_\tau(\bar{\mathbf B}^{(r)})
    -
    \bar{\mathbf B}^{(r)}
    \right]
    +
    \mathbf e^{(r)}.
\end{equation}
Define
\[
    \mathbf D_{\tau}^{(r)}
    =
    \mathbf T_\tau(\bar{\mathbf B}^{(r)})
    -
    \bar{\mathbf B}^{(r)}.
\]
Then $\Delta_\tau(\bar{\mathbf B}^{(r)})=m^{-1}\|\mathbf D_\tau^{(r)}\|_F^2$, and
\[
    \bar{\mathbf B}^{(r+1)}
    =
    \bar{\mathbf B}^{(r)}
    +
    \eta\mathbf D_{\tau}^{(r)}
    +
    \mathbf e^{(r)}.
\]

Using the exact plans $\pi_{i,\tau}(\bar{\mathbf B}^{(r)})$ evaluated at
the common support $\bar{\mathbf B}^{(r)}$, the regularized surrogate is
\begin{align}
    \mathcal Q_\tau(\mathbf Z\mid\bar{\mathbf B}^{(r)})
    &\triangleq
    \frac1n\sum_{i=1}^{n}
    \sum_{k=1}^{m}
    \sum_{\ell=1}^{N_i}
    [\pi_{i,\tau}(\bar{\mathbf B}^{(r)})]_{k\ell}
    \|\mathbf z_k-\mathbf x_{i,\ell}\|_2^2 \notag\\
    &\quad
    +
    \frac{\tau}{n}\sum_{i=1}^{n}
    \sum_{k=1}^{m}
    \sum_{\ell=1}^{N_i}
    [\pi_{i,\tau}(\bar{\mathbf B}^{(r)})]_{k\ell}
    \log [\pi_{i,\tau}(\bar{\mathbf B}^{(r)})]_{k\ell}.
\end{align}
Completing the square gives the full identity
\begin{align}
    \mathcal Q_\tau(\mathbf Z\mid\bar{\mathbf B}^{(r)})
    &=
    m^{-1}\|\mathbf Z-\mathbf T_\tau(\bar{\mathbf B}^{(r)})\|_{F}^{2} \notag\\
    &\quad
    +
    \frac1n\sum_{i=1}^{n}
    \sum_{k=1}^{m}
    \sum_{\ell=1}^{N_i}
    [\pi_{i,\tau}(\bar{\mathbf B}^{(r)})]_{k\ell}
    \|\mathbf x_{i,\ell}\|_2^2
    -
    m^{-1}\|\mathbf T_\tau(\bar{\mathbf B}^{(r)})\|_{F}^{2} \notag\\
    &\quad
    +
    \frac{\tau}{n}\sum_{i=1}^{n}
    \sum_{k=1}^{m}
    \sum_{\ell=1}^{N_i}
    [\pi_{i,\tau}(\bar{\mathbf B}^{(r)})]_{k\ell}
    \log [\pi_{i,\tau}(\bar{\mathbf B}^{(r)})]_{k\ell}.
\end{align}
When comparing
$\mathcal Q_\tau(\bar{\mathbf B}^{(r+1)}\mid\bar{\mathbf B}^{(r)})$
and
$\mathcal Q_\tau(\bar{\mathbf B}^{(r)}\mid\bar{\mathbf B}^{(r)})$,
the last three displayed terms are identical and cancel. Hence the difference
is determined by the two squared residual terms. Since
\[
    \bar{\mathbf B}^{(r+1)}
    -
    \mathbf T_\tau(\bar{\mathbf B}^{(r)})
    =
    -(1-\eta)\mathbf D_\tau^{(r)}+\mathbf e^{(r)},
\]
we obtain
\begin{align}
    &\mathcal Q_\tau(\bar{\mathbf B}^{(r+1)}
    \mid \bar{\mathbf B}^{(r)})
    -
    \mathcal Q_\tau(\bar{\mathbf B}^{(r)}
    \mid \bar{\mathbf B}^{(r)}) \notag\\
    &\quad =
    -\gamma_\eta
    m^{-1}\|\mathbf D_{\tau}^{(r)}\|_{F}^{2}
    -
    2(1-\eta)
    \langle
    \mathbf D_{\tau}^{(r)},\mathbf e^{(r)}
    \rangle_m
    +
    m^{-1}\|\mathbf e^{(r)}\|_{F}^{2}.
\end{align}
By \cref{lem:weighted_cauchy_schwarz,lem:young_inequality}, with
$\theta=\gamma_\eta/2$,
\begin{equation}
    2(1-\eta)
    \left|
    \langle
    \mathbf D_{\tau}^{(r)},\mathbf e^{(r)}
    \rangle_m
    \right|
    \le
    \frac{\gamma_\eta}{2}
    m^{-1}\|\mathbf D_{\tau}^{(r)}\|_{F}^{2}
    +
    \frac{2(1-\eta)^2}{\gamma_\eta}
    m^{-1}\|\mathbf e^{(r)}\|_{F}^{2}.
\end{equation}
Therefore,
\begin{equation}
    F_\tau(\bar{\mathbf B}^{(r+1)})
    \le
    F_\tau(\bar{\mathbf B}^{(r)})
    -
    \frac{\gamma_\eta}{2}
    \Delta_\tau(\bar{\mathbf B}^{(r)})
    +
    C_\eta
    m^{-1}\|\mathbf e^{(r)}\|_{F}^{2}.
\end{equation}
Using $m^{-1/2}\|\mathbf e^{(r)}\|_{F}\le L\delta_r$ gives
\begin{equation}
    F_\tau(\bar{\mathbf B}^{(r+1)})
    \le
    F_\tau(\bar{\mathbf B}^{(r)})
    -
    \frac{\gamma_\eta}{2}
    \Delta_\tau(\bar{\mathbf B}^{(r)})
    +
    C_\eta L^2\delta_r^2 .
\end{equation}

Summing this inequality from $r=0$ to $R-1$ gives
\begin{equation}
    \frac{\gamma_\eta}{2}
    \sum_{r=0}^{R-1}
    \Delta_\tau(\bar{\mathbf B}^{(r)})
    \le
    F_\tau(\bar{\mathbf B}^{(0)})
    -
    F_\tau(\bar{\mathbf B}^{(R)})
    +
    C_\eta L^2
    \sum_{r=0}^{R-1}\delta_r^2 .
\end{equation}
Since $F_\tau(\bar{\mathbf B}^{(R)})\ge F_{\tau,m}^{\inf}$, dividing by $R\gamma_\eta/2$ and using the minimum-average relation gives
\begin{equation}
\min_{0\le r<R}\Delta_\tau(\bar{\mathbf B}^{(r)})
\le
\frac{2\{F_\tau(\bar{\mathbf B}^{(0)})-F_{\tau,m}^{\inf}\}}
{R\gamma_\eta}
+
\frac{2C_\eta L^2}{R\gamma_\eta}
\sum_{r=0}^{R-1}\delta_r^2.
\end{equation}

By \cref{lem:sinkhorn_itg_consensus_recursion} and the common
initialization $\delta_0=0$,
\begin{equation}
    \delta_r
    \le
    \frac{\eta D_{\mathcal K}\rho^S}
    {1-(1-\eta)\rho^S},
    \qquad r\ge0.
\end{equation}
Substituting this uniform bound into the preceding best-iterate inequality
gives
\begin{equation}
\min_{0\le r<R}\Delta_\tau(\bar{\mathbf B}^{(r)})
\le
\frac{2\{F_\tau(\bar{\mathbf B}^{(0)})-F_{\tau,m}^{\inf}\}}
{R\gamma_\eta}
+
\frac{2C_\eta L^2}{\gamma_\eta}
\left(
\frac{\eta D_{\mathcal K}\rho^S}
{1-(1-\eta)\rho^S}
\right)^2,
\end{equation}
which proves \cref{cor:arbitrary_topology_sinkhorn_rate}. Since the
consensus recursion is closed by compactness rather than by the Lipschitz
constant $L$, no condition of the form $\rho^S L<1$ is needed.
\end{proof}

\subsection{Proofs for \cref{app:generalized_wp_solver}}
\label{app:proof:wp}

\subsubsection{Proof of \cref{prop:app_wp_equivalence}}
\label{app:proof:wp_equivalence}

\begin{mdframed}[style=MyFrame2]
\propWpInterpolatedUpdate*
\end{mdframed}

\begin{proof}
Fix $k$ and reparameterize
$\mathbf z=(1-\eta_r)\mathbf b_k^{(r)}+\eta_r\mathbf t$.
Because $\eta_r>0$, this is a bijection on $\mathbb R^d$. Using
\cref{eq:app_wp_conditional_interpolation}, the objective in
\cref{eq:app_wp_interpolated_target} becomes
\begin{align}
    &\frac1{na_k}
    \sum_{i=1}^{n}\sum_{\ell=1}^{N_i}
    \pi_{i,k\ell}^{(r)}
    \left\|
    (1-\eta_r)\mathbf b_k^{(r)}+\eta_r\mathbf t
    -
    \bigl[(1-\eta_r)\mathbf b_k^{(r)}
    +\eta_r\mathbf x_{i,\ell}\bigr]
    \right\|_2^p
    \notag\\
    &\qquad=
    \eta_r^p
    \frac1{na_k}
    \sum_{i=1}^{n}\sum_{\ell=1}^{N_i}
    \pi_{i,k\ell}^{(r)}
    \|\mathbf t-\mathbf x_{i,\ell}\|_2^p.
\end{align}
The positive factor $\eta_r^p$ does not alter the argmin set, proving
\cref{eq:app_wp_argmin_equivalence} and \cref{eq:app_wp_relaxed_mm}.
\end{proof}

\subsubsection{Proof of \cref{thm:app_wp_descent}}
\label{app:proof:wp_descent}

\begin{mdframed}[style=MyFrame1]
\thmWpSurrogateGap*
\end{mdframed}

\begin{proof}
The map $\mathbf Z\mapsto \mathcal Q_p^{(r)}(\mathbf Z)$ is convex because
$\|\cdot\|_2^p$ is convex for $p\geq1$. Therefore,
\begin{align}
    \mathcal Q_p^{(r)}(\mathbf B^{(r+1)})
    &\leq
    (1-\eta)
    \mathcal Q_p^{(r)}(\mathbf B^{(r)})
    +
    \eta
    \mathcal Q_p^{(r)}(\mathbf T_p^{(r)})
    \notag\\
    &=
    \mathcal Q_p^{(r)}(\mathbf B^{(r)})
    -
    \eta\Delta_p^{(r)}.
\end{align}
Combining this inequality with the majorization and tangency relations in
\cref{eq:app_wp_majorization_tangency} proves
\cref{eq:app_wp_descent}. Summing over $r=0,\ldots,R-1$, lower bounding the
last objective by $F_{p,m}^{\inf}$, and using the minimum-average relation gives
\cref{eq:app_wp_rate}.
\end{proof}

\subsubsection{Proof of \cref{cor:app_wp_inexact}}
\label{app:proof:wp_inexact}

\begin{mdframed}[style=MyFrame2]
\corWpInexactInner*
\end{mdframed}

\begin{proof}
The homogeneity calculation in \cref{app:proof:wp_equivalence} gives the
equivalence between
\cref{eq:app_wp_inner_accuracy,eq:app_wp_interpolated_accuracy}. By definition,
$\widehat{\mathbf B}^{(r+1)}=(1-\eta)\mathbf B^{(r)}+
\eta\widehat{\mathbf T}_p^{(r)}$. Convexity and
\cref{eq:app_wp_inner_accuracy} give
\begin{align}
    \mathcal Q_p^{(r)}(\widehat{\mathbf B}^{(r+1)})
    &\leq
    (1-\eta)\mathcal Q_p^{(r)}(\mathbf B^{(r)})
    +
    \eta \mathcal Q_p^{(r)}(\widehat{\mathbf T}_p^{(r)})
    \notag\\
    &\leq
    \mathcal Q_p^{(r)}(\mathbf B^{(r)})
    -
    \eta\Delta_p^{(r)}
    +
    \eta\varepsilon_r.
\end{align}
Majorization and tangency yield \cref{eq:app_wp_inexact_descent}.
Since $\mathbf B^{(r+1)}=\widehat{\mathbf B}^{(r+1)}$, summation telescopes
along the outer iterates and yields \cref{eq:app_wp_inexact_rate}.
\end{proof}


\subsubsection{Proof of \cref{thm:app_wp_tree_inner_rate}}
\label{app:proof:wp_tree_inner_rate}

\begin{mdframed}[style=MyFrame1]
\thmWpTreeInnerRate*
\end{mdframed}

\begin{proof}
Fix the outer round $r$ and write
$\mathbf y_{i,k\ell}^{(r)}=(1-\eta)\mathbf b_k^{(r)}+\eta\mathbf x_{i,\ell}$
for the interpolated data points in \cref{eq:app_wp_local_inner_objective}.
Let $\mathbf G_i(\mathbf Z)\in\partial\Phi_{i,p}^{(r)}(\mathbf Z)$ be a local
subgradient; for $p>1$, it is the gradient, whose $k$-th row is
\begin{equation}
    [\mathbf G_i(\mathbf Z)]_k
    =
    p\sum_{\ell=1}^{N_i}
    \pi_{i,k\ell}^{(r)}
    \|\mathbf z_k-\mathbf y_{i,k\ell}^{(r)}\|_2^{p-2}
    (\mathbf z_k-\mathbf y_{i,k\ell}^{(r)}).
\end{equation}
For $p>1$, the expression $\|\mathbf v\|_2^{p-2}\mathbf v$
is understood as $\mathbf 0$ when $\mathbf v=\mathbf 0$.
For $p=1$, choose a subgradient of each Euclidean norm with norm at most one.
Since all involved points lie in $\mathcal K$ and
$\sum_\ell\pi_{i,k\ell}^{(r)}=a_k$,
\begin{equation}
    \|[\mathbf G_i(\mathbf Z)]_k\|_2
    \le
    pa_kD_{\mathcal K}^{p-1}.
\end{equation}
Therefore
\begin{equation}
    \|\mathbf G_i(\mathbf Z)\|_F
    \le
    pD_{\mathcal K}^{p-1}
    \left(\sum_{k=1}^{m}a_k^2\right)^{1/2}
    =
    G_p.
\end{equation}
The exact tree all-reduce returns a subgradient of
$\Phi_p^{(r)}$ with norm at most $G_p$.
For $\mathbf Z^\star\in\arg\min_{\mathbf Z\in\mathcal X}\Phi_p^{(r)}(\mathbf Z)$,
the projected-subgradient recursion gives
\begin{equation}
    \|\mathbf Z^{(t+1)}-\mathbf Z^\star\|_F^2
    \le
    \|\mathbf Z^{(t)}-\mathbf Z^\star\|_F^2
    -
    2\alpha_t
    \left(
    \Phi_p^{(r)}(\mathbf Z^{(t)})
    -
    \Phi_p^{(r)}(\mathbf Z^\star)
    \right)
    +
    \alpha_t^2G_p^2.
\end{equation}
Summing this inequality, using convexity, and substituting
$\alpha_t=D_{\mathcal X}/(G_p\sqrt T)$ proves the first case of
\cref{eq:app_wp_tree_inner_rate}.

For $p\ge2$, the Hessian of
$\mathbf z\mapsto\|\mathbf z-\mathbf y\|_2^p$
has operator norm at most
$p(p-1)D_{\mathcal K}^{p-2}$ on $\mathcal K$. The $k$-th Hessian block of
$\Phi_p^{(r)}$ has total weight $a_k$, so
$\nabla \Phi_p^{(r)}$ is $L_p$-Lipschitz in Frobenius norm. Standard projected
gradient descent with step $1/L_p$ therefore gives the second case of
\cref{eq:app_wp_tree_inner_rate}.

A convergecast and broadcast on a rooted tree of height
$h_{\mathcal T}$ use $2h_{\mathcal T}$ synchronous rounds. Since every agent
starts from the same iterate, receives the same exact averaged
gradient or subgradient, and applies the same projection, all inner iterates
remain common.
\end{proof}

\subsubsection{Proof of \cref{cor:app_wp_tree_outer_rate}}
\label{app:proof:wp_tree_outer_rate}

\begin{mdframed}[style=MyFrame2]
\corWpTreeOuterRate*
\end{mdframed}

\begin{proof}
For a candidate inner output $\mathbf Z$, define
\begin{equation}
    \mathbf U
    =
    \frac{\mathbf Z-(1-\eta)\mathbf B^{(r)}}{\eta}.
\end{equation}
The affine map
$\mathbf Z\leftrightarrow\mathbf U$ is bijective. Moreover, an exact
minimizer of the frozen surrogate belongs to $\mathcal X$, since each
atom-wise $p$-Fr\'echet minimizer lies in the convex hull of the local support
points in $\mathcal K$. Hence restricting the interpolated inner problem to
$\mathcal X$ does not change its minimum. By
\cref{eq:app_wp_local_inner_objective,eq:app_wp_tree_inner_objective},
\begin{equation}
    \Phi_p^{(r)}(\mathbf Z)
    =
    \eta^p
    \mathcal Q_p^{(r)}(\mathbf U).
\end{equation}
Thus \cref{eq:app_wp_tree_required_gap} implies
\cref{eq:app_wp_inner_accuracy}. Applying
\cref{cor:app_wp_inexact} proves
\cref{eq:app_wp_tree_outer_rate}. The iteration counts in
\cref{eq:app_wp_tree_iterations} follow directly from
\cref{eq:app_wp_tree_inner_rate}. Multiplying by
$2h_{\mathcal T}$ communication rounds per inner iteration and by the chosen
number of outer rounds yields
\cref{eq:app_wp_tree_total_complexity}.
\end{proof}

\clearpage
\subsection{Proof of Global Approximation Guarantee}
\label{app:itg-global-approximation}

\paragraph{Scope of the additional global approximation guarantee.}
The public-support assumption introduced below is used only to certify the
mixture initializer in \cref{thm:itg-global-approximation}. It is not a
requirement of the main convergence guarantees in
\cref{thm:fc_exact_descent_rate,thm:arbitrary_topology_exact_rate,%
cor:increasing_gossip_clarke_stationarity}, nor of the distinct
fixed-depth eventual linear-convergence result in
\cref{thm:fixed_depth_eventual_linear}. Those results retain their own
assumptions, including compactness and exact local transport where stated.
The present subsection concerns global \emph{objective approximation} for
quadratic-cost free-support barycenters; it does not assert global-optimum
convergence for general initializations.

\begin{assumption}[\textbf{Public-support initialization within the atom budget}]
\label{assump:itg-public-support-initialization}
There is a public ordered support $\mathbf B^{(0)}$ with at most
$m$ sites in $\mathcal K$ containing every positive-mass input support point.
In this subsection, $\mathbf q_i$ denotes the local mass vector on this
public support, padded with zeros where necessary, so that
$\mu_i=\sum_k q_{i,k}\delta_{\mathbf b_k^{(0)}}$ and
$\mathbf X_i=\mathbf B^{(0)}$ in this input representation.
The agents compute the exact average of these mass vectors and initialize
\begin{equation}
\label{eq:approx-mixture-initialization}
\mathbf a=\frac1n\sum_{i=1}^n\mathbf q_i,
\qquad \mathbf B_i^{(0)}=\mathbf B^{(0)}\quad(i\in[n]).
\end{equation}
Sites with $a_k=0$ are removed from all representations before applying
$\operatorname{diag}(\mathbf a)^{-1}$. The resulting common masses are held
fixed during ITG. All local OT problems are solved exactly, and
$\eta_r\equiv\eta\in(0,1]$. In expressions involving the initializer and
its iterates, $k$ ranges over the retained sites; $m$ remains the original
upper bound on their number.
\end{assumption}

This initialization replaces only the initial-support and mass choice in
\cref{alg:interpolation_then_gossip}. It requires one aggregation of mass
vectors over the public support, rather than a clustering solve or a comparison
of candidate barycenters. The exact sum can be computed by a finite
convergecast and broadcast on a spanning tree of the connected graph; this
one-time cost is separate from the fixed gossip depth used in subsequent
ITG rounds. Ordinary finite-depth gossip does not, in general, return this
exact initial average. After initialization, the supports remain movable and
the update is still \cref{eq:method_compact}.

Following the notation of the joint support--weight extension, write
$\mathcal B(\mathbf a,\mathbf B)=\sum_k a_k\delta_{\mathbf b_k}$ and
$F(\mathbf B;\mathbf a)=n^{-1}\sum_i
\mathbb W_2^2(\mathcal B(\mathbf a,\mathbf B),\mu_i)$.
The original $F(\mathbf B)$ holds the prescribed masses fixed. The benchmark
with both masses and locations free is
\begin{equation}
\label{eq:approx-free-weight-benchmark}
F_m^\star
:=\min_{\substack{\mathbf a\ge0,\;\mathbf1^\top\mathbf a=1\\
                     \mathbf B\in\mathcal K^m}}
       F(\mathbf B;\mathbf a).
\end{equation}
Here the optimization is over $m$ masses and locations, allowing zero
masses, and hence includes all measures on at most $m$ points of $\mathcal K$.
This differs from $F_m^{\inf}$, which uses prescribed masses.
The public-support condition ensures that the initializer is feasible for
this same atom budget; it is not a restriction on the locations allowed in
$F_m^\star$. The mixture approximation bound is classical
\citep{DBLP:journals/coap/Lindheim23}; the following result combines it with
our exact-aggregation and fixed-gossip updates.

\begin{mdframed}[style=MyFrame1]
\begin{theorem}[\textbf{Deterministic global approximation}]
\label{thm:itg-global-approximation}
Under \cref{assump:exact_compact_support,assump:itg-public-support-initialization},
consider ITG with the initialized mass vector $\mathbf a$ held fixed.
For every $r\ge0$, fully connected aggregation satisfies
\begin{equation}
\label{eq:approx-two-exact}
F(\mathbf B^{(r)};\mathbf a)\le2F_m^\star.
\end{equation}
For fixed gossip depth $S\ge1$, let $\mathbf W$ satisfy
\cref{def:communication_matrix,property:mixing_contraction} and assume
$\mathbf W^S\succeq0$. The network-average support
$\bar{\mathbf B}^{(r)}=n^{-1}\sum_i\mathbf B_i^{(r)}$ satisfies
\begin{equation}
\label{eq:approx-two-gossip}
F(\bar{\mathbf B}^{(r)};\mathbf a)
\le2\left(1+\frac{\eta\rho^S}{1-\rho^S}\right)F_m^\star.
\end{equation}
Both guarantees are deterministic and allow any choice of exact local
optimal transport plans.
\end{theorem}
\end{mdframed}

In particular, for any $\varepsilon>0$, a fixed depth satisfying
\begin{equation}
\label{eq:approx-fixed-depth-choice}
\mathbf W^S\succeq0,
\qquad \rho^S\le\frac{\varepsilon}{2\eta+\varepsilon}
\end{equation}
gives the deterministic $(2+\varepsilon)$ guarantee
\begin{equation}
\label{eq:approx-two-epsilon}
F(\bar{\mathbf B}^{(r)};\mathbf a)
\le(2+\varepsilon)F_m^\star,\qquad r\ge0.
\end{equation}
For symmetric $\mathbf W$ with $\rho<1$, a sufficiently large even
integer $S$ meets both conditions and remains unchanged throughout ITG.

\begin{proof}
\textbf{1. The initialization is a feasible mixture.}
The public ordering and \cref{eq:approx-mixture-initialization} give the exact
identity
\begin{equation}
\label{eq:approx-mixture-identity}
\mathcal B(\mathbf a,\mathbf B^{(0)})
=\sum_k\left(\frac1n\sum_i q_{i,k}\right)
       \delta_{\mathbf b_k^{(0)}}
=\frac1n\sum_{i=1}^n\mu_i.
\end{equation}
It has at most $m$ support points. For each fixed $i$, averaging optimal
couplings from $\mu_j$ to $\mu_i$ over $j$ produces a feasible coupling from
this mixture to $\mu_i$. Consequently,
\begin{equation}
\label{eq:approx-pairwise-upper}
F(\mathbf B^{(0)};\mathbf a)
\le\frac1{n^2}\sum_{i,j=1}^n\mathbb W_2^2(\mu_i,\mu_j).
\end{equation}

For any candidate probability measure $\nu$ on at most $m$ points of
$\mathcal K$, let $Y\sim\nu$. Choose optimal couplings of $Y$ with
$X_i\sim\mu_i$ and put them on one joint probability space by conditioning
on $Y$. The Euclidean variance identity gives

\begin{align}
\frac1n\sum_i\mathbb W_2^2(\nu,\mu_i)
&=\frac1n\sum_i\mathbb E\|X_i-Y\|_2^2\notag\\
&=\frac1{2n^2}\sum_{i,j}\mathbb E\|X_i-X_j\|_2^2
 +\mathbb E\left\|Y-\frac1n\sum_iX_i\right\|_2^2\notag\\
&\ge\frac1{2n^2}\sum_{i,j}\mathbb W_2^2(\mu_i,\mu_j).
\label{eq:approx-pairwise-lower}
\end{align}

The last step uses that each joint law of $(X_i,X_j)$ is a feasible
coupling; it need not be optimal. Minimizing over $\nu$ and combining
\cref{eq:approx-pairwise-upper,eq:approx-pairwise-lower} yields
\begin{equation}
\label{eq:approx-initial-bound}
F(\mathbf B^{(0)};\mathbf a)\le2F_m^\star.
\end{equation}
The pairwise OT costs are used only in this proof: the initialization
algorithm does not compute them. No positive lower bound on $F_m^\star$
is needed.

\textbf{2. Fully connected aggregation.}
For the positive initialized masses, use
$\langle\mathbf U,\mathbf V\rangle_{\mathbf a}
=\sum_k a_k\langle\mathbf u_k,\mathbf v_k\rangle$ and
$\|\mathbf U\|_{\mathbf a}^2=\langle\mathbf U,\mathbf U\rangle_{\mathbf a}$.
The frozen-plan surrogate \cref{eq:method_mm_surrogate} is tangent at the
common support, and completing the square shows that its minimizer is
$\mathbf T^{(r)}=n^{-1}\sum_i\mathbf T_i^{(r)}$. Thus the same MM calculation
as in \cref{thm:fc_exact_descent_rate}, with the mass-weighted norm, gives
\begin{equation}
\label{eq:approx-weighted-fc-descent}
F(\mathbf B^{(r+1)};\mathbf a)
\le F(\mathbf B^{(r)};\mathbf a)
-\gamma_\eta\|\mathbf T^{(r)}-\mathbf B^{(r)}\|_{\mathbf a}^2,
\end{equation}
where $\gamma_\eta=\eta(2-\eta)$. Combining monotonicity with
\cref{eq:approx-initial-bound} proves \cref{eq:approx-two-exact}.

\textbf{3. Fixed-depth network energy.}
Write $\mathbf A=\mathbf W^S$ and
$f_i(\mathbf B_i)=\mathbb W_2^2(\mathcal B(\mathbf a,\mathbf B_i),\mu_i)$,
with the masses fixed. As in \cref{eq:proof_fixed_depth_energy}, define
\begin{equation}
\label{eq:approx-network-energy}
\begin{aligned}
\mathcal L^{(r)}
&=\frac1n\sum_{i=1}^n f_i(\mathbf B_i^{(r)})\\
&\quad+\frac1{n\eta}\sum_{i,j=1}^n
[\mathbf A^\dagger-\mathbf I_n]_{ij}
\langle\mathbf B_i^{(r)},\mathbf B_j^{(r)}\rangle_{\mathbf a}.
\end{aligned}
\end{equation}
Here $\mathbf A^\dagger$ is the Moore--Penrose pseudoinverse.
For each support-coordinate entry, the vector across agents lies in
$\operatorname{range}(\mathbf A)$ at every round: the initial support is
common, $\mathbf A\mathbf1=\mathbf1$, and each update applies $\mathbf A$.
On this range, the eigenvalues of $\mathbf A^\dagger-\mathbf I_n$ are
nonnegative. The penalty therefore vanishes initially and is nonnegative
at all subsequent iterates.

Set $\mathbf D_i^{(r)}=\mathbf B_i^{(r+1)}-\mathbf B_i^{(r)}$.
Feasibility and optimality of the selected exact plans give
\begin{equation}
\label{eq:approx-frozen-plan-bound}
f_i(\mathbf B_i^{(r+1)})-f_i(\mathbf B_i^{(r)})
\le2\langle\mathbf B_i^{(r)}-\mathbf T_i^{(r)},
             \mathbf D_i^{(r)}\rangle_{\mathbf a}
  +\|\mathbf D_i^{(r)}\|_{\mathbf a}^2.
\end{equation}
Multiplying the ITG update by $\mathbf A^\dagger$ and pairing with
these increments yields

\begin{align*}
&\sum_i\left\langle
\mathbf B_i^{(r)}-\mathbf T_i^{(r)}
+\frac1\eta\sum_j[\mathbf A^\dagger-\mathbf I_n]_{ij}
                  \mathbf B_j^{(r)},\,
\mathbf D_i^{(r)}\right\rangle_{\mathbf a}\\
&\qquad=-\frac1\eta\sum_{i,j}[\mathbf A^\dagger]_{ij}
\langle\mathbf D_i^{(r)},\mathbf D_j^{(r)}\rangle_{\mathbf a}.
\end{align*}

For singular $\mathbf A$, components orthogonal to its range have
zero inner product with the increments, so the identity is unchanged.
Expanding the quadratic penalty and using
\cref{eq:approx-frozen-plan-bound} now gives

\begin{align}
\label{eq:approx-energy-descent}
\mathcal L^{(r+1)}-\mathcal L^{(r)}
&\le-\frac1{n\eta}\sum_{i,j}[\mathbf A^\dagger]_{ij}
\langle\mathbf D_i^{(r)},\mathbf D_j^{(r)}\rangle_{\mathbf a}\notag\\
&\quad-\frac{1-\eta}{n\eta}\sum_i
\|\mathbf D_i^{(r)}\|_{\mathbf a}^2\le0.
\end{align}

Hence
\begin{equation}
\label{eq:approx-energy-budget}
\mathcal L^{(r)}\le\mathcal L^{(0)}
=F(\mathbf B^{(0)};\mathbf a)\le2F_m^\star.
\end{equation}

\textbf{4. From network energy to the global objective.}
Let $q=\rho^S$. For $0<q<1$, use the weighted disagreement
$\delta_{r,\mathbf a}^2=n^{-1}\sum_i
\|\mathbf B_i^{(r)}-\bar{\mathbf B}^{(r)}\|_{\mathbf a}^2$.
Every positive nonconsensus eigenvalue of $\mathbf A$ is at most $q$.
Consequently, on its range,
\begin{equation}
\label{eq:approx-energy-lower-bound}
\mathcal L^{(r)}
\ge\frac1n\sum_i f_i(\mathbf B_i^{(r)})
+\frac{1-q}{\eta q}\delta_{r,\mathbf a}^2.
\end{equation}
Pairing equal-index atoms is a feasible coupling between two supports
with the common masses $\mathbf a$. The Wasserstein triangle inequality
and Minkowski's inequality then imply
\begin{equation}
\label{eq:approx-mean-output-bound}
F(\bar{\mathbf B}^{(r)};\mathbf a)^{1/2}
\le\left(\frac1n\sum_i f_i(\mathbf B_i^{(r)})\right)^{1/2}
+\delta_{r,\mathbf a}.
\end{equation}
Weighted Cauchy--Schwarz, followed by
\cref{eq:approx-energy-lower-bound,eq:approx-energy-budget}, gives

\begin{align}
\label{eq:approx-quality-preservation}
F(\bar{\mathbf B}^{(r)};\mathbf a)
&\le\left(1+\frac{\eta q}{1-q}\right)
\left(\frac1n\sum_i f_i(\mathbf B_i^{(r)})
      +\frac{1-q}{\eta q}\delta_{r,\mathbf a}^2\right)\notag\\
&\le\left(1+\frac{\eta q}{1-q}\right)\mathcal L^{(r)}\notag\\
&\le2\left(1+\frac{\eta\rho^S}{1-\rho^S}\right)F_m^\star.
\end{align}

If $q=0$, then $\mathbf A=\mathbf J$, and the result follows directly
from the fully connected case. This proves \cref{eq:approx-two-gossip}.
Finally, \cref{eq:approx-fixed-depth-choice} gives
$\eta\rho^S/(1-\rho^S)\le\varepsilon/2$, proving
\cref{eq:approx-two-epsilon}.
\end{proof}

\paragraph{Implementation and scope.}
Only the initial mass average is added to the existing computation; it uses
mass-vector messages on a common support, as in fixed-support formulations.
The subsequent local OT and support-gossip steps are unchanged.
The benchmark $F_m^\star$ allows arbitrary atom masses and locations, even
though the initialized masses are held fixed during refinement.
The public support must represent the input measures exactly within the
budget $m$: replacing it with a coarser grid would require a separate
quantization-error analysis. The fixed-gossip guarantee concerns the
network-average support, not each unaggregated local output. When a common
node-held output is required, a final exact support average can be computed
by neighbor aggregation; this terminal communication is counted separately.

\paragraph{Two-stage approximation analysis.}
The proof separates (Step~1) constructing a feasible candidate with a certified
approximation factor and (Step~2) controlling the effect of subsequent ITG
updates on this certificate. A similar \emph{organization of the analysis}
appears in the Relax-and-Merge framework of \citet{song2025relax}: a
relaxed barycenter is certified at factor $1+O(\varepsilon)$, and a subsequent
$\rho_{\mathrm{km}}$-approximate $k$-means merging step yields a sparse
barycenter with factor $1+4\rho_{\mathrm{km}}+O(\varepsilon)$. This comparison
does not identify the algorithms or their proofs: the additional result here
concerns the particular decentralized ITG update under imperfect gossip.
In our setting, Step~1 supplies
$F(\mathbf B^{(0)};\mathbf a)\le\alpha F_m^\star$, while Step~2 controls
how this guarantee propagates through exact aggregation or finite gossip.

\begin{mdframed}[style=MyFrame1]
\begin{proposition}[\textbf{Approximation preservation for a certified candidate}]
\label{prop:itg-certified-candidate-preservation}
Assume \cref{assump:exact_compact_support}. Let
$\nu^{(0)}=\mathcal B(\mathbf a,\mathbf B^{(0)})$ be any common initial
measure supported on at most $m$ sites of $\mathcal K$, with strictly
positive atom masses $\mathbf a$ held fixed in all subsequent ITG steps.
Suppose that
$F(\mathbf B^{(0)};\mathbf a)\le\alpha F_m^\star$ for some
$\alpha\ge1$. All local OT problems are solved exactly and
$\eta_r\equiv\eta\in(0,1]$. Then, for every $r\ge0$, exact aggregation obeys
\begin{equation}
\label{eq:certified-candidate-exact}
F(\mathbf B^{(r)};\mathbf a)
\le F(\mathbf B^{(0)};\mathbf a)
\le\alpha F_m^\star.
\end{equation}
For fixed gossip depth $S\ge1$, suppose in addition that $\mathbf W$
satisfies \cref{def:communication_matrix,property:mixing_contraction}
and $\mathbf W^S\succeq0$. Then the network-average support satisfies
\begin{equation}
\label{eq:certified-candidate-gossip}
F(\bar{\mathbf B}^{(r)};\mathbf a)
\le\left(1+\frac{\eta\rho^S}{1-\rho^S}\right)
F(\mathbf B^{(0)};\mathbf a)
\le\alpha\left(1+\frac{\eta\rho^S}{1-\rho^S}\right)F_m^\star.
\end{equation}
Neither conclusion requires
$\lvert\bigcup_i\operatorname{supp}(\mu_i)\rvert\le m$.
\end{proposition}
\end{mdframed}

\begin{proof}
The exact-aggregation claim follows from the mass-weighted MM descent
calculation in \cref{eq:approx-weighted-fc-descent}; that calculation only
requires fixed positive atom masses and common initialization. For finite
gossip, consider the network energy $\mathcal L^{(r)}$ from
\cref{eq:approx-network-energy}. Common initialization gives a zero initial
network penalty, so $\mathcal L^{(0)}=F(\mathbf B^{(0)};\mathbf a)$.
The energy descent inequality \cref{eq:approx-energy-descent} therefore
implies $\mathcal L^{(r)}\le F(\mathbf B^{(0)};\mathbf a)$. When
$0<\rho^S<1$, the disagreement estimate in
\cref{eq:approx-energy-lower-bound} and the Wasserstein triangle bound
\cref{eq:approx-mean-output-bound} yield
$F(\bar{\mathbf B}^{(r)};\mathbf a)\le
(1+\eta\rho^S/(1-\rho^S))\mathcal L^{(r)}$.
When $\rho^S=0$, the update reduces to exact aggregation.
Combining either case with the candidate certificate proves the result.
None of these steps uses the public-support condition, which is needed
only for the mixture-based certificate
\cref{eq:approx-initial-bound}.
\end{proof}

\paragraph{Scope of the initialization certificate.}
Under \cref{assump:itg-public-support-initialization}, the exact mixture
$\frac1n\sum_i\mu_i$ is a feasible candidate with at most $m$ positive-mass
sites, and \cref{eq:approx-initial-bound} certifies the factor $\alpha=2$.
The classical mixture inequality alone does not certify a feasible
$m$-atomic initializer when the union of input supports exceeds $m$;
replacing the mixture by a coarse or resampled representation also requires
an additional approximation analysis. Nevertheless,
\cref{prop:itg-certified-candidate-preservation} applies conditionally to
\emph{any} commonly available certified $m$-atomic candidate, with its own
fixed positive mass vector. Producing and disseminating such a candidate in
a general decentralized network may require additional optimization and
communication, which are not part of the per-iteration ITG cost. Neither the
proposition nor \cref{thm:fixed_depth_eventual_linear} asserts convergence
to a globally optimal barycenter.

\newpage
\section{Experimental Details and Additional Results}
\label{app:experiment}
All experiments were run on a server with eight NVIDIA GeForce RTX 4090 GPUs
(24~GB each), NVIDIA driver 590.48.01, Ubuntu 24.04.3 LTS
(Linux kernel 6.8.0-94-generic), Python 3.11.15, and PyTorch 2.10.0 with
CUDA 12.8 and cuDNN 9.10.2.

\subsection{Experimental Protocol and Configurations}
\label{app:config}

All WB objectives are evaluated on the discrete probability measures defined in
\cref{sec:preliminaries}. Visualization is kept separate from quantitative
evaluation: Gaussian splatting is used only to display the MNIST atoms, and
point-cloud rendering is used only to visualize the learned three-dimensional
supports. When an experiment uses distinct training and evaluation samples,
local OT updates are computed from the training measures, whereas the reported
objective is evaluated on independently sampled measures. To keep notation
consistent with the main text, we continue to write $F(\cdot)$ for the WB
functional in \cref{eq:method_global_objective}; in these experiments, the
reported value simply evaluates that same functional on the stated held-out
measures.

Unless noted otherwise, local OT problems are solved exactly with the network
simplex~\citep{orlin1997polynomial}. Following \cref{sec:preliminaries}, every
free-support experiment fixes $\mathbf a=\frac{1}{m}\mathbf 1_m$ and optimizes
only the support locations. All agents start from the same ordered support,
$\mathbf B_i^{(0)}=\mathbf B^{(0)}$, which preserves row correspondence during
gossip. One outer round of \cref{alg:interpolation_then_gossip} comprises one
local OT update and $S$ synchronous gossip steps. Unless stated otherwise, we
use the practical fixed-depth choice $S=3$; the increasing-depth schedule
required by \cref{cor:increasing_gossip_clarke_stationarity} is evaluated
separately.

\emph{Evaluation.}
\Cref{alg:interpolation_then_gossip} returns a local support $\mathbf B_i$ at
each agent. For diagnostic purposes, several tables additionally report
$F(\bar{\mathbf B})$, where $\bar{\mathbf B}=n^{-1}\sum_i\mathbf B_i$. This
evaluator-side readout is distinct from the mean node-local objective
$n^{-1}\sum_iF(\mathbf B_i)$. We therefore also report node-local objectives
after a finite terminal gossip phase, charging those additional messages to the
communication budget; see
\cref{tab:appendix_final_consensus,tab:appendix_gaussian_comm}.

In the resource tables, \emph{compute} denotes the number of processed OT
cost-matrix entries and \emph{communication} denotes transmitted payload
volume. Wall-clock values are measured or estimated as specified in the table
captions. Forming $\bar{\mathbf B}$ solely for evaluation is not charged as
communication, whereas every explicit terminal gossip step is. Complete
configurations are listed in
\cref{tab:app_baseline_hyperparams,tab:app_mnist_hyperparams,tab:app_sharp_hyperparams,tab:app_pointcloud_hyperparams,tab:app_wbdro_hyperparams}.

\refstepcounter{subsubsection}
\subsubsection*{Experiment Details}
\label{app:experiment-details}

\paragraph{\ding{172} Truncated-Gaussian WB comparison.}
We adapt the controlled Gaussian benchmarks used in prior decentralized WB
evaluations~\citet{zhang2023asynchronous,dvinskikh2021decentralized} to
$n=1{,}024$ agents with two-dimensional empirical measures. Each agent is
associated with a Gaussian distribution truncated to $[0,1]^2$. We draw 64
samples per agent for optimization and an independent set of 256 samples per
agent for evaluation, so the reported WB objective is not computed on the same
samples used by the local OT updates.
All methods use the same barycenter budget, $m=64$, and the same unjittered
$8\times8$ grid initialization. The fixed-support baselines retain this grid
and optimize only its weights, whereas \cref{alg:interpolation_then_gossip}
uses it only as an initial ordered support and subsequently moves the atoms.
Agents communicate over an exponential graph with $9{,}728$ undirected edges
and Metropolis mixing. We compare against the decentralized fixed-support
methods of \citet{8619160}, \citet{NEURIPS2018_161882dd}, and
\citet{pmlr-v97-kroshnin19a}. Every method runs for $R=500$ outer rounds. The
trajectory figure shows only rounds 0--160 for readability. 

Because none of the fixed-support baselines reaches the objective attained by
\cref{alg:interpolation_then_gossip}, a common target-objective time would be
undefined. We therefore report the objective after 500 rounds and use a
method-specific stability criterion for resource accounting. A run is declared
stable at the first round whose objective is within $0.1\%$ of that run's
minimum and remains within the same band thereafter. Compute, communication,
and wall-clock totals are accumulated only up to this round. Full trajectories
are retained for comparison; see
\cref{tab:app_baseline_hyperparams,tab:decentralized-baseline-comparison}.

\paragraph{\ding{173} MNIST digit-2 barycenters.}
We follow the decentralized MNIST construction of
\citet{NEURIPS2018_161882dd}, retaining the digit-2, one-image-per-agent setting
while increasing the network to $n=1{,}024$ agents. Each image remains at its
native $28\times28$ resolution, and its pixel intensities are normalized to
sum to one. Every local measure is represented on the full 784-location pixel
grid, including zero-valued pixels. All methods use the same sampled
Erd\H{o}s--R\'enyi graph with edge probability $0.2$.

We compare three barycenter representations. The full-grid fixed-support
baseline prescribes all 784 pixel locations and optimizes their masses. A
78-location coarse-grid variant controls for support cardinality. The
free-support solver instead uses $m=78$ uniformly weighted movable atoms. The
coarse-grid comparison is therefore a matched-cardinality solver comparison,
but it does not fully isolate support mobility from fixed-support solver
optimization error. The full grid provides a higher-dimensional fixed-support
reference.

The unequal-budget MNIST experiment is an end-to-end resource--quality
comparison between the native representations of the two solver classes. The main figure
shows the free-support iterate after only five rounds, emphasizing how quickly
movable atoms recover the digit geometry. Objectives are always evaluated on
the underlying discrete measures. The fixed-support solver uses prescribed
locations with learned masses, whereas \cref{alg:interpolation_then_gossip}
uses learned locations with equal masses. Gaussian splatting is applied only
for display; see \cref{tab:app_mnist_hyperparams,tab:mnist_cost_quality}.

\paragraph{\ding{174} Synthetic sharp-feature line distributions.}
This experiment is independently implemented following the sharp-feature
motivation of \citet{pmlr-v80-claici18a}. Its purpose is to test whether a
compact movable support can preserve thin geometric structure that is blurred
by a much denser fixed grid. We consider exponential communication graphs with
$n=10$ and $n=1{,}024$ agents.

Each local measure is concentrated near a line segment in $[-3,3]^2$. The line
generator uses nominal length $1.0$, separation $0.18$, minimum endpoint
separation $0.08$, and Gaussian perturbations with standard deviation $0.005$.
Each agent receives 64 training points and an independently sampled 128-point
evaluation measure, preventing evaluation on the same samples used to construct
the local updates.

The fixed-support baseline uses a dense $141\times142$ grid with $20{,}022$
locations. Both the decentralized solver and the centralized reference use
$m=50$ movable atoms, so their difference reflects finite communication rather
than representation size. The fixed-support run lasts $1{,}000$ rounds and is
shown at its final iterate. The free-support methods run for 20 rounds with
$\eta=0.85$, and the main figure shows round 10. All objectives are evaluated
by exact OT on the independent evaluation measures. See
\cref{tab:app_sharp_hyperparams}.

\paragraph{\ding{175} 3D point-cloud barycenters.}
We use the point-cloud barycenter setting of \citet{pmlr-v267-adamo25a} as
motivation for three-dimensional aggregation, where a barycenter represents a
collection of related shapes. The experiment itself optimizes the standard
$\mathbb W_2$ objective in \cref{eq:method_global_objective}; it does not use a
Procrustes--Wasserstein objective or an additional alignment stage. Thus, the
comparison is task-motivated rather than a reproduction of that method.

We generate four synthetic vehicle-like templates. Each template is assigned
to two agents and perturbed by a small rotation, anisotropic scaling, additive
noise, and translation, yielding $n=8$ distinct local measures with
$N_i=1{,}024$ uniformly weighted points in $\mathbb R^3$. These perturbations
introduce geometric heterogeneity while preserving a common vehicle-like
structure.

The decentralized solver communicates over an exponential graph and uses
$m=384$ movable atoms. The centralized free-support reference uses the same
uniform masses, initialization protocol, and atom budget but has access to all
eight measures. The decentralized method runs for 40 rounds with $\eta=0.9$, while the
centralized reference runs for 80 iterations. The comparison therefore controls
representation size while allowing the centralized reference a longer
optimization horizon. Quantitative metrics are computed on the discrete point
clouds. Rendering, lighting, and viewpoint affect visualization only. See
\cref{tab:app_pointcloud_hyperparams}.

\refstepcounter{subsubsection}
\subsubsection*{Robust Learning}
\label{app:robust-learning}

\paragraph{\ding{176} Cooperative DRO and barycentric WDRO.}
\emph{Benchmark and reproduction scope.}
We follow the least-squares data-driven DRO experiment in Section~VIII of
\citet{cherukuri2019cooperative}. The network contains $n=10$ agents connected
by a ten-node ring augmented with edges $(1,4)$, $(2,5)$, $(3,7)$, and
$(6,10)$. For each seed, every agent receives 30 independent training samples,
for 300 samples in total, and all methods are evaluated on an independent
10,000-sample validation set.

Each sample is $\xi=(w,y)\in\mathbb R^5$, with
$w\sim\mathcal N(0,I_4)$ and
\[
    y=\beta_\star^\top w+v,
    \qquad
    \beta_\star=(1,4,3,2)^\top,
    \qquad
    v\sim\operatorname{Unif}[-1,1].
\]
The data-generating model has zero intercept, whereas the learned predictor is
affine in the augmented feature vector $(w^\top,1)^\top$. Performance is measured by mean
squared prediction error, and the Wasserstein radius is fixed at
$\epsilon=0.05$, as in the source experiment.

\emph{Compared constructions.}
Pooled DRO forms one empirical nominal distribution from all 300 samples.
Cooperative-DRO applies the distributed optimization procedure to the ten local
empirical datasets. WBDRO replaces the pooled nominal distribution with a
centralized free-support WB, whereas Dec-WBDRO constructs the nominal WB using
finite-step gossip and \cref{alg:interpolation_then_gossip}. Pooled DRO, WBDRO,
and Dec-WBDRO use the same downstream finite-sample WDRO formulation, isolating
the effect of nominal-distribution construction.
The source paper specifies continuous-time saddle-point dynamics but does not
report random seeds, a numerical integration scheme, or a discrete step size.
For the primary four-construction comparison, we use 30 paired seeds,
2026--2055, with a deterministic projected-gradient/consensus discretization.
The local finite-gossip evaluation uses the same 30 paired seeds and all
other experimental settings are unchanged. The experiment reproduces the
reported data model, network, ambiguity radius, and evaluation protocol, but
not the exact continuous-time trajectory.

\emph{Optimization protocol.}
For Cooperative-DRO, the primal and dual step sizes are
$\alpha_x=0.01$ and $\alpha_\lambda=0.08$, followed by one consensus-mixing step
per optimization iteration. For each seed, decision and dual variables are
initialized once with coordinates drawn from $\operatorname{Unif}[0,5]$ and
$\operatorname{Unif}[30,80]$, respectively. All methods share the same data
realization and corresponding seeded initialization, enabling paired
comparisons.

We project the dual variable onto the implemented feasible set with a unit
margin, clip the joint primal--dual gradient norm at 150, and allow at most
20,000 WDRO iterations. After at least 20 iterations, optimization stops when
the absolute change in the finite-sample dual objective is at most $10^{-4}$.
The WBDRO and Dec-WBDRO downstream solves use the same stopping rule and
iteration cap, with $\alpha_x=0.02$ and $\alpha_\lambda=0.08$. Validation loss
is the mean squared prediction error in Eq.~(41) of
\citet{cherukuri2019cooperative}.

\emph{Barycentric nominal distributions.}
For WBDRO and Dec-WBDRO, each agent's 30 samples define a local empirical
measure on $\xi=(w,y)\in\mathbb R^5$. Both constructions use $m=30$ uniformly
weighted atoms and the same seeded initialization selected from the pooled
training samples. Coordinates are standardized before OT costs are computed,
all local plans are solved by exact OT, and both constructions use
$\eta=0.9$. Centralized WBDRO stops when the root-mean-square support update is
at most $10^{-6}$, subject to 120 updates.

Dec-WBDRO keeps the same atom budget, initialization, OT solver, and relaxation
parameter but replaces fully connected aggregation with
\cref{alg:interpolation_then_gossip}. In the recorded benchmark, the experiment driver ends the run when the relative change in the mean local OT objective is at most $10^{-5}$, subject to 120 outer rounds. This stopping test selects the recorded endpoint and is not part of \cref{alg:interpolation_then_gossip}. A fixed outer-round budget can be used instead in a fully decentralized run. The communication totals below count support messages through the recorded endpoint.

\paragraph{Network-average evaluation.}
For the aggregate comparison, we use the evaluator-side $F(\bar{\mathbf B})$
convention defined above. The node-local analysis instead evaluates the
terminal supports $\mathbf B_i$.

\emph{Communication and evaluation convention.}
Each Dec-WBDRO outer round consists of local OT updates
followed by $S=3$ synchronous neighbor-gossip steps on the augmented ring.
Across the 30 paired seeds used in both the primary and local evaluations, barycenter construction
terminates after 6--10 outer rounds (7.6 on average), corresponding to
18--30 gossip rounds (22.8 on average).
After nominal construction, the downstream WBDRO and Dec-WBDRO solves require
no further network communication. Accordingly, \emph{Round} in the validation-
loss figure denotes a WDRO optimization update, not a gossip round. Curves are
held constant after method-specific termination only to provide a common
horizontal plotting range.
The full parameterization is summarized in
\cref{tab:app_wbdro_hyperparams}, and quantitative outcomes are discussed in
\cref{app:benchmark-results}.

\newcolumntype{L}[1]{>{\raggedright\arraybackslash}p{#1}}
\newcolumntype{C}[1]{>{\centering\arraybackslash}p{#1}}
\newcolumntype{Y}{>{\raggedright\arraybackslash}X}
\newcommand{\NA}{\multicolumn{1}{c}{--}}
\newcommand{\shade}{\rowcolor{gray!7}}
\begin{table}[H]
\centering
\small
\setlength{\tabcolsep}{4.2pt}
\renewcommand{\arraystretch}{1.15}
\caption{\textbf{Configuration for the truncated-Gaussian decentralized WB comparison.}}
\label{tab:app_baseline_hyperparams}
\begin{tabularx}{\textwidth}{@{}L{0.24\textwidth} C{0.12\textwidth} L{0.24\textwidth} Y@{}}
\toprule
\textbf{Parameter} & \textbf{Symbol} & \textbf{Value} & \textbf{Description} \\
\midrule
Dataset & \NA & Truncated Gaussians & Empirical measures on $[0,1]^2$. \\
\shade Number of agents & $n$ & $1{,}024$ & Every agent holds one local measure. \\
Training samples per agent & \NA & 64 & Samples used to construct each local optimization measure. \\
\shade Evaluation samples per agent & \NA & 256 & Independently sampled points used only for evaluation. \\
Barycenter support size & $m$ & 64 & Shared support budget for all methods. \\
\shade Initialization & \NA & $8\times8$ grid & Shared initialization without jitter. \\
Communication graph & $\mathcal G$ & Exponential & $9{,}728$ undirected edges with Metropolis mixing. \\
\shade Gossip steps & $S$ & 3 & Used by \cref{alg:interpolation_then_gossip}, \citet{8619160}, and \citet{pmlr-v97-kroshnin19a}. \\
Stability rule & \NA & $0.1\%$ & First round within $0.1\%$ of the run minimum whose entire later suffix remains within that band. \\
\shade Random seeds & \NA & \makecell[l]{3407, 3419, 3431,\\3443, 3457} & Five independent runs. \\
Objective solver & \NA & Exact OT & Used for all reported WB objectives. \\
\midrule
\cref{alg:interpolation_then_gossip} & $(\eta,S)$ & $(0.8,3)$ & 64 movable atoms with exact local OT. \\
\shade \citet{8619160} & $(\alpha,\mu,L)$ & $(0.8,0.2,3)$ & Step size, smoothing, and gossip depth. \\
\citet{NEURIPS2018_161882dd} & $(\gamma,b,b_n)$ & $(0.1,32,8)$ & Native single graph update per round. \\
\shade \citet{pmlr-v97-kroshnin19a} & $(\alpha,\tau,L)$ & $(8.0,0.2,3)$ & Step size, regularization, and gossip depth. \\
\bottomrule
\end{tabularx}
\end{table}

\begin{table}[H]
\centering
\small
\setlength{\tabcolsep}{5pt}
\renewcommand{\arraystretch}{1.15}
\caption{\textbf{Configuration for the MNIST digit-2 barycenter experiment.}}
\label{tab:app_mnist_hyperparams}
\begin{tabularx}{\textwidth}{@{}L{0.25\textwidth} C{0.09\textwidth} L{0.18\textwidth} Y@{}}
\toprule
\textbf{Parameter} & \textbf{Symbol} & \textbf{Value} & \textbf{Description} \\
\midrule
\shade Dataset & \NA & MNIST digit 2 & Images are represented as discrete probability measures following \citet{NEURIPS2018_161882dd}. \\
Number of agents & $n$ & $1{,}024$ & Each agent holds one local image. \\
\shade Image resolution & \NA & $28\times28$ & Original MNIST resolution. \\
Local support size & $N_i$ & 784 & Full pixel grid, including zero-valued pixels. \\
\shade Communication graph & $\mathcal G$ & Erd\H{o}s--R\'enyi & Random undirected graph shared by all compared methods. \\
Edge probability & \NA & 0.2 & Sampling probability for the Erd\H{o}s--R\'enyi graph. \\
\shade Fixed support size & \NA & 784 & The fixed-support baseline uses the full pixel grid. \\
Free support size & $m$ & 78 & Main atom budget of the free-support solver. \\
\shade Auxiliary fixed support & \NA & 78 & Coarse-grid fixed-support run used in the qualitative comparison. \\
Fixed-support rounds & $R$ & $5{,}000$ & Optimization horizon for the fixed-support run. \\
\shade Free-support rounds & $R$ & 100 & Number of recorded outer rounds for \cref{alg:interpolation_then_gossip}. \\
 Interpolation parameter & $\eta$ & 0.9 & Step size of the free-support interpolation update. \\
\bottomrule
\end{tabularx}
\end{table}

\begin{table}[H]
\centering
\small
\setlength{\tabcolsep}{5pt}
\renewcommand{\arraystretch}{1.15}
\caption{\textbf{Configuration for the synthetic sharp-feature experiment at two network scales.}}
\label{tab:app_sharp_hyperparams}
\begin{tabularx}{\textwidth}{@{}L{0.25\textwidth} C{0.09\textwidth} L{0.18\textwidth} Y@{}}
\toprule
\textbf{Parameter} & \textbf{Symbol} & \textbf{Value} & \textbf{Description} \\
\midrule
\shade Dataset & \NA & Synthetic lines & Independent line-segment benchmark inspired by \citet{pmlr-v80-claici18a}. \\
Number of agents & $n$ & $10, 1{,}024$ & Exponential graphs at both scales. Only the agent count changes. \\
\shade Ambient dimension & $d$ & 2 & Measures lie in the plane. \\
Domain & \NA & $[-3,3]^2$ & Square sampling domain. \\
\shade Training samples per agent & \NA & 64 & Samples used to construct each local optimization measure. \\
Evaluation samples per agent & \NA & 128 & Independently sampled points used only for evaluation. \\
\shade Minimum endpoint separation & \NA & 0.08 & Lower bound used when sampling line endpoints. \\
Nominal line length & \NA & 1.0 & Length scale used by the line generator. \\
\shade Line separation & \NA & 0.18 & Separation parameter for the synthetic line family. \\
Noise standard deviation & \NA & 0.005 & Standard deviation of the Gaussian perturbation added to sampled line points. \\
\shade Communication graph & $\mathcal G$ & Exponential & undirected edges with Metropolis mixing. \\
Fixed grid shape & \NA & $141\times142$ & Dense rectangular grid used by the fixed-support baseline. \\
\shade Fixed support size & \NA & $20{,}022$ & Number of fixed grid locations. \\
Free support size & $m$ & 50 & Shared atom budget for \cref{alg:interpolation_then_gossip} and the centralized reference. \\
\shade Fixed-support rounds & $R$ & $1{,}000$ & Long-run horizon; the final iterate is displayed. \\
Free-support rounds & $R$ & 20 & Optimization horizon; round 10 is displayed. \\
\shade Interpolation parameter & $\eta$ & 0.85 & Step size of the interpolation update. \\
\bottomrule
\end{tabularx}
\end{table}

\begin{table}[H]
\centering
\small
\setlength{\tabcolsep}{5pt}
\renewcommand{\arraystretch}{1.15}
\caption{\textbf{Configuration for the 3D point-cloud barycenter experiment.}}
\label{tab:app_pointcloud_hyperparams}
\begin{tabularx}{\textwidth}{@{}L{0.25\textwidth} C{0.09\textwidth} L{0.18\textwidth} Y@{}}
\toprule
\textbf{Parameter} & \textbf{Symbol} & \textbf{Value} & \textbf{Description} \\
\midrule
\shade Dataset & \NA & 3D point clouds & Synthetic vehicle-like point-cloud measures inspired by \citet{pmlr-v267-adamo25a}. \\
Number of agents & $n$ & 8 & Each agent holds one local point-cloud measure. \\
\shade Number of source shapes & \NA & 4 & Each source shape is assigned to two agents. \\
Ambient dimension & $d$ & 3 & Point clouds lie in three-dimensional space. \\
\shade Local support size & $N_i$ & $1{,}024$ & Uniformly weighted points per local empirical measure. \\
Communication graph & $\mathcal G$ & Exponential & Sparse topology with long-range mixing. \\
\shade Free support size & $m$ & 384 & Shared atom budget for the decentralized solver and centralized reference. \\
Decentralized rounds & $R$ & 40 & Optimization horizon for \cref{alg:interpolation_then_gossip}. \\
\shade Centralized iterations & \NA & 80 & Longer optimization horizon for the centralized reference. \\
Interpolation parameter & $\eta$ & 0.9 & Step size of the interpolation update. \\
\shade Local perturbations & \NA & \makecell[l]{Rotation, scaling,\\noise, shift} & Perturbations applied to source shapes before constructing local measures. \\
\bottomrule
\end{tabularx}
\end{table}

\begin{table}[H]
\centering
\small
\setlength{\tabcolsep}{4.2pt}
\renewcommand{\arraystretch}{1.15}
\caption{\textbf{Configuration for the Cooperative-DRO reproduction and barycentric WDRO.}}
\label{tab:app_wbdro_hyperparams}
\begin{tabularx}{\textwidth}{@{}L{0.25\textwidth} L{0.24\textwidth} Y@{}}
\toprule
\textbf{Experimental component} & \textbf{Setting} & \textbf{Role in the comparison} \\
\midrule
\shade Data and evaluation & 10 agents, 30 local samples each, and 10,000 held-out samples & Reproduces the least-squares data model and validation criterion of \citet{cherukuri2019cooperative}. \\
Regression model & $w\sim\mathcal N(0,I_4)$ and $y=\beta_\star^\top w+v$ & Uses $\beta_\star=(1,4,3,2)^\top$, zero intercept, and $v\sim\operatorname{Unif}[-1,1]$. \\
\shade Communication network & Augmented ten-node ring & Uses the reported ring together with edges $(1,4)$, $(2,5)$, $(3,7)$, and $(6,10)$. \\
Repetitions &
Seed: 2026--2055 &
Both evaluations use the same 30 paired seeds. \\
\shade Ambiguity set & Wasserstein radius $0.05$ & The radius is fixed for all four DRO variants. \\
Compared constructions & Pooled DRO, Cooperative-DRO, WBDRO, and Dec-WBDRO & Separates nominal-distribution construction from the downstream robust-learning problem. \\
\shade Barycenter representation & 30 uniformly weighted atoms & Matches the local sample budget and uses the same seeded initialization for WBDRO and Dec-WBDRO. \\
Barycenter construction & Coordinate-standardized exact OT with relaxation $0.9$ & Both barycentric variants use at most 120 support updates under their respective convergence criteria. \\
\shade Decentralized communication &
Three gossip steps per barycenter update &
Across the 30-seed local evaluation, Dec-WBDRO uses 18--30 synchronous
communication rounds, with 22.8 rounds on average. \\
Downstream evaluation & Mean squared validation loss &
Reports seed-level paired comparisons. The node-local comparison uses
30 paired seeds. \\
\shade Reproduction scope & Reported-setting reproduction & The source paper omits seeds, a numerical integrator, and a discrete step size. The trajectory is therefore not paper-exact. \\
\bottomrule
\end{tabularx}
\end{table}

\providecommand{\startrowcolors}{\rowcolors{2}{gray!6}{white}}
\providecommand{\stoprowcolors}{\rowcolors{2}{white}{white}}

\begin{table*}[t]
\centering
\small
\setlength{\tabcolsep}{4.2pt}
\renewcommand{\arraystretch}{1.24}

\caption{\textbf{Truncated-Gaussian decentralized WB comparison on $[0,1]^2$ over an exponential graph.}
Lower values are better, and every method uses 64 barycenter locations. The WB objective for \cref{alg:interpolation_then_gossip} at round 500 is evaluated at the network-average support
$\bar{\mathbf B}$. Local objectives after final gossip are reported in
\cref{tab:appendix_final_consensus}. Rounds and resource totals are
measured at each run's first stable round, defined by the $0.1\%$
relative-minimum criterion in \cref{app:config}. For
\citet{zhang2023asynchronous}, the entry $4/5$ converged with $>500$ means that four runs
met this criterion and one had not converged by round 500. Its compute,
communication, and wall-clock entries are therefore lower bounds. Compute counts
OT cost-matrix entries. Wall-clock values are controlled-run estimates rather
than common-target timings. The fixed-support rows are finite-run outputs of
the evaluated decentralized solvers rather than fixed-support optima. The
centralized fixed-support capacity control and the representation--optimization
decomposition are reported in
\cref{tab:gaussian_representation_decentralization}.}
\label{tab:decentralized-baseline-comparison}

\begin{adjustbox}{max width=\textwidth}
\startrowcolors
\begin{tabular}{@{}l c c c c c c@{}}
\toprule
\textbf{Method} &
\textbf{Support size} &
\textbf{Rounds $\downarrow$} &
\textbf{Compute $\downarrow$} &
\textbf{Comm. $\downarrow$} &
\textbf{Wall-clock time $\downarrow$} &
\textbf{WB objective $\downarrow$} \\
\midrule

\citet{8619160}
& 64
& $327.8\pm34.3$
& $2.750\pm0.288$B
& $9.796\pm1.025$ GB
& $472.4\pm45.5$ s
& $0.1376\pm0.0013$ \\

\citet{NEURIPS2018_161882dd}
& 64
& $484.0\pm0.0$
& $4.060\pm0.000$B
& $4.821\pm0.000$ GB
& $768.4\pm13.7$ s
& $0.1390\pm0.0009$ \\

\citet{pmlr-v97-kroshnin19a}
& 64
& $353.2\pm85.5$
& $2.963\pm0.717$B
& $10.555\pm2.555$ GB
& $515.2\pm133.0$ s
& $0.1376\pm0.0014$ \\

\citet{zhang2023asynchronous}
& 64
& $4/5\text{ converged},\,>500$
& $\geq 4.026$B
& $\geq 1.739$ GB
& $\geq 528.5$ s
& $0.1694\pm0.0009$ \\

\cref{alg:interpolation_then_gossip}
& 64
& $\mathbf{4.2\pm0.4}$
& $\mathbf{0.035\pm0.004}$B
& $\mathbf{0.251\pm0.027}$ GB
& $\mathbf{16.5\pm1.3}$ s
& $\mathbf{0.0901\pm0.0009}$ \\

\bottomrule
\end{tabular}
\stoprowcolors
\end{adjustbox}
\end{table*}

\begin{table*}[t]
\centering
\small
\setlength{\tabcolsep}{4.2pt}
\renewcommand{\arraystretch}{1.24}
\caption{\textbf{Cost--quality comparison for the MNIST digit-2 barycenter experiment.}
Lower values are better. The free-support value at round 5 is evaluated at
the network-average support $\bar{\mathbf B}$.
Local objectives after two final gossip steps are reported in
\cref{tab:appendix_final_consensus}. The
fixed-support rows report their $5{,}000$-round runs. The free-support compute,
communication, and wall-clock entries are estimates obtained by
multiplying the corresponding recorded 100-round totals by $5/100$. Compute is
reported in billions (B) or trillions (T) of OT cost-matrix entries.}
\label{tab:mnist_cost_quality}
\begin{adjustbox}{max width=\textwidth}
\begin{tabular}{l c c c c c c}
\toprule
\textbf{Method}
& \textbf{Support size}
& \textbf{Executed rounds $\downarrow$}
& \textbf{Compute $\downarrow$}
& \textbf{Comm. $\downarrow$}
& \textbf{Wall-clock time $\downarrow$}
& \textbf{WB objective $\downarrow$} \\
\midrule

\citet{NEURIPS2018_161882dd}
& 784
& $5{,}000$
& 3.147 T
& 19.697 TB
& 39.98 h
& 0.00792 \\

\citet{NEURIPS2018_161882dd}
& 78
& $5{,}000$
& 0.313 T
& 1.960 TB
& 10.02 h
& 0.00906 \\

\makecell[l]{\textbf{Free-support WB}\\
\textbf{(\cref{alg:interpolation_then_gossip})}\\
{\scriptsize $F(\bar{\mathbf B})$}}
& 78
& \textbf{5}
& \textbf{0.313 B}
& \textbf{3.919 GB}
& \textbf{19.91 s}
& \textbf{0.00664} \\

\bottomrule
\end{tabular}
\end{adjustbox}
\end{table*}

\begin{table}[ht]
\centering
\small
\caption{\textbf{3D point-cloud barycenter quality shown in \cref{fig:pointcloud_barycenter}.}
Values are reported as mean $\pm$ one standard deviation across the local target clouds.}
\label{tab:pointcloud-quantitative-metrics}
\setlength{\tabcolsep}{5.4pt}
\renewcommand{\arraystretch}{1.12}
\startrowcolors
\begin{tabular}{@{}lccc@{}}
\toprule
\textbf{Method} &
\textbf{Chamfer $\downarrow$} &
\textbf{EMD/$\mathbb W_2$ $\downarrow$} &
\textbf{Coverage $\uparrow$} \\
\midrule

\citet{pmlr-v32-cuturi14} &
$0.0068 \pm 0.0021$ &
$0.0914 \pm 0.0208$ &
$0.2622 \pm 0.0690$ \\

\cref{alg:interpolation_then_gossip} &
$0.0067 \pm 0.0021$ &
$0.0913 \pm 0.0207$ &
$0.2700 \pm 0.0735$ \\

\bottomrule
\end{tabular}
\stoprowcolors
\end{table}

\subsection{Additional Quantitative Results}
\label{sec:appendix-additional-quantitative-results}

\refstepcounter{subsubsection}
\subsubsection*{Consensus Diagnostics}
\label{app:consensus-diagnostics}

\paragraph{Local outputs after final gossip.}
The fixed-depth Gaussian run can retain disagreement between node supports. We therefore add a finite gossip phase after optimization and evaluate the resulting node supports. The normalized disagreement is
$\delta
=
\left(
\frac{1}{n}\sum_{i=1}^n\frac{1}{m}
\lVert \mathbf B_i-\bar{\mathbf B}\rVert_F^2
\right)^{1/2}.$
All WB objectives in this section use exact discrete OT. Gaussian values are means over the five seeds in the main comparison. MNIST uses seed 3407.

\paragraph{Representation, optimization, and decentralization controls.}
To separate representation capacity from fixed-support solver optimization
error, we solve the common $8\times8$ fixed-grid weight problem centrally as a
sparse linear program. This fixed-support problem is convex and is solved to
numerical optimality on the same training measures used by the other methods.
We also retain the fully-connected aggregation free-support ITG control, using the same
initialization, $m=64$ atom budget, 500-round horizon, evaluation measures, and
five random seeds.

The centralized fixed-support optimum is
$0.1299723\pm0.0008507$. Under the same 64-atom budget, an all-to-all (fully connected) aggregation
version of \cref{alg:interpolation_then_gossip} reaches
$0.0900484\pm0.0008583$. Thus, after eliminating fixed-support solver
optimization error through centralized optimization, allowing the support
locations to move lowers the objective by
$0.0399239\pm0.0000160$, or $30.72\%$ relative to the centralized
fixed-support optimum. This comparison quantifies the observed gain from
support mobility under the matched 64-atom budget.

The remaining Fixed-support solver gap is substantially smaller.
Among the evaluated decentralized fixed-support solvers,
\citet{pmlr-v97-kroshnin19a} has the lowest five-seed mean,
$0.1376030\pm0.0013591$, which is
$0.0076307\pm0.0005716$ above the centralized fixed-support optimum.
Relative to the absolute gap between this baseline and the fully-connected aggregation
free-support reference, $83.95\%$ is accounted for by support mobility and
$16.05\%$ by residual optimization error in the evaluated fixed-support run.
Hence, in this experiment, most of the performance gap between the best tested
fixed-support baseline and the free-support reference is associated with the
restriction to a fixed support rather than incomplete optimization of the
fixed-support objective. Finally, replacing fully connected aggregation with finite
gossip changes the evaluator-side objective by only
$(2.71\pm1.27)\times10^{-6}$.

\begin{table*}[t]
\centering
\small
\setlength{\tabcolsep}{3.8pt}
\renewcommand{\arraystretch}{1.18}
\caption{\textbf{Gaussian representation, optimization, and decentralization decomposition.}
All values are exact-EMD evaluation objectives, reported as mean $\pm$ sample
standard deviation over five matched seeds. The centralized fixed-support row
is obtained by solving the common $8\times8$-grid weight problem as a sparse
linear program to numerical optimality.}
\label{tab:gaussian_representation_decentralization}
\begin{adjustbox}{max width=\textwidth}
\begin{tabular}{@{}l l c@{}}
\toprule
\multicolumn{3}{@{}l}{\textbf{Panel A: representation and optimization decomposition}} \\
\midrule
\textbf{Support / aggregation} & \textbf{Reported quantity} & \textbf{Value} \\
\midrule
Fixed $8\times8$ grid, centralized Wasserstein barycenter
& WB objective
& $0.1299723 \pm 0.0008507$ \\

Fixed $8\times8$ grid, \citet{pmlr-v97-kroshnin19a}
& WB objective
& $0.1376030 \pm 0.0013591$ \\

Movable support, fully connected aggregation with \cref{alg:interpolation_then_gossip}
& WB objective
& $0.0900484 \pm 0.0008583$ \\

Movable support, finite gossip with \cref{alg:interpolation_then_gossip}
& $F(\bar{\mathbf B})$
& $0.0900511 \pm 0.0008595$ \\

Movable support, finite gossip with \cref{alg:interpolation_then_gossip}
& Mean $F(\mathbf B_i)$
& $0.1027320 \pm 0.0009795$ \\

Movable support, after 45 terminal gossip steps
& Mean $F(\mathbf B_i)$
& $0.0900511 \pm 0.0008595$ \\

\midrule
Representation gap
& Objective difference
& $0.0399239 \pm 0.0000160$ \\

Fixed-support solver gap
& Objective difference
& $0.0076307 \pm 0.0005716$ \\

Finite-gossip evaluator gap
& Objective difference
& $0.000002714 \pm 0.000001273$ \\

Finite-gossip node-local gap
& Objective difference
& $0.0126836 \pm 0.0001224$ \\
\bottomrule
\end{tabular}
\end{adjustbox}

\vspace{0.6em}

\begin{adjustbox}{max width=\textwidth}
\setlength{\tabcolsep}{7pt}
\begin{tabular}{@{}l c c@{}}
\toprule
\multicolumn{3}{@{}l}{\textbf{Panel B: evaluator-only versus node-held output quality}} \\
\midrule
\textbf{Metric} & \textbf{Original terminal ($S=3$)} & \textbf{After 45-step consensus} \\
\midrule
$F(\bar{\mathbf B})$
& $0.0900511 \pm 0.0008595$
& $0.0900511 \pm 0.0008595$ \\
Mean $F(\mathbf B_i)$
& $0.1027320 \pm 0.0009795$
& $0.0900511 \pm 0.0008595$ \\
Median $F(\mathbf B_i)$
& $0.1027104 \pm 0.0009730$
& $0.0900511 \pm 0.0008595$ \\
Worst $F(\mathbf B_i)$
& $0.1040299 \pm 0.0012170$
& $0.0900511 \pm 0.0008595$ \\
Normalized disagreement
& $0.112616 \pm 0.000539$
& $0.000000506 \pm 0.000000004$ \\
Total communication (GB)
& $29.884 \pm 0.000$
& $30.781 \pm 0.000$ \\
\bottomrule
\end{tabular}
\end{adjustbox}
\end{table*}

\begin{table}[H]
\centering
\small
\setlength{\tabcolsep}{4.5pt}
\renewcommand{\arraystretch}{1.14}
\caption{\textbf{Network-average and local WB objectives after final gossip.}
Communication includes the added gossip steps. Gaussian values are five-seed means with one sample standard deviation in parentheses.}
\label{tab:appendix_final_consensus}
\begin{adjustbox}{max width=\textwidth}
\begin{tabular}{@{}l l c c c c c@{}}
\toprule
\textbf{Data} &
\textbf{Setting} &
\textbf{$F(\bar{\mathbf B})$} &
\textbf{Mean $F(\mathbf B_i)$} &
\textbf{Max $F(\mathbf B_i)$} &
\textbf{$\delta$} &
\textbf{Comm. (GB)} \\
\midrule
Gaussian & stable + 45 gossip
& $0.090134\,(0.000856)$
& $0.090134\,(0.000856)$
& $0.090134\,(0.000856)$
& $5.06\!\times\!10^{-7}$
& $1.148\,(0.027)$ \\
Gaussian & $r=500$ + 45 gossip
& $0.090051\,(0.000859)$
& $0.090051\,(0.000859)$
& $0.090051\,(0.000859)$
& $5.06\!\times\!10^{-7}$
& $30.781$ \\
Gaussian & increasing depth, $r=500$
& $0.090048\,(0.000858)$
& $0.090048\,(0.000858)$
& $0.090048\,(0.000858)$
& $5.40\!\times\!10^{-6}$
& $286.950$ \\
MNIST & $r=5$ + 2 gossip
& $0.006637947346$
& $0.006637947359$
& $0.006637952957$
& $3.82\!\times\!10^{-6}$
& $4.442$ \\
\bottomrule
\end{tabular}
\end{adjustbox}
\end{table}

The terminal-gossip results in \cref{tab:appendix_final_consensus} show that
the evaluator-side network average can be realized to essentially the same
precision at the nodes. On the Gaussian benchmark, 45 terminal gossip steps
bring the mean and maximum local objectives to the network-average value; at
the stable checkpoint, total communication is $1.148\pm0.027$ GB, still below
all decentralized fixed-support baselines in
\cref{tab:decentralized-baseline-comparison}. At round 500, the same terminal
phase matches the increasing-depth objective to the reported precision while
using $89.27\%$ less communication. On MNIST, two terminal gossip steps reduce
$\delta$ to $3.82\times10^{-6}$.

\begin{table}[H]
\centering
\small
\setlength{\tabcolsep}{7pt}
\renewcommand{\arraystretch}{1.12}
\caption{\textbf{Gaussian communication at the stable checkpoint.}
The first row includes 45 final gossip steps. Baseline values are taken from \cref{tab:decentralized-baseline-comparison}.}
\label{tab:appendix_gaussian_comm}
\begin{tabular}{@{}l c@{}}
\toprule
\textbf{Method} & \textbf{Comm. (GB)} \\
\midrule
\cref{alg:interpolation_then_gossip} + final gossip & $1.148\pm0.027$ \\
\citet{8619160} & $9.796\pm1.025$ \\
\citet{NEURIPS2018_161882dd} & $4.821$ \\
\citet{pmlr-v97-kroshnin19a} & $10.555\pm2.555$ \\
\citet{zhang2023asynchronous} & $\ge 1.739$ \\
\bottomrule
\end{tabular}
\end{table}

For an undirected graph, $S$ additional gossip steps transmit
$2S|\mathcal E|md$ floating-point values; with 64-bit values, this corresponds
to $2S|\mathcal E|md\times 8$ bytes. Under the graphs used here, the 45
Gaussian gossip steps add $0.8965$ GB and the two MNIST gossip steps add
$0.5226$ GB. These depths are fixed diagnostic choices.

\refstepcounter{subsubsection}
\subsubsection*{Benchmark Results}
\label{app:benchmark-results}

\paragraph{Truncated-Gaussian benchmark.}
Under the common 64-location budget,
\cref{tab:decentralized-baseline-comparison} reports a $34.8\%$ finite-run
objective reduction relative to the best tested decentralized fixed-support
solver. The
centralized decomposition in
\cref{tab:gaussian_representation_decentralization} separates support mobility
from residual fixed-support optimization error, while
\cref{tab:appendix_final_consensus} verifies the corresponding node-held output.

\paragraph{MNIST digit-2 barycenter.}
At round 5, the 78-atom free-support value at $\bar{\mathbf B}$ is $0.00664$,
which is $16.2\%$ below the 784-location fixed-support result after $5{,}000$
rounds; node-local values after terminal gossip are reported in
\cref{tab:appendix_final_consensus}. The 78-location fixed-support comparison in
\cref{fig:appendix_mnist_measured_pareto,tab:appendix_mnist_measured_pareto}
controls support cardinality under the evaluated fixed-support solver.

\paragraph{Sharp-feature line distributions.}
The qualitative comparison in \cref{fig:sharp_features_fixed_vs_free} highlights
the representational difference between fixed and movable supports. The
free-support model uses 50 atoms rather than $20{,}022$ grid locations, reducing
support size by $99.75\%$, and its full run uses 20 rather than $1{,}000$ outer
rounds. At both network scales, the round-10 decentralized support closely
tracks the centralized 50-atom reference while preserving the thin line
structure that is visibly smoothed by the dense fixed grid.

\paragraph{3D point-cloud barycenter.}
As shown in \cref{tab:pointcloud-quantitative-metrics}, the decentralized and
centralized means differ by only $10^{-4}$ in both Chamfer distance and
EMD/$\mathbb W_2$. Mean coverage is $3.0\%$ higher for the decentralized
solution. All three differences are small relative to the reported standard
deviations, so we treat the two results as comparable.

\paragraph{Barycentric WDRO.}
Across the 30 paired seeds in \cref{fig:WBDRO}, pooled DRO, Cooperative-DRO,
WBDRO, and Dec-WBDRO obtain validation losses of $0.3473\pm0.0077$,
$0.3481\pm0.0079$, $0.3451\pm0.0065$, and $0.3436\pm0.0058$, respectively.
Constructing the decentralized barycentric nominal distribution requires 22.8
gossip rounds on average.
\begin{figure}[t]
\centering
\includegraphics[width=0.50\textwidth]{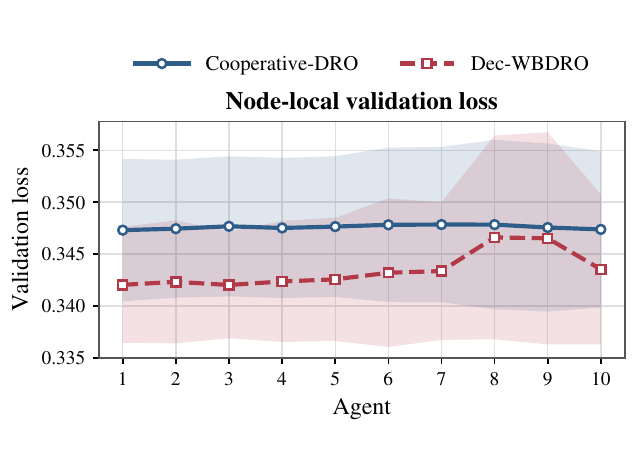}
\vspace{-0.5em}
\caption{\textbf{Local least-squares DRO performance under finite gossip.}
Each terminal Cooperative-DRO decision and each terminal Dec-WBDRO support is evaluated directly at its node. Shading shows one sample standard deviation over 30 paired seeds. No support or decision averaging is used.}
\label{fig:app_wbdro_nodewise_consensus}
\end{figure}

\begin{figure}[t]
  \centering
  \BaselineObjectiveLinkedFigure[0.91\linewidth]{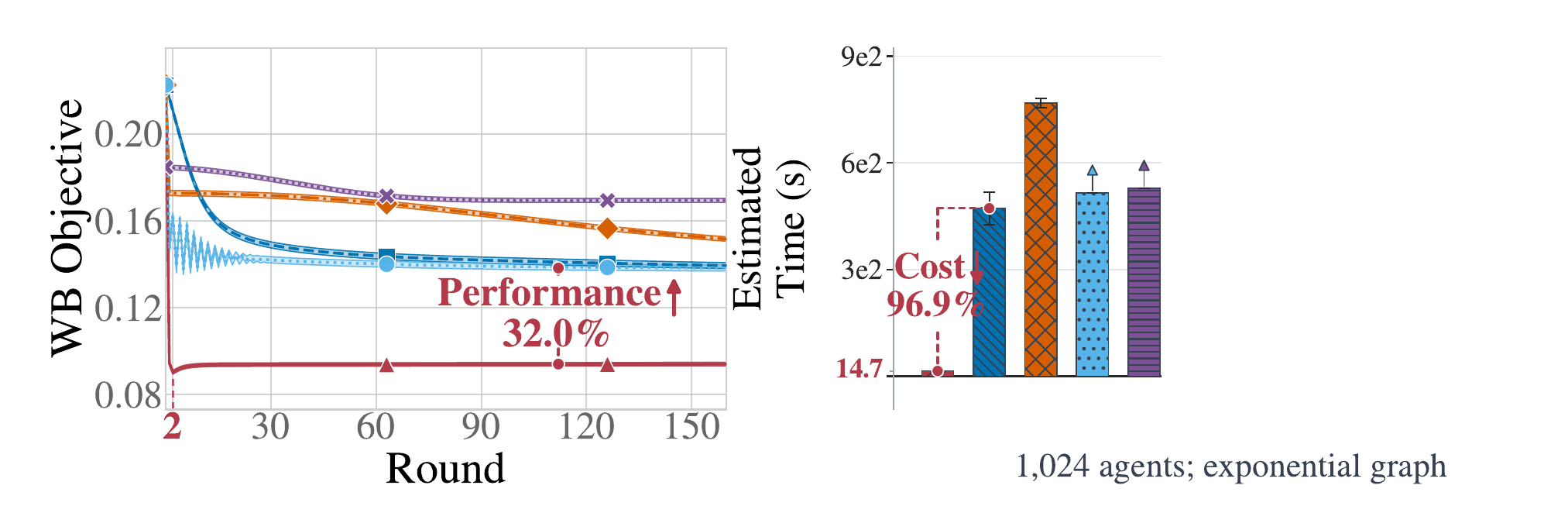}
  \vspace{-0.5em}
  \caption{\textbf{Gaussian comparison with Sinkhorn local OT.}
  The local OT solve in \cref{alg:interpolation_then_gossip} uses Sinkhorn with
  $\tau=0.01$. Left: mean WB objective evaluated with exact OT, with $\pm1$
  sample standard deviation over five seeds. The free-support curve reports
  $F(\bar{\mathbf B})$. Right: wall-clock time.}
  \label{fig:gaussian-sinkhorn-tau001}
\end{figure}
\emph{Local evaluation.}
Unlike the aggregate evaluator-side readout,
\cref{fig:app_wbdro_nodewise_consensus} uses the terminal outputs held by the
nodes directly. Each Cooperative-DRO decision is tested on the common
validation set, whereas each Dec-WBDRO support defines a node-specific nominal
distribution followed by a separate WDRO solve with the same initialization,
stopping rule, and validation set.

Across the 30 paired runs, the mean validation loss over agents is $0.3434$ for
Dec-WBDRO and $0.3476$ for Cooperative-DRO. Because the ten nodes within a seed
share the same data realization, we average over nodes first and treat each seed
as one paired observation. Dec-WBDRO is lower in 23 of the 30 seeds, with a
mean paired difference of $-0.00415$. This provides a node-local
robustness check. The largest
node-wise mean under Dec-WBDRO is also below the smallest node-wise mean under
Cooperative-DRO, preserving the ordering of the aggregate comparison.

\begin{Takeaway}
The WDRO improvement survives at the individual nodes: the node-local ordering is
the same as in the aggregate comparison even when no terminal support averaging
is performed. Hence, the downstream gain is not created by centralized
post-processing of the learned supports, but is already present in the local
decentralized solutions produced under finite gossip.
\end{Takeaway}

\refstepcounter{subsubsection}
\subsubsection*{Solver Variants}
\label{app:solver-variants}

\paragraph{Sinkhorn local solver.}

We replace the local exact OT solve in
\cref{alg:interpolation_then_gossip} with Sinkhorn at $\tau=0.01$, keeping the
initialization, graph, optimization protocol, and exact-OT evaluation unchanged.
On the Gaussian benchmark, this variant reaches a WB objective of
$0.090286\pm0.000854$ in $14.74\pm0.95$ seconds; its objective is slightly
higher than with exact local OT, but its runtime remains below the decentralized
baselines in \cref{tab:decentralized-baseline-sinkhorn-tau001}.

\begin{table}[H]
\centering
\small
\caption{Decentralized WB comparison with Sinkhorn local OT in
\cref{alg:interpolation_then_gossip}. WB objectives are evaluated with exact OT.
The free-support row reports $F(\bar{\mathbf B})$. Lower is better.}
\label{tab:decentralized-baseline-sinkhorn-tau001}
\begin{adjustbox}{max width=\textwidth}
\begin{tabular}{lccc}
\toprule
Method & Support & Wall-clock (s) & WB objective \\
\midrule
\citet{8619160}
& 64 (fixed)
& 472.42 $\pm$ 45.53
& 0.137616 $\pm$ 0.001308 \\

\citet{NEURIPS2018_161882dd}
& 64 (fixed)
& 768.42 $\pm$ 13.65
& 0.139046 $\pm$ 0.000923 \\

\citet{pmlr-v97-kroshnin19a}
& 64 (fixed)
& $\geq$515.18
& 0.137603 $\pm$ 0.001359 \\

\citet{zhang2023asynchronous}
& 64 (fixed)
& $\geq$528.47
& 0.169392 $\pm$ 0.000926 \\

\cref{alg:interpolation_then_gossip} (Sinkhorn, $\tau=0.01$)
& 64 (free)
& 14.74 $\pm$ 0.95
& 0.090286 $\pm$ 0.000854 \\
\bottomrule
\end{tabular}
\end{adjustbox}
\end{table}

\begin{figure}[H]
  \centering
  \includegraphics[width=0.85\linewidth]
    {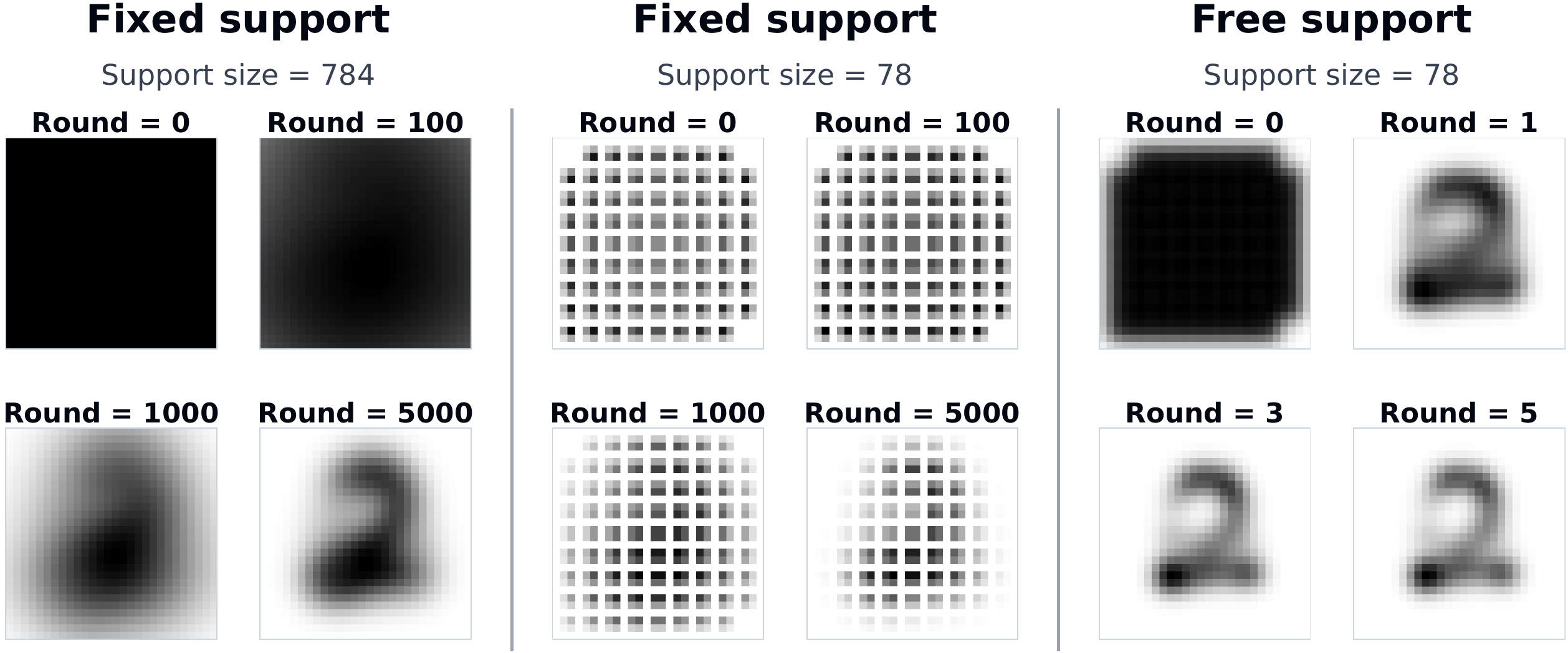}
  \caption{%
    MNIST fixed- versus free-support comparison with Sinkhorn local OT at
    $\tau=0.01$. WB objectives are evaluated with exact OT. The free-support
    value is $F(\bar{\mathbf B})$.}
  \label{fig:mnist-sinkhorn-tau001}
\end{figure}

\begin{table}[H]
  \centering
  \small
  \caption{%
    WB objective with exact OT and Sinkhorn. All values are evaluated with
    exact OT. Free-support values use $F(\bar{\mathbf B})$. Lower is better.}
  \label{tab:sinkhorn-tau001-summary}
  \begin{tabular}{lccc}
    \toprule
    & \multicolumn{3}{c}{WB objective} \\
    \cmidrule(lr){2-4}
    Experiment & Exact OT & $\tau=0.05$ & $\tau=0.01$ \\
    \midrule
    Gaussian, best-observed five-seed mean
      & 0.09005 & 0.09224 & 0.09029 \\
    MNIST, round 100
      & 0.00660 & 0.02712 & 0.00933 \\
    Sharp features, 10 agents
      & 3.98131 & 3.98410 & 3.98125 \\
    \bottomrule
  \end{tabular}
\end{table}

\begin{table}[H]
  \centering
  \small
  \caption{%
    MNIST WB objective for \cref{alg:interpolation_then_gossip}. All values are evaluated
    with exact OT.}
  \label{tab:mnist-sinkhorn-tau001-checkpoints}
  \begin{tabular}{rrrr}
    \toprule
    & \multicolumn{3}{c}{WB objective} \\
    \cmidrule(lr){2-4}
    Round & Exact OT & $\tau=0.05$ & $\tau=0.01$ \\
    \midrule
    1   & 0.00702 & 0.00783 & 0.00686 \\
    3   & 0.00665 & 0.01478 & 0.00735 \\
    5   & 0.00664 & 0.01842 & 0.00779 \\
    100 & 0.00660 & 0.02712 & 0.00933 \\
    \bottomrule
  \end{tabular}
\end{table}

\begin{table}[t]
\centering
\caption{Free-support vs.\ fixed-support optimization on MNIST.
Both methods use 100 optimization rounds.
Exact $W_2^2$ objectives are reported; lower is better.}
\label{tab:mnist_free_vs_fixed}
\small
\setlength{\tabcolsep}{6pt}
\renewcommand{\arraystretch}{1.1}
\begin{tabular}{@{}lccc@{}}
\toprule
Method & Support points & Optimization rounds & Exact objective $\downarrow$ \\
\midrule
Free support
    & 78 & 100 & 0.00660077 \\
Fixed support
    & 78 & 100 & 0.02671034 \\
\midrule
\textbf{Free support}
    & \textbf{784} & \textbf{100} & \textbf{0.00626118} \\
Fixed support
    & 784 & 100 & 0.03505876 \\
\bottomrule
\end{tabular}
\end{table}

\Cref{tab:sinkhorn-tau001-summary,tab:mnist-sinkhorn-tau001-checkpoints} show how the Sinkhorn regularization level affects the WB objective.
For MNIST at round 100, reducing $\tau$ from $0.05$ to $0.01$ lowers the WB
objective from $0.02712$ to $0.00933$. The sharp-feature result at $\tau=0.01$
differs from exact local OT by only $0.0715\%$. In both cases, a smaller
regularization level is closer to the exact-OT result.

\begin{Takeaway}
The local transport solver can be changed without altering the decentralized
communication mechanism. The stationarity analysis in \cref{sec:theory}
concerns exact local OT.
\end{Takeaway}

\subsection{Sensitivity and Robustness Analysis}
\label{app:ablation_sensitivity}

We first examine sensitivity to support size, communication, local transport,
and initialization on a synthetic line-measure benchmark. We then study gossip
accuracy and finite-run resource trade-offs. Whenever timing is compared over
the first ten rounds, we use the recorded measurements directly.

\refstepcounter{subsubsection}
\subsubsection*{Hyperparameter Sensitivity}
\label{app:hyperparameter-sensitivity}

\paragraph{Setting.}
We evaluate \cref{alg:interpolation_then_gossip} on a normalized
two-dimensional synthetic line-measure benchmark inspired by
\citet{pmlr-v80-claici18a}. This sensitivity benchmark is distinct from the
sharp-feature experiment above. Its local measures lie in $[0,1]^2$ and use
the compact support sizes listed in
\cref{tab:appendix_hyperparameter_sensitivity_config}.

Unless a panel varies the corresponding factor, the default configuration uses
$n=1{,}024$ agents on an Erd\H{o}s--R\'enyi graph with $8{,}192$ undirected
edges and edge probability $0.016$, Metropolis mixing, $S=1$ gossip step per
outer round, interpolation parameter $\eta=0.5$, exact discrete OT, a shared
coarse-grid initialization, and $R=6$ outer rounds. The complete specification
is given in \cref{tab:appendix_hyperparameter_sensitivity_config}.

Panel C is a scale study in which the number of agents, graph density, and
line family change together.
The small, medium, and large instances use $(n,|\mathcal E|)=(8,16)$,
$(256,2{,}048)$, and $(1{,}024,8{,}192)$, with edge probabilities $0.571$,
$0.063$, and $0.016$, respectively. Every agent participates in both local OT
and gossip. For the medium and large graphs, evaluation uses the same fixed
subsample of 16 agents and 16 held-out measures for each seed; the small graph
uses all eight agents. The corresponding graph instances are shown in
\cref{fig:appendix_network_scale_gallery}.

\begin{figure}[H]
    \centering
    \includegraphics[width=1\linewidth]{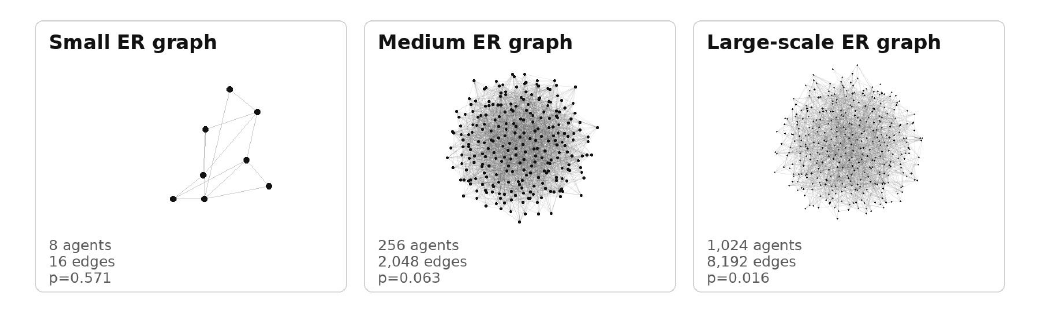}
    \caption{\textbf{Erd\H{o}s--R\'enyi graph instances used in the scale study.}
    Panel C of \cref{fig:appendix_hyperparameter_sensitivity} uses small, medium, and large instances with $8$, $256$, and $1{,}024$ agents. Every agent participates in optimization. The visualization subsamples nodes only for the larger graphs.}
    \label{fig:appendix_network_scale_gallery}
\end{figure}

\paragraph{Local WB objective gap.}
The vertical axis is computed from node-held supports; no network-average
support is formed. For each seed and outer round, we evaluate the sampled
$\mathcal B(\mathbf B_i^{(r)})$ on the fixed held-out subset described above,
average the resulting $\mathbb W_2^2$ costs, and subtract the objective of an
identically initialized centralized free-support reference evaluated on the
same measures. Curves report the mean over five seeds with one sample standard
deviation; insets in Panels A--C and F magnify rounds 3--6.

\begin{table}[H]
\centering
\small
\setlength{\tabcolsep}{4pt}
\renewcommand{\arraystretch}{1.15}
\caption{\textbf{Configuration for the hyperparameter-sensitivity experiments.}
All panels except the scale study use the default large Erd\H{o}s--R\'enyi graph. Panel C jointly varies agent count, graph density, and the line family.}
\label{tab:appendix_hyperparameter_sensitivity_config}
\begin{tabularx}{\textwidth}{@{}p{0.20\textwidth} c p{0.15\textwidth} p{0.24\textwidth} X@{}}
\toprule
\textbf{Parameter} & \textbf{Symbol} & \textbf{Default} & \textbf{Variation values} & \textbf{Description} \\
\midrule
Dataset & \NA & Synthetic lines & Fixed & Two-dimensional line-measure benchmark. \\
\shade
Number of agents & $n$ & $1{,}024$ & $8,\,256,\,1{,}024$ & Scale study. Every listed agent participates in OT and gossip. \\
Sinkhorn regularization & $\tau$ & Exact OT & $1,\,0.1,\,0.01$ & Panel D uses Sinkhorn. The reference uses exact OT. \\
\shade
Scale-dependent line family & \NA & \makecell[l]{slope 0.60,\\sep. 0.28,\\noise 0.008} & \makecell[l]{small: 0.20/0.10/0.003,\\medium: 0.35/0.18/0.005,\\large: 0.60/0.28/0.008} & Panel C varies slope, separation, and noise with graph scale. Other panels use the large-graph setting. \\
Default topology & $\mathcal G$ & ER graph & Fixed outside Panel E & Used for support-size, gossip-depth, Sinkhorn, and initialization analyses. \\
\shade
Topology panel & $\mathcal G$ & ER graph & star, ring, grid, ER, exponential, fully connected & Panel E under the default $n=1{,}024$ setting. \\
Ambient dimension & $d$ & 2 & Fixed & Local measures lie in $[0,1]^2$. \\
\shade
Training samples per agent & \NA & 5 & Fixed & Samples used to construct each local optimization measure. \\
Evaluation samples per agent & \NA & 7 & Fixed & Independently sampled points used only for evaluation. \\
\shade
Number of random seeds & \NA & 5 & Fixed & Independent seeds for local samples, random graph construction, and random initialization. \\
Objective estimator & \NA & \makecell[l]{16 agents,\\16 measures} & Fixed & Local estimator for medium and large graphs. The small graph uses all eight agents. \\
\shade
Free support size & $m$ & 4 & $5,\,50,\,500,\,5{,}000$ & Atom budget varied in Panel A. Other panels use $m=4$. \\
Optimization rounds & $R$ & 6 & Fixed & Outer-round horizon for every curve. \\
\shade
Zoom inset window & \NA & rounds $3$--$6$ & Panels A--C and F & The insets show the same WB-gap curves at larger scale. \\
Gossip steps & $S$ & 1 & $1,\,2,\,4$ & Synchronous gossip steps per outer round. \\
\shade
Interpolation parameter & $\eta$ & 0.5 & Fixed & Step size of the local interpolation update. \\
\shade
Initialization & \NA & coarse grid & coarse grid, jittered grid, random & Shared initial support initializer. \\
\bottomrule
\end{tabularx}
\end{table}

\begin{figure}[H]
\centering
\includegraphics[width=\textwidth]{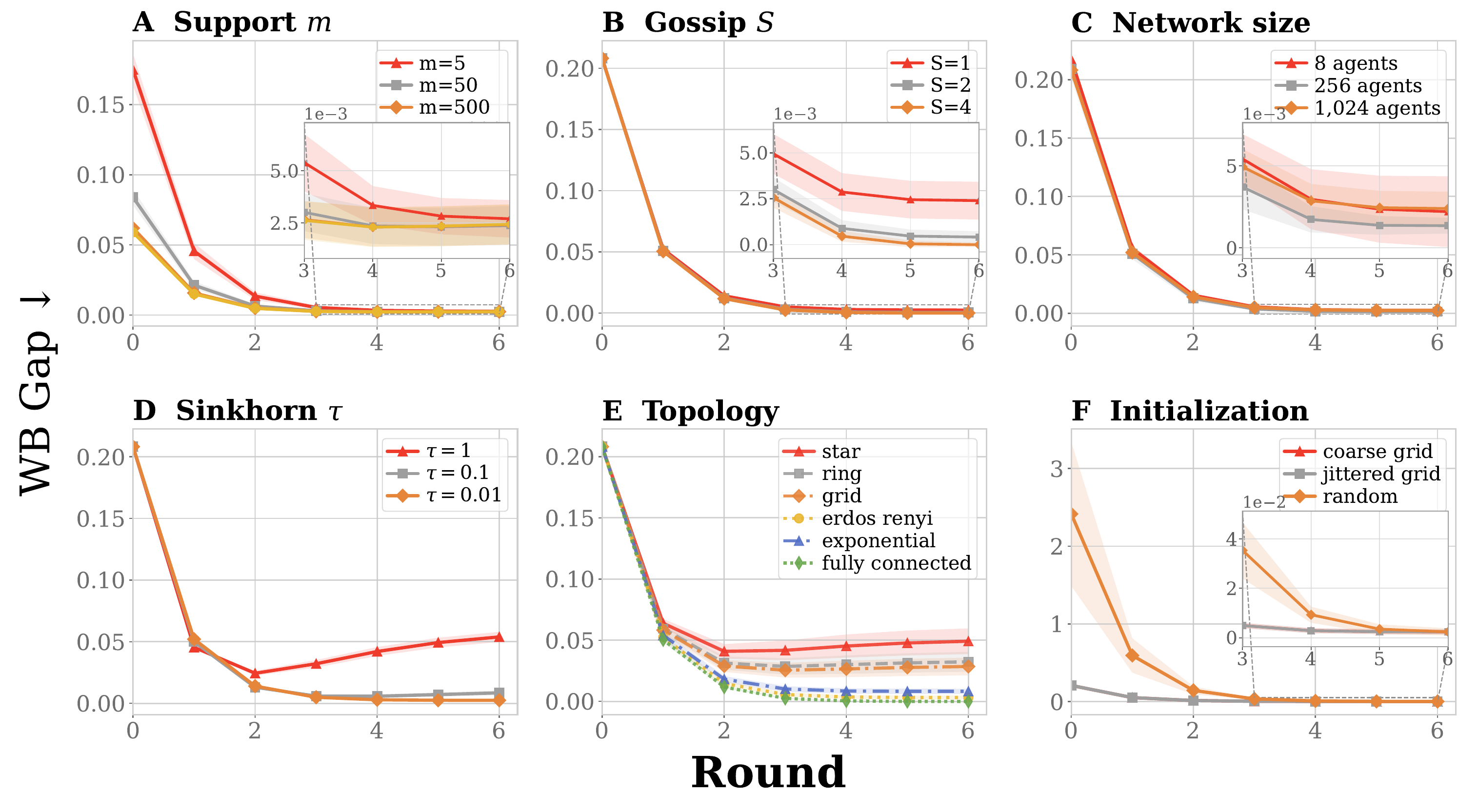}
\vspace{-2em}
\caption{\textbf{Sensitivity of decentralized free-support WBs to algorithmic and network choices.}
All panels report the local WB objective gap versus outer round on the synthetic line-measure benchmark. Panel A varies support size $m$, Panel B gossip depth $S$, Panel C network scale, Panel D Sinkhorn regularization $\tau$, Panel E topology, and Panel F initialization. Except for Panel C, all experiments use the default large Erd\H{o}s--R\'enyi graph in \cref{tab:appendix_hyperparameter_sensitivity_config}. Insets in Panels A--C and F show rounds 3--6 at larger scale. Curves and bands are the mean and standard deviation over five seeds.}
\label{fig:appendix_hyperparameter_sensitivity}
\end{figure}
\vspace{-1.5em}

\paragraph{A. Support size $m$.}
Under the six-round budget, the endpoint is already insensitive to support size
once $m$ is moderately large. The final gap is $2.69\times10^{-3}$ for $m=5$
and lies between $2.36\times10^{-3}$ and $2.43\times10^{-3}$ for
$m\in\{50,500,5{,}000\}$. On this benchmark, increasing $m$ beyond 50 therefore
adds little within the fixed optimization and communication budget.

\paragraph{B. Gossip depth $S$.}
Communication depth has a substantially larger effect. The final gap decreases
from $2.40\times10^{-3}$ at $S=1$ to $4.12\times10^{-4}$ at $S=2$ and is
indistinguishable from zero at the precision of this estimator for $S=4$.
Deeper gossip reduces disagreement and brings the node-held supports closer to
the centralized reference.

\paragraph{C. Network scale $n$.}
The three scale settings end at $2.21\times10^{-3}$, $1.35\times10^{-3}$, and
$2.40\times10^{-3}$ for $n=8$, $256$, and $1{,}024$, respectively. These values
are of the same order across the joint variations in $n$, graph density, and
the underlying line family.

\paragraph{D. Sinkhorn regularization $\tau$.}
Entropic regularization is more consequential than the support-size variation
above. The final gap is $5.39\times10^{-2}$ for $\tau=1$,
$8.52\times10^{-3}$ for $\tau=0.1$, and $2.47\times10^{-3}$ for
$\tau=0.01$. Thus, the Sinkhorn result approaches the exact-OT reference as
$\tau$ decreases, while stronger regularization leaves a visible bias under the
same finite-round budget.

\paragraph{E. Topology $\mathcal G$.}
Because this metric is evaluated directly on node-held supports, the topology
comparison exposes the effect of communication quality. The fully connected
graph ends at $-5.84\times10^{-5}$, effectively zero at the precision of the
estimator and centralized reference. Erd\H{o}s--R\'enyi and exponential graphs
end at $3.16\times10^{-3}$ and $8.26\times10^{-3}$, whereas the grid, ring, and
star remain at $2.85\times10^{-2}$, $3.24\times10^{-2}$, and
$4.92\times10^{-2}$. This ordering is broadly consistent with the relative
mixing difficulty of the tested topologies.

\paragraph{F. Initialization.}
Initialization changes the starting objective substantially but has little
influence on the six-round endpoint. Coarse-grid, jittered-grid, and random
initializations finish at $2.40\times10^{-3}$, $2.39\times10^{-3}$, and
$2.37\times10^{-3}$, respectively. The common initialization is therefore
important for establishing row correspondence, but the atom locations are not
constrained to remain near their initial positions.

\begin{table}[H]
\centering
\small
\setlength{\tabcolsep}{4.5pt}
\renewcommand{\arraystretch}{1.12}
\caption{\textbf{Numerical values underlying \cref{fig:appendix_hyperparameter_sensitivity}.}
All entries are local WB objective gaps. Final Std. is the sample standard deviation over five seeds at the final round.}
\label{tab:appendix_hyperparameter_sensitivity_values}
\begin{adjustbox}{max width=\textwidth}
\begin{tabular}{c l c c c c}
\toprule
\textbf{Panel} & \textbf{Setting} & \textbf{Round 0} & \textbf{Final} & \textbf{Best} & \textbf{Final Std.} \\
\midrule
A & $m=5$ & 0.17494 & 0.00269 & 0.00269 & 0.00090 \\
A & $m=50$ & 0.08400 & 0.00236 & 0.00230 & 0.00094 \\
A & $m=500$ & 0.06196 & 0.00241 & 0.00229 & 0.00096 \\
A & $m=5{,}000$ & 0.05902 & 0.00243 & 0.00229 & 0.00097 \\
\shade
B & $S=1$ & 0.20821 & 0.00240 & 0.00240 & 0.00103 \\
\shade
B & $S=2$ & 0.20821 & 0.00041 & 0.00041 & 0.00032 \\
\shade
B & $S=4$ & 0.20821 & -0.00000 & -0.00000 & 0.00012 \\
C & $n=8$ & 0.21721 & 0.00221 & 0.00221 & 0.00216 \\
C & $n=256$ & 0.20905 & 0.00135 & 0.00135 & 0.00048 \\
C & $n=1{,}024$ & 0.20821 & 0.00240 & 0.00240 & 0.00103 \\
\shade
D & $\tau=1$ & 0.20821 & 0.05389 & 0.02440 & 0.00413 \\
\shade
D & $\tau=0.1$ & 0.20821 & 0.00852 & 0.00579 & 0.00192 \\
\shade
D & $\tau=0.01$ & 0.20821 & 0.00247 & 0.00247 & 0.00103 \\
E & star & 0.20821 & 0.04919 & 0.04092 & 0.01052 \\
E & ring & 0.20821 & 0.03235 & 0.02859 & 0.00814 \\
E & grid & 0.20821 & 0.02855 & 0.02549 & 0.00721 \\
E & ER & 0.20821 & 0.00316 & 0.00316 & 0.00161 \\
E & exponential & 0.20821 & 0.00826 & 0.00825 & 0.00209 \\
E & fully connected & 0.20821 & -0.00006 & -0.00006 & 0.00006 \\
\shade
F & coarse grid & 0.20821 & 0.00240 & 0.00240 & 0.00103 \\
\shade
F & jittered grid & 0.20865 & 0.00239 & 0.00239 & 0.00103 \\
\shade
F & random & 2.41511 & 0.00237 & 0.00237 & 0.00144 \\
\bottomrule
\end{tabular}
\end{adjustbox}
\end{table}

\begin{Takeaway}
Once the movable support is moderately expressive, representation capacity
ceases to be the dominant finite-run bottleneck on this benchmark. Increasing
atom count from 50 to 5,000 or changing the shared initialization barely changes
the endpoint, whereas deeper gossip and better-mixing topologies substantially
reduce the node-local WB gap. The practical implication is to spend additional
budget on communication rather than over-parameterizing an already adequate
support. When Sinkhorn is used locally, its regularization introduces a separate
approximation axis, and a sufficiently small regularization level is important
to avoid a visible objective bias.
\end{Takeaway}

\vspace{-0.5em}
\refstepcounter{subsubsection}
\subsubsection*{Consensus Accuracy}
\label{app:consensus-accuracy}

\paragraph{Increasing gossip depth.}
The main experiments use fixed $S=3$. The stationarity result in
\cref{cor:increasing_gossip_clarke_stationarity} uses an increasing gossip depth.
We test the schedule $S_r=\lceil(\log(r+2))^2\rceil$ on the same
$1{,}024$-agent Gaussian problem. All runs use 64 movable atoms, exact local OT,
$\eta=0.8$, and 500 outer rounds. We compare fixed depth, increasing depth, and
a fully connected reference. The curves average eight paired runs. For the
exponential graph, $\rho=0.8$.

\emph{Normalization.}
The runtime logger stores the Frobenius root-mean-square disagreement
$\bigl[n^{-1}\sum_i\|\mathbf B_i-\bar{\mathbf B}\|_F^2\bigr]^{1/2}$.
The quantity in \cref{thm:arbitrary_topology_exact_rate} includes the additional
factor $m^{-1/2}$, so the reported values divide the logged disagreement by
$\sqrt m$. With $m=64$, the two normalizations differ by a factor of eight. In
this $[0,1]^2$ experiment, $D_{\mathcal K}=\sqrt2$, and the fixed-depth bound in
\cref{thm:arbitrary_topology_exact_rate} evaluates to $0.645$ for $\eta=0.8$,
$\rho=0.8$, and $S=3$. The observed disagreement is far below this conservative
ceiling.

The same quantity also controls a permutation-invariant measure-level error.
Indeed, using the inherited row correspondence as a feasible coupling gives
\[
\frac1n\sum_i
\mathbb W_2^2\!\left(
\mathcal B(\mathbf B_i^{(r)}),
\mathcal B(\bar{\mathbf B}^{(r)})
\right)
\le \delta_r^2.
\]
Thus, the squared disagreement in the theory upper-bounds the corresponding
average $\mathbb W_2^2$ discrepancy without treating atom labels as intrinsic
to the barycenter measure.

\definecolor{PlotOursRed}{HTML}{D32F2F}
\definecolor{PlotApdBlue}{HTML}{4472C4}
\definecolor{PlotAgdGray}{HTML}{7F7F7F}
\definecolor{PlotDualPurple}{HTML}{8E63CE}
\definecolor{PlotZhangGreen}{HTML}{2A9D8F}
\definecolor{PlotIncrOrange}{HTML}{F39C12}
\definecolor{PlotFullGray}{HTML}{6E6E6E}

\newcommand{\PlotLegendSolid}[1]{%
\tikz[baseline=-0.55ex]{%
\draw[#1,line width=1.2pt,line cap=round] (0,0)--(0.62,0);}}

\newcommand{\PlotLegendDashed}[1]{%
\tikz[baseline=-0.55ex]{%
\draw[#1,dashed,line width=1.2pt,line cap=round] (0,0)--(0.62,0);}}

\newcommand{\PlotLegendDashDot}[1]{%
\tikz[baseline=-0.55ex]{%
\draw[#1,line width=1.2pt,line cap=round] (0,0)--(0.62,0);}}

\newcommand{\PlotLegendDotted}[1]{%
\tikz[baseline=-0.55ex]{%
\draw[#1,dotted,line width=1.2pt,line cap=round] (0,0)--(0.62,0);}}

\vspace{-0.4em}
\begin{figure}[H]
    \centering
    \includegraphics[width=0.45\textwidth]{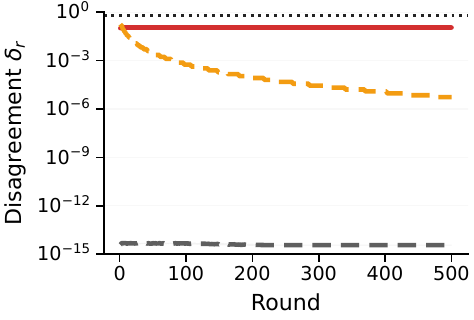}
    \hfill
    \includegraphics[width=0.45\textwidth]{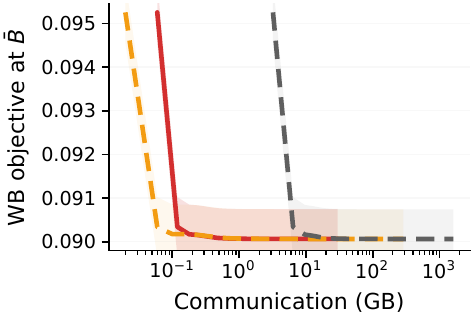}

    \vspace{1pt}
    {\footnotesize
    \PlotLegendSolid{PlotOursRed}~Fixed depth\qquad
    \PlotLegendSolid{PlotIncrOrange}~Increasing depth\qquad
    \PlotLegendDashed{PlotFullGray}~Fully connected\qquad
    \PlotLegendDotted{black}~Bound\par}

    \vspace{-0.4em}
    \caption{\textbf{Increasing gossip accuracy on the 1,024-agent Gaussian experiment.}
    Left: theorem-normalized disagreement $\delta_r$ over 500 rounds. Right: WB
    objective at $\bar{\mathbf B}$ versus cumulative communication. The
    increasing schedule sharply improves agreement, while the WB objective
    stays nearly unchanged. Curves are means over eight paired runs.}
    \label{fig:appendix_increasing_gossip_robustness}
\end{figure}

\begin{table}[H]
\centering
\small
\vspace{-0.3em}
\setlength{\tabcolsep}{5pt}
\renewcommand{\arraystretch}{1.12}
\caption{\textbf{Terminal values for the gossip-accuracy experiment.}
The disagreement column uses the normalization in
\cref{thm:arbitrary_topology_exact_rate}. The next column is the corresponding
permutation-invariant $\mathbb W_2^2$ upper bound. Communication is cumulative
transmitted payload through round 500.}
\label{tab:appendix_increasing_gossip_terminal}
\begin{tabular}{lcccc}
\toprule
\textbf{Setting} &
\textbf{$F(\bar{\mathbf B})$ $\downarrow$} &
\textbf{$\delta_{500}$ $\downarrow$} &
\textbf{Measure-level $\mathbb W_2^2$ upper bound} &
\textbf{Comm.} \\
\midrule
Fixed depth
& 0.090066
& $1.13\times10^{-1}$
& $1.27\times10^{-2}$
& 29.88 GB \\
Increasing depth
& 0.090064
& $5.40\times10^{-6}$
& $2.92\times10^{-11}$
& 286.95 GB \\
Fully connected
& 0.090063
& $3.69\times10^{-15}$
& $1.37\times10^{-29}$
& 1609.04 GB \\
\bottomrule
\end{tabular}
\end{table}
\vspace{-0.7em}

\Cref{fig:appendix_increasing_gossip_robustness,tab:appendix_increasing_gossip_terminal}
reveal a clear separation between barycenter optimization and network
consensus. Under fixed $S=3$, the network-average WB objective is already
essentially saturated. Increasing the gossip depth changes
$F(\bar{\mathbf B})$ by only $2\times10^{-6}$ ($0.090066$ to $0.090064$), but
reduces the normalized terminal disagreement by about $2.1\times10^4$ times,
at about $9.6$ times the communication. The fully connected reference follows
the same pattern: much stronger agreement yields almost no additional change
in the network-average objective.

This distinction clarifies the two communication regimes in the theory. Extra
gossip primarily improves synchronization once the aggregate barycenter is
already accurate. The increasing-depth schedule is therefore useful for driving
communication error to zero and recovering the asymptotic stationarity result,
but is not required for a high-quality finite-run network-average barycenter.
These finite-run measurements empirically isolate the communication effect
predicted by
\cref{thm:arbitrary_topology_exact_rate,cor:increasing_gossip_clarke_stationarity}.

\vspace{-0.4em}
\refstepcounter{subsubsection}
\subsubsection*{Resource Controls}
\label{app:resource-controls}

\paragraph{Gaussian comparison over the first ten rounds.}
The stable-round table uses a different stopping point for each method. We
thus also compare all 5 solvers over the same first ten rounds.
Communication and processed OT entries come from the runs, and the
curves average 5 seeds.

\vspace{-0.4em}
\begin{figure}[H]
    \centering
    \includegraphics[width=0.49\textwidth]{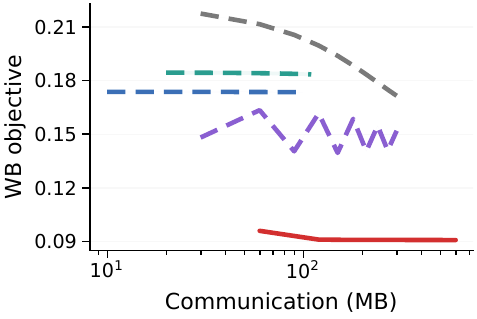}
    \hfill
    \includegraphics[width=0.49\textwidth]{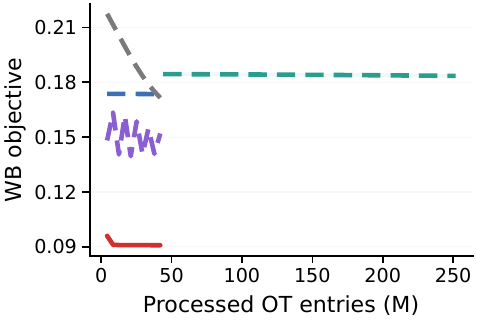}

    \vspace{1pt}
    {\scriptsize
    \makebox[\textwidth][c]{%
    \PlotLegendSolid{PlotOursRed}~\cref{alg:interpolation_then_gossip}\qquad
    \PlotLegendDashed{PlotApdBlue}~\citet{NEURIPS2018_161882dd}\qquad
    \PlotLegendDashed{PlotAgdGray}~\citet{8619160}}
    \vspace{1pt}
    \makebox[\textwidth][c]{%
    \PlotLegendDashed{PlotDualPurple}~\citet{pmlr-v97-kroshnin19a}\qquad
    \PlotLegendDashed{PlotZhangGreen}~\citet{zhang2023asynchronous}}\par}

    \vspace{-0.4em}
    \caption{\textbf{Gaussian WB objective versus communication and OT work over the first ten rounds.}
    The left panel uses cumulative communication and the right panel uses
    processed OT entries. All five methods are shown over rounds 1--10. Curves
    are means over 5 seeds.}
    \label{fig:appendix_gaussian_measured_pareto}
\end{figure}
\vspace{-0.8em}

\begin{table}[H]
\centering
\small
\vspace{-0.4em}
\setlength{\tabcolsep}{6pt}
\renewcommand{\arraystretch}{1.12}
\caption{\textbf{Gaussian results at round 10.}
All entries come from the same five-seed runs. Communication is cumulative
transmitted payload, and OT counts processed OT cost-matrix entries.}
\label{tab:appendix_gaussian_measured_pareto}
\begin{tabular}{lrrrr}
\toprule
\textbf{Method}
& \textbf{WB obj. $\downarrow$}
& \textbf{Time (s) $\downarrow$}
& \textbf{Comm. (GB) $\downarrow$}
& \textbf{OT (M) $\downarrow$} \\
\midrule
\cref{alg:interpolation_then_gossip}
& 0.09115 & 39.01 & 0.598 & 83.89 \\
\citet{NEURIPS2018_161882dd}
& 0.17355 & 16.09 & 0.100 & 83.89 \\
\citet{8619160}
& 0.17154 & 14.89 & 0.299 & 83.89 \\
\citet{pmlr-v97-kroshnin19a}
& 0.15196 & 15.14 & 0.299 & 83.89 \\
\citet{zhang2023asynchronous}
& 0.18351 & 32.23 & 0.110 & 251.66 \\
\bottomrule
\end{tabular}
\end{table}
\vspace{-0.8em}

The common ten-round horizon in
\cref{fig:appendix_gaussian_measured_pareto,tab:appendix_gaussian_measured_pareto}
removes the method-specific stopping criterion from the comparison. At round
10, \cref{alg:interpolation_then_gossip} attains the lowest WB objective among
the five solvers, although it is neither the least communicative nor the
fastest at that fixed round. The two panels make this trade-off explicit by
plotting objective against cumulative communication and processed OT work.

\paragraph{MNIST comparison over the first ten rounds.}
The ten-round MNIST experiment contains three representations: a 78-atom
free-support model, a 78-location fixed-support model, and the native
784-location fixed-support model. The 78-location comparison controls support
cardinality under the same ten-round horizon. The 784-location run shows the
cost of the native pixel
grid.

\begin{figure}[H]
    \centering

    \begin{minipage}[c]{0.56\textwidth}
        \centering
        \includegraphics[width=0.8\linewidth]{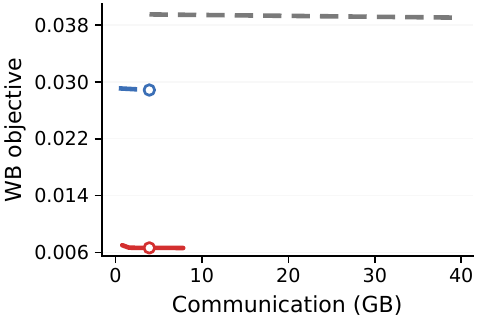}
    \end{minipage}
    \hfill
    \begin{minipage}[c]{0.38\textwidth}
        \scriptsize
        \raggedright

        \PlotLegendSolid{PlotOursRed}~
        \cref{alg:interpolation_then_gossip}

        \vspace{4pt}

        \PlotLegendDashed{PlotApdBlue}~
        \citet{NEURIPS2018_161882dd}, $m=78$

        \vspace{4pt}

        \PlotLegendDashed{PlotAgdGray}~
        \citet{NEURIPS2018_161882dd}, $m=784$
    \end{minipage}

    \vspace{-0.4em}
    \caption{\textbf{MNIST WB objective versus communication.}
    The figure includes the 78-atom free-support run, the matched 78-location
    fixed-support run, and the native 784-location fixed-support run. The open
    markers identify the matched-communication comparison between
    \cref{alg:interpolation_then_gossip} at round 5 and the 78-location
    fixed-support baseline at round 10.}
    \label{fig:appendix_mnist_measured_pareto}
\end{figure}

\begin{table}[H]
\centering
\small
\setlength{\tabcolsep}{4.5pt}
\renewcommand{\arraystretch}{1.12}
\caption{\textbf{MNIST results at rounds 5 and 10.}
All three representations from the ten-round experiment are included. The first
row reports round 5 for the matched-communication comparison. The remaining
rows report round 10.}
\label{tab:appendix_mnist_measured_pareto}
\begin{adjustbox}{max width=\textwidth}
\begin{tabular}{lrrrrrr}
\toprule
\textbf{Method}
& \textbf{Support}
& \textbf{Round}
& \textbf{WB obj. $\downarrow$}
& \textbf{Time (s) $\downarrow$}
& \textbf{Comm. (GB) $\downarrow$}
& \textbf{OT (M) $\downarrow$} \\
\midrule
\cref{alg:interpolation_then_gossip}
& 78 & 5 & 0.00663 & 20.65 & 3.919 & 313.10 \\
\cref{alg:interpolation_then_gossip}
& 78 & 10 & 0.00662 & 41.63 & 7.839 & 626.20 \\
\citet{NEURIPS2018_161882dd}
& 78 & 10 & 0.02885 & 38.76 & 3.919 & 626.20 \\
\citet{NEURIPS2018_161882dd}
& 784 & 10 & 0.03905 & 92.55 & 39.394 & 6294.08 \\
\bottomrule
\end{tabular}
\end{adjustbox}
\end{table}
\vspace{-0.8em}

The MNIST comparison in
\cref{fig:appendix_mnist_measured_pareto,tab:appendix_mnist_measured_pareto}
includes both a matched-support and a matched-communication view. In the latter,
\cref{alg:interpolation_then_gossip} at round 5 and the 78-location
fixed-support baseline at round 10 each transmit 3.919 GB, with WB objectives
of 0.00663 and 0.02885, respectively. The 784-location result is included to
show the cost of retaining the native pixel grid.

\vspace{-0.4em}
\begin{Takeaway}
The matched-round Gaussian and matched-communication MNIST controls show that the
reported objective gaps are not explained by giving the free-support method a
larger optimization or communication budget. The centralized Gaussian control
further isolates the representation gap from fixed-support solver optimization
error.
\end{Takeaway}

\clearpage

\newpage

\end{document}